\documentclass[10pt,letterpaper]{article}
\usepackage[letterpaper,textwidth=6.75in,textheight=9.02in,top=0.96in,headheight=14pt,headsep=14pt,footskip=30pt]{geometry}
\usepackage[utf8]{inputenc}
\usepackage[T1]{fontenc}
\usepackage{amsmath,amssymb,mathtools}
\usepackage{newtxtext,newtxmath}
\usepackage{microtype}
\usepackage{graphicx,booktabs,makecell,enumitem}
\usepackage[table]{xcolor}
\usepackage{caption,fancyhdr,titlesec,placeins}
\usepackage[round,authoryear,sort]{natbib}
\usepackage{xurl}
\definecolor{ink}{HTML}{1B2938}
\definecolor{refblue}{HTML}{16486C}
\usepackage[colorlinks=true,linkcolor=refblue,citecolor=refblue,urlcolor=refblue,bookmarksnumbered=true]{hyperref}
\newcommand{\RR}{\mathbb{R}}

\newcommand{\AuthorNames}{Zhongxiang Lei, Jinyan Liu, Xue song Li}
\newcommand{\CorrespondingMark}{\textsuperscript{*}}
\newcommand{\AuthorLine}{Zhongxiang Lei\qquad Jinyan Liu\CorrespondingMark\qquad Xue song Li\CorrespondingMark}
\newcommand{\Affiliations}{Bei{}jing Institute of Technology} 
\newcommand{\PaperTitle}{One Trajectory, Whole-Body Control}
\newcommand{\PaperSubtitle}{Making Humanoids as Easy for AI Agents to Control as Robot Arms}
\hypersetup{pdftitle={\PaperTitle\space---\space\PaperSubtitle},pdfauthor={\AuthorNames},pdfsubject={Preprint},
 pdfkeywords={humanoid control, whole-body control, proprioception, sparse commands, end-effector tracking}}
\title{\PaperTitle\\\large\PaperSubtitle}
\author{\AuthorNames}
\date{}
\titleformat{\section}{\bfseries\Large}{\thesection}{.65em}{}
\titleformat{\subsection}{\bfseries\large}{\thesubsection}{.65em}{}
\titlespacing*{\section}{0pt}{14pt plus 2pt}{5pt}
\titlespacing*{\subsection}{0pt}{10pt plus 1pt}{4pt}
\newcommand{\IKResidual}{%
  r(x_i)=\bigl[
    w_{\mathrm{ee}}\bigl(\mathrm{palm}(q(x_i))-p_i^\star\bigr),\;
    \sqrt{\lambda}(x_i-x_{i-1}),\;
    \sqrt{\gamma}\bigl(x_i-q_{\mathrm{ref}}(s_i)\bigr),\;
    w_{\mathrm{lim}}\,b(x_i),\;
    w_{\mathrm{col}}\max(0,m_{\mathrm{col}}-d_k(x_i))
  \bigr]}
\newcommand{\topic}[1]{\par\addvspace{2pt}\noindent\textbf{#1}\nobreak\hspace{.35em}\ignorespaces}
\begin{document}
\setlength{\abovedisplayskip}{7pt plus 2pt minus 2pt}
\setlength{\belowdisplayskip}{7pt plus 2pt minus 2pt}
\setlength{\belowdisplayshortskip}{5pt plus 2pt minus 1pt}
\thispagestyle{plain}\enlargethispage{6pt}
\begingroup
\centering
\setlength{\parskip}{0pt}
\hrule height 1.25pt
\vspace{7pt}
{\fontsize{19.5}{23}\selectfont\bfseries\PaperTitle\par}
\vspace{3pt}
{\fontsize{13}{16}\selectfont\itshape\color{ink}\PaperSubtitle\par}
\vspace{6pt}
\hrule height .55pt
\endgroup

\begingroup
\centering
\setlength{\parskip}{0pt}
\vspace{8pt}
{\fontsize{12}{14}\selectfont\bfseries\AuthorLine\par}
\vspace{2pt}
{\normalsize\Affiliations\par}
\vspace{1pt}
{\footnotesize\color{ink}\CorrespondingMark\,Corresponding authors\par}
\endgroup
\vspace{9pt}
\noindent\begin{minipage}{\linewidth}
\captionsetup{hypcap=false}
\centering
\includegraphics[width=.957\linewidth]{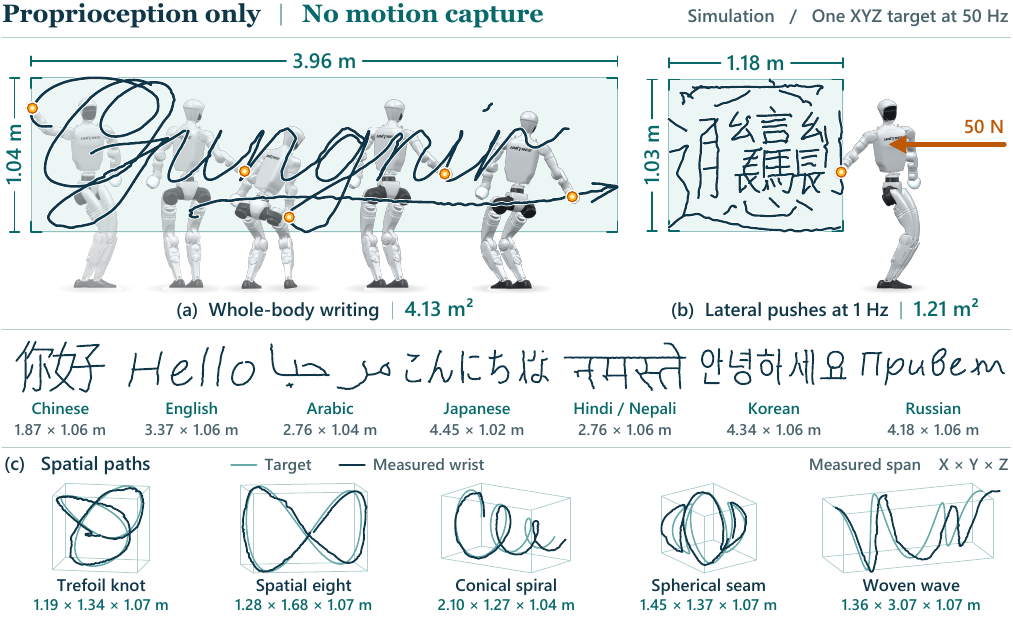}
\captionof{figure}{\textbf{Whole-body writing and spatial tracking with proprioception alone.} In simulation, a G1 receives one right-wrist XYZ target at 50\,Hz. \textbf{(a)} Five poses show the robot writing across \(3.96\times1.04\)\,m. \textbf{(b)} The robot writes \emph{Biang} in a plane under alternating 50\,N lateral pushes at 1\,Hz. Gold dots mark the wrist. Shading bounds the pen-down traces. The middle row gives the width and height of seven greetings. \textbf{(c)}~Each plot overlays the target and measured wrist paths and lists the measured XYZ spans. Of three speeds tested per curve, we show the run with the lowest mean 3D error (Section~\ref{sec:writing}).}
\label{fig:gungnir-writing}
\end{minipage}
\vspace{-5pt}
\begin{abstract}
AI agents increasingly invoke manipulation skills by specifying end-effector trajectories. How much information must an agent provide to control a humanoid? For the motions studied, one timed XYZ path for a wrist or ankle suffices. The agent gives the path in the initial upright frame. The policy tracks the selected endpoint in space and uses the other three as body-relative posture cues. In simulations with ideal proprioception, the robot estimates base displacement from joint and inertial signals without external motion capture. The agent prescribes no gait, base motion, joint trajectories or end-effector orientation. At matched lengths, hand paths sampled before inverse kinematics cover 83.4\% and 82.4\% of the 5\,cm grid cells for the left and right hands, respectively. The simulated G1 writes inscriptions up to 4.45\,m wide. Of 880,873 frames with targets beyond initial reach, 60.6\% pass a fixed-shoulder test for reach extension, but only 16.7\% have a wrist error of at most 10\,cm. In a diagnostic replay, using simulator base displacement reduces mean error on these frames from 38.95 to 15.50\,cm. Tracking accuracy on hardware remains untested. \mbox{\url{https://gungnir-control.github.io/}}
\end{abstract}

\section{Introduction}

Robot-use agents such as Fast-RUA and Robota-RSI organize perception, planning and control into callable skills~\citep{rua,rsi}. For a fixed-base arm, the agent can specify an end-effector trajectory and leave joint motion to inverse kinematics. A humanoid following the same wrist trajectory must also maintain balance, place its feet and coordinate base motion with whole-body posture. What is the least an agent must specify to elicit the desired end-effector motion while leaving whole-body coordination to the robot?

We study a minimal command interface. The agent selects one wrist or ankle and supplies a timed XYZ trajectory in the upright frame defined by the initial base pose. It specifies no orientation trajectory, gait, base command, footstep plan or joint trajectory. The controller uses estimated base displacement and heading to update the selected target. The other three endpoints provide body-relative posture cues. We show that this command suffices for the motions we study, without claiming that it is optimal in general. The controller must still maintain balance, manage contacts and estimate the robot's state accurately.

Minimality refers to the information the agent supplies. The policy itself can be large, use rich observations and control many joints. A timed trajectory fixes where the endpoint should be at each instant while leaving the choice of base motion, posture, contacts and joint trajectories to the controller. The controller can use the robot's current state to make decisions that would be costly for the agent to plan in advance. The interface is limited to position tracking. It cannot directly specify force, orientation, multiple simultaneous constraints or arbitrary contact choices, so it covers only a subset of humanoid skills.

For a fixed-base arm, the transformation from the task frame to the base frame is constant. For a humanoid, every step changes it. A stroke defined in the pelvis frame moves with the body, so repeating it after a step places it elsewhere in the room. Even with prescribed pelvis poses and footsteps, the controller must estimate how far the base actually moved. The target's position in the body frame thus depends on the motion being controlled.

Existing sparse command interfaces address different aspects of this problem. AnyBody supports keypoint masks, including a single wrist~\citep{anybody}. METATRON accepts timed goals for individual body parts~\citep{metatron}, and CEER estimates joint references from end-effector and base commands~\citep{ceer}. SteerWBC accepts a pose trajectory for a single wrist and reports a wrist tracking error of 7.02\,mm in simulation~\citep{zhang2026steerwbc}. The reported hardware setup uses motion capture for base localization, a choice specific to those experiments. HiWET uses LiDAR and an IMU to track sampled wrist poses~\citep{hiwet}, and ResGAC combines geometric admittance control with residual reinforcement learning~\citep{resgac}. Reducing the number of commanded targets leaves the localization problem open. Even with an accurate position estimate, the controller must still choose a compatible posture.

Gungnir implements our interface with a single shared policy. We use onboard displacement estimates to map the path from the initial upright frame to the current one. The policy generates all 29 joint actions. We compute the selected endpoint's tracking error using the current base pose. The other three endpoints provide local posture cues relative to the reference pose. A 20\,cm shortfall in base motion therefore registers in the selected endpoint's error without imposing additional world-frame targets on the other limbs. During replay, the controller receives the current target and the next 49 samples. In manual control, it latches the measured offsets and disables the preview window. The agent provides no gait, base command, orientation trajectory or reference joint sequence.

We evaluate data generation and reach extension separately. At matched lengths, hand paths sampled before inverse kinematics cover 83.4\% of the 5\,cm grid cells for the left hand and 82.4\% for the right. For four motion datasets, the corresponding ranges are 39.3--48.5\% and 40.1--48.3\%. We bound wrist reach by fixing the shoulder at its initial position. Across 4,527 trajectories, the wrist target exceeds this bound in 880,873 frames. With ideal proprioception, our test confirms that the wrist itself lies beyond this bound in 60.6\% of those frames. Only 16.7\% of these 880,873 frames have a wrist tracking error of at most 10\,cm. Using base displacement from the simulator reduces mean tracking error from 38.95 to 15.50\,cm. These simulations use ideal sensors. Tracking accuracy on hardware remains untested. \mbox{\url{https://gungnir-control.github.io/}}

We make three contributions.
\begin{enumerate}[leftmargin=*,itemsep=3pt,parsep=0pt,topsep=3pt]
\item \textbf{Minimal single-end-effector control.} A single learned policy maps a timed wrist or ankle trajectory and proprioceptive feedback to all 29 joint actions. The other three endpoints provide local posture cues. The robot needs no prescribed gait or base command and estimates base displacement without external motion capture during execution.
\item \textbf{Reach extension and localization.} We derive a geometric test that certifies when the wrist has moved beyond the workspace attainable with the shoulder fixed at its initial position. Paired replays quantify how replacing the onboard displacement estimate with the simulator value affects tracking accuracy.
\item \textbf{Coverage-guided motion synthesis.} We sample hand paths before solving for joint motion. At matched path lengths, the candidate paths visit over 82\% of the 5\,cm workspace grid for each hand, compared with 39.3--48.5\% across four motion datasets.
\end{enumerate}

\begin{table}[!htbp]
\centering
\caption{\textbf{What must the caller specify, and how is the base localized?} Wrist and ankle indicate whether a single side can be selected alone in the listed mode. Localization refers to the reported application. Table~\ref{tab:all-interfaces} expands the comparison.}
\label{tab:interfaces}
\begingroup
\fontsize{8.5}{10.4}\selectfont
\setlength{\tabcolsep}{2.4pt}
\renewcommand{\arraystretch}{1.05}
\newcommand{\iyes}{\textcolor[HTML]{006B51}{\(\checkmark\)}}
\newcommand{\ino}{\textcolor[HTML]{A34632}{\(\times\)}}
\newcommand{\ifocus}[1]{\cellcolor[HTML]{DBF1E5}#1}
\begin{tabular*}{\textwidth}{@{\extracolsep{\fill}}lllcccc@{}}
\toprule
\textbf{Method} & \textbf{Training targets} & \textbf{Command} & \textbf{Wrist} & \textbf{Ankle} & \textbf{Path frame} & \textbf{Localization}\\
\midrule
Other WBCs (e.g., SONIC, HoloMotion) & Motion clips & Full-body replay & \ino & \ino & -- & --\\
\midrule
CEER~\citep{ceer} & Human motion & Hands + root & \ino & \ino & -- & --\\
METATRON$^{*}$~\citep{metatron} & MoCap + synthesis & Wrist adapter & \ifocus{\iyes} & \ino & -- & --\\
AnyBody~\citep{anybody} & BONES-SEED & Masked points & \ifocus{\iyes} & Mask & Robot anchor & --\\
ResGAC~\citep{resgac} & Arm configurations & Wrists + base & \ino & \ino & World & OptiTrack\\
HiWET~\citep{hiwet} & Sampled poses & Wrist poses & \ifocus{\iyes} & \ino & World & LiDAR + IMU\\
SteerWBC~\citep{zhang2026steerwbc} & MoCap + simulation & Masked poses & \ifocus{\iyes} & \ino & World & MoCap\\
\midrule
\rowcolor[HTML]{DBF1E5}\textbf{Gungnir} & Coverage sampling & One XYZ path & \iyes & \iyes & Initial base & IMU + joints\\
\bottomrule
\end{tabular*}
\par\smallskip
\begin{minipage}{\textwidth}\footnotesize
$^{*}$Our wrist adapter for METATRON. AnyBody supports arbitrary masks and reports paired ankles. Dashes mark missing or inapplicable details. World-assisted replay (WA) uses simulator base displacement (Sections~\ref{sec:reach}--\ref{sec:no-rise}).
\end{minipage}
\endgroup
\end{table}

\begingroup
\setlength{\parindent}{0pt}
\setlength{\parskip}{5pt plus 1pt minus 1pt}
\interlinepenalty=10000 
\section{Related Work}\label{sec:related}

\textbf{Whole-body and sparse commands.} In full-body replay, the reference specifies the supporting limbs~\citep{omnih2o,opentv,humanplus,twist,exbody,gmt,humanoidgpt,twist2}. SONIC and SuperSONIC encode motion in tokens~\citep{sonic,supersonic}. Anchor~1 uses five poses~\citep{anchor1}, HuMiT uses keypoints and root commands~\citep{humit}, and METATRON accepts timed goals~\citep{metatron}. AnyBody supports arbitrary keypoint masks~\citep{anybody}. SteerWBC accepts a single wrist but includes ankles only in its six-point mode~\citep{zhang2026steerwbc}. We allow either wrist or ankle as the sole spatial target (Table~\ref{tab:interfaces}).

\textbf{Keeping a path fixed.} Stepping changes local coordinates~\citep{solo,chen2026bipedal,sparsetobody}. HiWET uses LiDAR and an IMU~\citep{hiwet}. ResGAC uses OptiTrack in a world-frame demonstration~\citep{resgac}. SteerWBC uses motion capture for hardware manipulation~\citep{zhang2026steerwbc}. Our comparison concerns reported setups.

\textbf{Generating hand targets.} Retargeting inherits the distribution of recorded reaches~\citep{amass,lafan1,bonesseed,motiondecode,gmr,unveil}. ResGAC samples feasible arm configurations~\citep{resgac} and HiWET mixes sampled and curated targets~\citep{hiwet}. We sample paths in underrepresented cells before solving for joint motion (Section~\ref{sec:exp-coverage}).

\looseness=-1 \textbf{Completing the motion.} CEER predicts joint targets from end-effector and root commands~\citep{ceer}. CEER2 adds directional end-effector compliance and selectable root compliance~\citep{luo2026ceer2}. MoViC learns next-step references~\citep{han2026movic}. Selecting an ankle changes which leg can support the body, a decision absent from fixed-base arm control~\citep{policyik}. This complements work on torso recruitment for bimanual tasks~\citep{ambit}.

\looseness=-1 \textbf{Motion priors.} Humanoid controllers can generate reference motions~\citep{cstpmg,cstforge}, encode demonstrations~\citep{cstpath}, or learn to score motion~\citep{amp,cstgate,cstadp}. Our Command-Conditioned Motion Priors (CMP) supply the policy with features from a predictor trained to estimate the next joint pose from proprioception and command state. In the adversarial motion prior (AMP) baseline, a discriminator scores the robot's motion to provide a training reward. Table~\ref{tab:cmp-main} compares the two approaches using the same reference generator.
\par
\endgroup

\section{Problem Formulation}\label{sec:problem}

\subsection{One spatial target and three local posture cues}\label{sec:frames}
\looseness=-1 The caller selects one wrist or ankle \(i_t=i\) for the entire path and supplies timed points \(s_t\in\RR^3\) in the initial upright frame. In onboard replay the joint command depends on this path and proprioceptive measurements \(y_t\) through
\[
u_t^{\rm joint}=\pi_\theta(i,\,s_{t:t+49},\,y_{0:t},\,u_{<t}^{\rm joint}).
\]
The window includes the current point and the next 49 samples. This notation subsumes internal estimates and latched offsets.

\topic{Training coordinates.} Let \(b_t,Y_t\) denote the base position and yaw-only rotation, and \(\bar b_t,\bar Y_t\) their clip counterparts. The world target is \(p^\star_{i,t}=b_0+Y_0s_t\). Suppressing time indices on positions, we measure all four endpoints as \(p_i^u=Y_t^\top(p_i-b_t)\). During training we interpolate the selected path and the other three reference positions \(\bar p_i\) to form
\begin{equation}\label{eq:upright}
g_i^u=\begin{cases}
Y_t^\top(p_i^\star-b_t), & i=i_t,\\
\bar Y_t^\top(\bar p_i-\bar b_t), & i\ne i_t .
\end{cases}
\end{equation}
The error is \(e_i^u=g_i^u-p_i^u\). For the selected point the two live translations cancel, giving
\begin{equation}\label{eq:uprighterr}
e_{i_t}^u=Y_t^\top(p_{i_t}^\star-p_{i_t}).
\end{equation}
Thus its norm equals the world-space distance. A translation of the robot by \(\delta\) with posture and heading held fixed changes this error by \(-Y_t^\top\delta\). It leaves the other three errors unchanged. This lets the controller register progress toward a distant wrist target without asking the other limbs to undo the same translation.

\topic{Posture prediction.} The predictor receives all four goals and a one-hot selection vector. With \(R_t\) the full base rotation, it converts the upright vectors to body coordinates via
\begin{equation}\label{eq:fullroot}
g_i^b=R_t^\top Y_t g_i^u .
\end{equation}
\looseness=-1 This changes the axes while preserving the choice of origin in Eq.~\eqref{eq:upright}. Unlike the ground-attached heading frame used by ResGAC~\citep{resgac}, the live upright origin follows the base in all three dimensions. The coverage statistic in Section~\ref{sec:data} separately retains world height.

\topic{Execution with onboard sensing.} Let \(s_t\) be a path point in the initial upright frame. We estimate world-frame displacement \(\widehat{\Delta b}_t\) from joint and inertial measurements and use the IMU heading \(\hat Y_t\) to update the selected goal,
\begin{equation}\label{eq:onboard}
\hat g_{i_t}^u=\hat Y_t^\top(\hat Y_0s_t-\widehat{\Delta b}_t).
\end{equation}
\looseness=-1 The initial world translation is unnecessary. With exact heading, a displacement error \(\epsilon_t\) shifts the local goal by \(-Y_t^\top\epsilon_t\). In onboard replay we hold the other three measured offsets from the start. In manual control, switching the selected limb refreshes the outgoing limb's offset. Neither mode requires the caller to specify the remaining points.

\looseness=-1 Holding the base fixed, let \(A_i\in\RR^{3\times29}\) be the endpoint position Jacobian with respect to the joints. For a limb selector \(S_i\) retaining \(d\) columns, let \(J_i=A_i S_i\). Then the local null space has dimension \(d-\operatorname{rank}(J_i)\). A single point leaves many whole-body postures possible. The policy learns to select among them using reference, contact and balance rewards, which do not guarantee stability.

\begin{table}[!htbp]
\centering
\small
\caption{Symbols used by the interface and controller.}
\label{tab:symbols}
\begin{tabular}{@{}p{.21\linewidth}p{.735\linewidth}@{}}
\toprule
Symbol & Meaning \\
\midrule
\(q\) & full 29-joint configuration \\
\(i_t\) & wrist or ankle selected by the caller \\
\(p_i,p_i^\star\) & measured and commanded world positions \\
\(p_i^u\) & measurement in the live upright frame \\
\(g_i^u\) & selected target or local posture cue \\
\(g_i^b\) & corresponding input to the predictor \\
\(e_i^u\) & signed difference \(g_i^u-p_i^u\) \\
\(b_t,\bar b_t\) & live and reference base positions \\
\(Y_t,\bar Y_t\) & live and reference yaw rotations \\
\(\mathbf m_t^{\rm EE}\) & four indicators of the selected limb \\
\(R_t\) & full base rotation from body to world \\
\(A_i,J_i\) & joint Jacobian and selected columns \\
\(v_D,u_i\) & desired task-space velocity, solved limb velocity \\
\(d,\lambda\) & number of selected joints and damping \\
\bottomrule
\end{tabular}
\end{table}

\clearpage
\section{Method}\label{sec:method}

\begin{figure}[!htb]
\centering
\includegraphics[width=\linewidth]{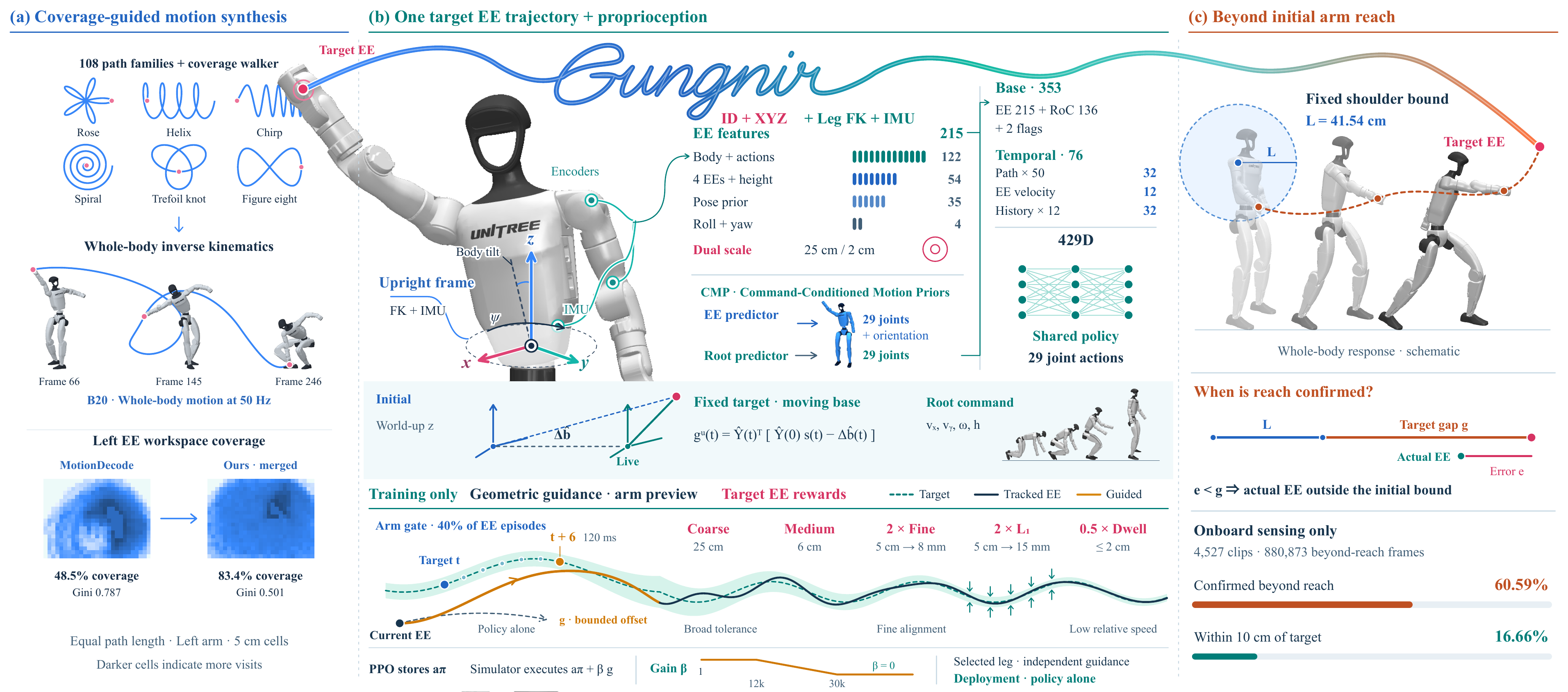}
\caption{\textbf{Whole-body control from one end-effector trajectory.}
\textbf{(a)} We sample hand paths before solving for joint motion. Heatmaps show left-hand coverage at matched path lengths. Table~\ref{tab:app-coverage} compares all four datasets.
\textbf{(b)} The end-effector and root predictors supply command-conditioned motion priors (CMP). The shared policy maps 353 base and 76 temporal features to 29 joint actions. Teacher GAC assists training.
\textbf{(c)} When a target lies \(g>0\) beyond the initial reach sphere, a tracking error \(e<g\) confirms that the wrist lies outside it. Both rates use the same 880,873 frames.}
\label{fig:framework}
\end{figure}

Figure~\ref{fig:framework} follows a wrist trajectory from training data synthesis to whole-body control and shows how we test whether the wrist moves beyond its initial reach.

\subsection{End-effector-first motion synthesis}\label{sec:data}

\begin{figure}[!htb]
\centering
\includegraphics[width=\linewidth]{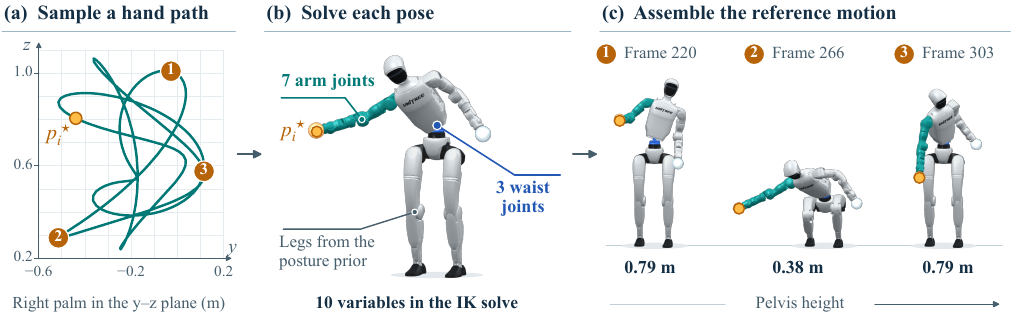}
\caption{\textbf{From a hand path to a reference clip.}
\textbf{(a)} The curve gives the right-palm targets projected onto the vertical plane.
\textbf{(b)} At target \(p_i^\star\), the inner IK solve adjusts seven arm and three waist joints. The root and legs stay fixed within each solve.
\textbf{(c)} The three numbered poses show the pelvis lowering and rising as the palm follows the curve.}
\label{fig:hand-synthesis}
\end{figure}

We combine parametric hand paths with a coverage-guided walker. We remove pelvis \(xy\) and yaw, retain world height and count arc-length-sampled visits on a \(20\times27\times29\) grid of 5\,cm cells. Appendix~\ref{sec:app-data} details the sampling and acceptance rules. We mix the resulting hand clips with retargeted motions and separate foot and rise clips. Figure~\ref{fig:hand-synthesis} shows how inverse kinematics (IK) converts a synthesized hand path into a reference clip.

\begingroup
\setlength{\parskip}{0pt plus 0.4pt}
\setlength{\abovedisplayskip}{4pt plus 1pt minus 1pt}
\setlength{\belowdisplayskip}{4pt plus 1pt minus 1pt}
\setlength{\belowdisplayshortskip}{3pt plus 1pt minus 1pt}
\setlength{\intextsep}{6pt plus 1pt minus 1pt}
\setlength{\textfloatsep}{8pt plus 1pt minus 1pt}
\setlength{\floatsep}{7pt plus 1pt}
\renewcommand{\arraystretch}{0.96}
\topic{Core IK objective.} Each sampled hand point is lifted to a robot configuration by the Motion DR per-frame IK. At frame \(i\), let \(x_i\in\RR^{10}\) be the optimized waist-plus-arm variables (3 waist, 7 tracked arm), let \(q(x_i)\) be the full configuration with \(x_i\) substituted, and let \(p_i^\star\) be the target. The solve minimizes
\begin{equation}\label{eq:ik}
\begin{gathered}
\IKResidual,\\[2pt]
\min_{x_i}\ \tfrac12\|r(x_i)\|^2
\qquad\text{s.t.}\qquad l_i\le x_i\le u_i.
\end{gathered}
\end{equation}
where \(b(x_i)=\max(x_i-u_i,0)-\max(l_i-x_i,0)\), \(d_k\) is a signed arm--torso distance, \(q_{\mathrm{ref}}(s_i)\) is the stand-to-crouch reference at depth \(s_i\), and \(l_i,u_i\) are joint limits. The first block is endpoint tracking; the second preserves temporal continuity; the third supplies a posture prior where the endpoint is underconstrained; the last two penalize joint-limit violation and penetration. We use the trust-region reflective solver in SciPy~\citep{branch1999stir,scipy} with an analytic Jacobian. Root and leg joints remain fixed during this solve. Recovery, the angle checks, the post-processing chain and all numerical defaults are given in Appendix~A. Clips are written at 50 Hz; Appendix~A reports the clip count and mean residual. This solver fits hand positions. We generate foot motions separately (Appendix~A).

\topic{Initial pose.} We draw an initial pose from a motion-capture clip, check it against the first hand target and repair it if necessary. It seeds the sequential solver and anchors the standing end of the posture reference. This use of motion capture during synthesis is independent of localization at execution time.

\subsection{Single-target whole-body coordination}\label{sec:coord}
A single policy maps a selected end-effector (EE) target or a root command (RoC) to 29 joint actions. Its base input comprises 215 EE features, 136 RoC features and two mode flags. We mask the inactive block before normalization. On EE steps we retain four root estimates from the RoC block. On RoC steps we retain the four wrist roll and yaw commands from the EE block. When arm holding is active, we also retain 24 features encoding both wrists' positions, goals and two scales of error. These features reuse existing slots.

\topic{Training objective.} We optimize discounted return with proximal policy optimization (PPO)~\citep{schulman2017proximal}. The reset distribution assigns two thirds of starts to EE and one third to RoC in expectation. An EE episode may switch to RoC at clip end. The selected endpoint receives position rewards at several scales and a dwell reward for staying close while matching target velocity. Local reference rewards guide the other limbs. Appendix~\ref{sec:app-training} details the sampling, timing and termination rules.

\topic{Training and execution.} We synthesize clips offline, learn a shared policy and guide exploration with simulator geometry during training. The policy receives a window of trajectory samples during replay. Wrist roll and yaw remain separate auxiliary joint commands.

\subsection{Constructed observations}\label{sec:observations}
The policy combines proprioception with task features computed from the current state and the command. Dense motion trackers and teleoperation systems can condition on whole-body references~\citep{beyondmimic,humanplus,twist,opentv,omnih2o2024,exbody2,twist2}. Here the agent specifies one end-effector trajectory. We supply predicted joint positions and the first two columns of the relative rotation between the current and predicted base frames. The actor has no direct access to the stored joint trajectory.

\topic{Height.} We estimate base height from the lowest extent of 33 collision geometries along gravity. On entry to EE control or reset, we latch this estimate as \texttt{root\_target\_z}. The current height can change while the latched value stays fixed.

\topic{Endpoint errors.} For each of the four slots we include \(p_i^u\), \(g_i^u\), the selection flag and two componentwise encodings of \(e_i^u\) in meters,
\begin{equation}\label{eq:eeobs}
\operatorname{clip}\!\left(\frac{e^u_i}{0.25},-1,1\right),\qquad
\operatorname{clip}\!\left(\frac{e^u_i}{0.02},-1,1\right),
\end{equation}
The coarse channel remains informative farther from the target. The fine channel resolves small deviations near it. Table~\ref{tab:obs} lists all actor inputs.

\begin{table}[!htbp]
\centering
\small
\caption{\textbf{Inputs to the shared actor.} Both branches use the wrist commands stored in the EE block. We normalize the masked branches and mode flags together before appending the temporal features. Dimensions count features after encoding.}
\label{tab:obs}
\setlength{\tabcolsep}{5pt}
\renewcommand{\arraystretch}{1.07}
\begin{tabular*}{\linewidth}{@{\extracolsep{\fill}}l>{\raggedright\arraybackslash}p{.699\linewidth}r@{}}
\toprule
\textbf{Group} & \textbf{Channels} & \textbf{Dim.} \\
\midrule
\rowcolor[HTML]{EDF3F7}[0pt][0pt]
\multicolumn{3}{@{}l@{}}{\makebox[\linewidth][l]{\bfseries A.\quad End-effector branch\hfill 215}} \\
Robot and IMU & Projected gravity, root angular velocity, joint positions and velocities & 64 \\
Action history & Previous action and EMA action residual & 58 \\
IK reference & \texttt{joint\_ref\_pred}, \texttt{pred\_ref\_ori\_error} & 35 \\
Endpoints and height & \texttt{ee\_pos\_upright}, \texttt{ee\_goal\_upright}, \texttt{ee\_error\_coarse}, \texttt{ee\_error\_fine}, \texttt{root\_height}, \texttt{root\_target\_z}, \texttt{active\_ee} & 54 \\
Wrist commands & Roll and yaw targets for each wrist & 4 \\
\addlinespace[2pt]
\rowcolor[HTML]{EDF3F7}[0pt][0pt]
\multicolumn{3}{@{}l@{}}{\makebox[\linewidth][l]{\bfseries B.\quad Root-command branch\hfill 136}} \\
Proprioception & Joint positions and velocities, base angular velocity, previous action and projected gravity & 93 \\
Joint prediction & \texttt{pred\_dof} from the root CMP predictor & 29 \\
Root prediction & \texttt{root\_delta} (3) and \texttt{height\_error} (1) & 4 \\
Root command & \(v_x, v_y, \omega_z, z^\star\) & 4 \\
Reference frame & \texttt{anchor\_ori}, the first two columns of \(R_{\rm robot}^{\top}R_{\rm ref}\) & 6 \\
\midrule
Mode flags & EE and RoC indicators & 2 \\
\textbf{Normalized base} & \(215 + 136 + 2\) & \textbf{353} \\
\addlinespace[2pt]
\rowcolor[HTML]{EDF3F7}[0pt][0pt]
\multicolumn{3}{@{}l@{}}{\makebox[\linewidth][l]{\bfseries C.\quad Actor-only temporal streams\hfill 76}} \\
Target window & Current and next 49 XYZ targets in the current upright frame, encoded \(150\to32\) & 32 \\
Endpoint velocity & XYZ finite differences for four endpoints in the upright frame (m/s) & 12 \\
History & 12 frames of 60 values each (12 endpoint errors, 12 velocities, 3 gyroscope readings, 29 actions and 4 limb flags), encoded \(720\to128\to32\) & 32 \\
\midrule
\textbf{Actor input} & \(353 + 32 + 12 + 32\) & \textbf{429} \\
\bottomrule
\end{tabular*}
\end{table}

\begin{samepage}
\topic{Temporal information.} We append three temporal streams to the normalized base (Table~\ref{tab:obs}, block~C). The target window spans the current point and 49 subsequent control instants in the current upright frame. Training drops the entire window with probability 0.10. All three streams are zero on RoC steps. A shared network with ELU activations~\citep{clevert2016elu} maps \(353+32+12+32=429\) features to joint actions. A separate critic receives 304 features including privileged reference and contact information.\par\end{samepage}

\subsection{Online reference generation}\label{sec:refgen}
The EE predictor estimates a posture compatible with the target from 93 proprioceptive and previous-action values \(o_t\), four body-frame goals \(G_t\) from Eq.~\eqref{eq:fullroot}, and four selection flags \(\mathbf m_t^{\rm EE}\). The 109 inputs predict 29 reference joint positions and a base quaternion. Let \(r_{t+1}\) denote this 33-dimensional label at the next control instant. We interpolate the stored reference on the playback clock, so a pause can repeat the current label. On EE steps we minimize
\begin{equation}\label{eq:refloss}
\mathcal L_{\rm EE}=\tfrac1{33}\mathbb E\bigl\|
 f_{\rm EE}(o_t,G_t,\mathbf m_t^{\rm EE})-N(r_{t+1})\bigr\|_2^2 ,
\end{equation}
where \(N(r)=(r-\mu)/\max(\sigma,10^{-6})\) acts componentwise. We convert predictions back to physical units for the policy.

The RoC branch uses the frozen joint predictor from standalone CMP. Separate online estimators for EE and RoC use the current observation and 24 preceding observations to predict base displacement and height error. The active estimator supplies the four shared root features.

\topic{Teacher GAC for training.}\label{sec:privileged-gac}
Fine tracking and dwell rewards concentrate near the target. Early in training, a policy may rarely visit this region. We adapt geometric admittance control (GAC)~\citep{resgac} into a training-time controller that we call \emph{Teacher GAC}. It steers rollouts toward the target by correcting the action sent to the simulator. The policy receives no supervised action labels. The simulator supplies world-frame endpoint positions, velocities and Jacobians. The policy samples an action \(a_t^\pi\), and the simulator receives
\begin{equation}\label{eq:guided-action}
\tilde a_t=a_t^\pi+\beta_k\left(b_e g_t^{\rm arms}+g_t^{\rm ankle}\right).
\end{equation}
\pagebreak[2]
For each end-effector episode \(e\), we draw a single gate \(b_e\sim\mathrm{Bernoulli}(0.4)\) for both arms. The arm term uses a six-step preview (120\,ms) and a bounded joint offset to guide a selected wrist. This provides a direction to explore even when the current wrist error is small. An unselected arm uses a weaker tracking signal. The ankle term acts only on a selected leg, independently of \(b_e\). Both terms are in action units and vanish on root-command tasks.

The gain \(\beta_k\) stays at one through PPO iteration \(12{,}000\), decreases linearly to zero at \(30{,}000\), and remains zero thereafter. The sampling probability stays fixed. PPO observes the rewards and transitions induced by the executed actions. Teacher GAC changes which states the policy visits while leaving the reference clips and reward functions unchanged. Appendix~\ref{sec:guidancemath} details the geometric solve.

\subsection{Command-Conditioned Motion Priors (CMP)}
\label{sec:cmp}

\topic{Definition.}
A \emph{command-conditioned motion prior} (CMP) is a learned mapping from the current robot state and command state to a reference pose for the next control step,
\begin{equation}\label{eq:cmp-definition}
\underbrace{\widehat r^{\rm ref}_{t+1}}_{\text{next reference pose}}
\;=\; f_\phi\bigl(
\underbrace{s_t^{\rm rob}}_{\text{current robot state}},\;
\underbrace{\kappa_t}_{\text{command state}}
\bigr).
\end{equation}
Here \(s_t^{\rm rob}\) summarizes proprioception and the previous action, and \(\kappa_t\) encodes the evolving command. The parameters \(\phi\) are learned from reference motions. The same command can thus yield different pose predictions as the robot shifts its weight.

\topic{How the prior guides control.}
At each state visited by the policy, a generator supplies the next reference pose as the training target. The prediction guides the actor's choice of action, leaving it free to deviate from the reference to maintain balance. Our AMP baseline uses the same generator to train a discriminator that scores transitions after the robot acts.

\topic{Four-dimensional root control.}
Walking sideways in a crouch requires different joint motions during descent and steady walking. In PureTwist, the actor receives \(u_t=(v_x,v_y,\omega_z,z^\star)_t\), comprising body-frame planar velocity, yaw rate and normalized target height. Every \(\Delta t=0.02\,\mathrm{s}\), an analytic generator updates its state \(h_t\) (including gait phase, heading, speed and height) and projects the joint readout \(Q\) onto the joint limits.
\begin{equation}\label{eq:cmp-dyn}
h_{t+1}=F_{\Delta t}(h_t,u_t),\quad
q^{\rm ref}_{t+1}=\Pi_{\mathcal Q}Q(h_{t+1}).
\end{equation}
We encode the updated height \(z\), speed \(s\) relative to its limit \(v_{\max}(z)\), and heading \(\psi\) as
\begin{equation}\label{eq:cmp-state}
\kappa_t=c(h_{t+1}),\qquad c(h)=\left(z,\operatorname{clip}\!\left(
\frac{s}{\max(v_{\max}(z),0.05)},-1,1\right),\frac{\psi}{\pi}\right).
\end{equation}
During descent, the predictor sees the evolving height \(z\), which can lag the target \(z^\star\) given to the actor.

\topic{Prediction and action.}
Joint positions and velocities relative to defaults, base angular velocity and the previous action give
\begin{equation}
s_t^{\rm rob}=[\delta q_t,\delta\dot q_t,\omega_t^b,a_{t-1}]\in\mathbb R^{90},\qquad
\xi_t=[s_t^{\rm rob},\kappa_t]\in\mathbb R^{93}.
\end{equation}
We normalize the reference per joint, \(r^{\rm ref}_{t+1}=N_q(q^{\rm ref}_{t+1})\), and fit Eq.~\eqref{eq:cmp-definition} after each rollout by minimizing
\begin{equation}\label{eq:cmp-pred}
\mathcal L_{\rm ref}=\frac{1}{29}\mathbb E_t
\|\widehat r^{\rm ref}_{t+1}-r^{\rm ref}_{t+1}\|_2^2
=\frac{1}{29}\mathbb E_t\|f_\phi(\xi_t)-N_q(q^{\rm ref}_{t+1})\|_2^2 .
\end{equation}
The actor combines 29 predictor features \(p_\phi(\xi_t)\) with \(o_t\in\mathbb R^{107}\), comprising proprioception, \(u_t\), estimated root displacement, orientation features and height error. Appendix~\ref{sec:cmp-amp} relates \(p_\phi\) to \(f_\phi\). The policy selects 29 joint actions and the simulator advances the robot state via \(P\).
\begin{equation}\label{eq:cmp-policy}
a_t\sim\pi_\theta(\cdot\mid o_t,p_\phi(\xi_t)),\quad
x_{t+1}\sim P(\cdot\mid x_t,a_t).
\end{equation}
PPO separately maximizes discounted task return. AMP removes \(p_\phi\) and adds a discriminator reward (Section~\ref{sec:exp-cmp}).

\topic{Transfer to the shared policy.}
Gungnir's root branch uses the PureTwist predictor frozen at update 15,300. Its end-effector branch learns a separate predictor online from the pose at the next step of the reference clip (Section~\ref{sec:refgen}).

\FloatBarrier
\endgroup
\section{Experiments}\label{sec:results}

\subsection{Large-scale writing and spatial tracking with proprioception alone}\label{sec:writing}

In Figure~\ref{fig:gungnir-writing}, the agent supplies a single right-wrist XYZ target at each 50\,Hz control step. We use the policy at PPO update 31,750 with ideal proprioceptive sensing and a frozen gated recurrent unit (GRU)~\citep{cho2014gru} for displacement estimation. Simulator positions serve only for offline analysis and rendering.

\topic{Planar writing.} All nine inscriptions span more than 1\,m in both width and height. The Japanese greeting is the widest at 4.45\,m. We measure the bounding rectangles of the unsmoothed pen-down traces in frontal projection. Their areas, computed before rounding, are \(4.13\,\mathrm{m}^2\) for \emph{Gungnir} and \(1.21\,\mathrm{m}^2\) for \emph{Biang} (\(1.18\times1.03\)\,m). Section~\ref{sec:exp-coverage} evaluates workspace coverage separately. During \emph{Biang}, the robot completed 58 strokes under alternating 50\,N lateral pushes lasting 160\,ms each at 1\,Hz. This trial does not establish a force limit.

\topic{Spatial paths.} We tested each of the five curves in Figure~\ref{fig:gungnir-writing}c at three speeds and selected the run with the lowest mean 3D wrist tracking error for each curve. The wireframes bound the target paths. The dimensions below each plot give the measured wrist span along each world axis. For example, the woven wave spans \(1.36\times3.07\times1.07\)\,m.

\clearpage

\subsection{Tracking beyond initial reach with proprioceptive feedback}\label{sec:reach}

When a wrist target lies beyond initial reach, how often can we certify that the wrist also moves beyond reach? How accurately does it track these targets?

\topic{Paired replays.} We regenerated 9,150 paths (5,150 wrist and 4,000 ankle). Starting from the recorded initial pose, Gungnir receives one XYZ trajectory at 50\,Hz, with the current point and 49 future samples. We fix the other three local offsets, center auxiliary wrist commands and disable Teacher GAC. We replay the same policy (PPO update 26,250) with kinematic self-localization (SL) from support-foot kinematics and an ideal IMU and with simulator base displacement (world-assisted replay, WA). Both conditions use the same world-frame targets for scoring (Appendix~\ref{sec:sl}).

\topic{A geometric test.} Fix the initial shoulder center \(c_0\) and let \(L=41.54\)\,cm be a conservative upper bound on shoulder-to-wrist distance. For target and measured positions \(p_t^\star,p_t\), define the gap and scalar error
\begin{equation}\label{eq:gap}
g_t=\|p_t^\star-c_0\|_2-L,\qquad e_t=\|p_t-p_t^\star\|_2.
\end{equation}
For \(g_t>0\), every fixed-shoulder solution has \(e_t\ge g_t\) by the triangle inequality. Thus \(e_t<g_t\) certifies that the measured wrist itself moved outside the initial sphere. This sufficient test allows torso motion or stepping. It neither requires a particular gait nor measures fine accuracy.

\begingroup
\setlength{\intextsep}{6pt}
\begin{figure}[!htbp]
\centering
\includegraphics[width=.88\linewidth]{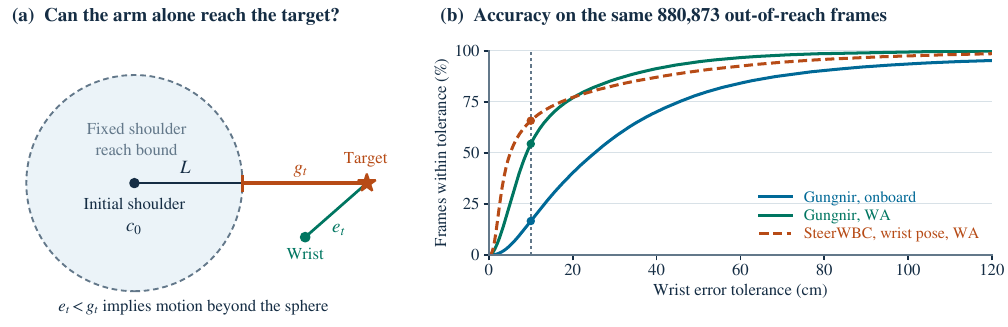}
\caption{\textbf{Reach and precision.} (a) With a fixed shoulder the error is at least \(g_t\). (b) Fraction of frames with targets beyond initial reach that meet each tolerance. Dots mark 10\,cm. Gungnir uses one checkpoint under SL and WA. SteerWBC uses WA and a wrist orientation trajectory.}
\label{fig:reach}
\end{figure}

\begin{table}[!htbp]
\centering
\caption{\textbf{Wrist targets outside the initial reach sphere on our regenerated test set.} Mean and P95 are world-space errors in cm. The last column gives the percentage of frames within 10\,cm. Bold marks the best WA entry per column.}
\label{tab:beyond}
\small
\setlength{\tabcolsep}{3.4pt}
\begin{tabular*}{.83\linewidth}{@{\extracolsep{\fill}}lrrr@{}}
\toprule
Controller and command & Mean & P95 & \(\le10\) cm\\
\midrule
\multicolumn{4}{@{}l}{\emph{Support-foot kinematic odometry (SL)}}\\
Gungnir, wrist XYZ & 38.95 & 117.14 & 16.66\\
\midrule
\multicolumn{4}{@{}l}{\emph{World-assisted replay (WA)}}\\
Gungnir, wrist XYZ & \textbf{15.50} & \textbf{51.69} & 54.42\\
SteerWBC, wrist pose (fixed orientation) & 16.05 & 70.21 & \textbf{66.98}\\
SteerWBC, wrist pose (varying orientation) & 16.93 & 74.20 & 65.74\\
SteerWBC, six poses & 24.93 & 89.75 & 52.76\\
\bottomrule
\end{tabular*}
\end{table}
\endgroup

\topic{Reach with proprioception.} Wrist targets lie beyond initial reach in 880,873 frames across 4,527 clips (\(g_t>0\)). With SL, the test certifies extension in 533,725 of these frames (60.59\%), a lower bound on the fraction with the wrist outside the sphere. Of the same 880,873 frames, 16.66\% meet the 10\,cm tolerance and 99,898 (11.34\%) meet both criteria. WA raises the certified fraction to 81.26\% and reduces mean error from 38.95 to 15.50\,cm (Table~\ref{tab:beyond}).

\topic{Wrist tracking with world assistance.} SteerWBC's public policy~\citep{zhang2026steerwbc} with time-varying wrist orientation has a larger P95 than Gungnir (74.20 vs.\ 51.69\,cm) but more frames within 10\,cm (65.74\% vs.\ 54.42\%). Fixing wrist orientation gives the highest 10\,cm rate. The curves cross (Figure~\ref{fig:reach}). Different preview horizons and policies preclude attributing the gap to command dimension alone.

\topic{Single-ankle commands.} Across 711,318 ankle frames, mean error is 74.62\,cm with SL and 15.03\,cm with WA. Gungnir receives one ankle path. SteerWBC also requires other targets in its reported ankle modes (Appendix~\ref{sec:sl}).

\clearpage

\subsection{Tracking across controllers on 9,050 clips}\label{sec:no-rise}

On the 9,050 test clips, Gungnir (PPO update 31,750) uses adaptive self-localization from proprioception (Adaptive SL, Appendix~\ref{sec:sl}) or WA. Both use the current target and 49 future samples (0.98\,s at 50\,Hz). Mean world-frame error is 16.23\,cm with Adaptive SL and 9.51\,cm with WA. The respective 10\,cm hit rates are 45.89\% and 74.53\% of scheduled frames (Table~\ref{tab:g1-no-rise}). For wrists, SteerWBC with varying orientation has a higher 5\,cm hit rate than world-assisted Gungnir (54.95\% vs.\ 42.93\%) but a larger P95 error (60.13 vs.\ 32.41\,cm).

\par\smallskip\noindent\begin{minipage}{\linewidth}
\captionsetup{type=table}
\centering
\caption{\textbf{G1 endpoint tracking on the regenerated benchmark without rising motions.} Errors (cm) and hit rates use recorded frames, except for the final column, which counts 10\,cm hits over all scheduled frames.}
\label{tab:g1-no-rise}
\begingroup
\footnotesize
\setlength{\tabcolsep}{3.55pt}
\renewcommand{\arraystretch}{0.945}
\resizebox{\linewidth}{!}{%
\begin{tabular}{@{}llrrrrrrrrrr@{}}
\toprule
 & & Recorded & \multicolumn{2}{c}{Offset-corr.\ $\downarrow$} & \multicolumn{2}{c}{World $\downarrow$} & \multicolumn{4}{c}{Hits / recorded (\%) $\uparrow$} & Scheduled\\
\cmidrule(lr){4-5}\cmidrule(lr){6-7}\cmidrule(lr){8-11}
Controller & Command & frames (\%) & Mean & P95 & Mean & P95 & 2 cm & 5 cm & 10 cm & 20 cm & 10 cm (\%)\\
\midrule
\multicolumn{12}{@{}l}{\textbf{A. All endpoints} \quad 9,050 clips \quad 1,962,479 scheduled frames} \\
METATRON & Full body & 99.47 & 34.74 & 65.43 & 18.73 & 54.84 & 1.04 & 13.37 & 45.97 & 72.84 & 45.73 \\
HoloMotion 1.4.1 & Full body & 98.71 & 54.05 & 128.35 & 49.43 & 133.78 & 0.08 & 1.95 & 12.71 & 33.42 & 12.55 \\
HoloMotion 1.5 & Full body & 98.04 & 62.48 & 167.96 & 58.23 & 157.26 & 0.15 & 2.18 & 10.79 & 27.03 & 10.58 \\
GigaBrain-WBC-0.5 & Full body & 100.00 & 77.71 & 257.75 & 87.21 & 263.70 & 0.05 & 0.80 & 5.02 & 18.42 & 5.02 \\
ProtoMotions3 & Full body & 71.77 & 54.13 & 158.87 & 53.97 & 159.37 & 0.06 & 1.01 & 6.36 & 26.67 & 4.57 \\
SONIC 1.4.1 & Full body & 21.74 & 107.75 & 255.70 & 117.23 & 266.80 & $<0.01$ & 0.03 & 0.26 & 1.81 & 0.06 \\
YAHMP & Full body & 21.62 & 28.56 & 71.57 & 31.93 & 73.23 & 0.05 & 1.17 & 8.71 & 35.57 & 1.88 \\
\addlinespace[1.6pt]
SteerWBC & Six poses & 100.00 & 25.87 & 71.41 & 25.83 & 71.40 & 5.95 & 24.56 & 41.49 & 57.69 & 41.49 \\
\addlinespace[1.6pt]
\rowcolor[HTML]{E4F3EF}Gungnir (Adaptive SL) & Single XYZ path & 100.00 & 16.23 & 47.97 & 16.23 & 47.97 & 5.62 & 19.60 & 45.89 & 74.24 & 45.89 \\
\rowcolor[HTML]{E4F3EF}Gungnir (WA) & Single XYZ path & 100.00 & \textbf{9.51} & \textbf{34.22} & \textbf{9.51} & \textbf{34.22} & \textbf{20.16} & \textbf{48.17} & \textbf{74.53} & \textbf{88.73} & \textbf{74.53} \\
\midrule
\multicolumn{12}{@{}l}{\textbf{B. Wrists} \quad 5,050 clips \quad 1,251,161 scheduled frames} \\
METATRON & Full body & 99.51 & 38.19 & 61.78 & 15.93 & 43.90 & 1.14 & 14.06 & 50.51 & 81.49 & 50.26 \\
HoloMotion 1.4.1 & Full body & 99.87 & 52.59 & 107.40 & 41.24 & 106.05 & 0.06 & 1.22 & 10.16 & 32.36 & 10.15 \\
HoloMotion 1.5 & Full body & 98.27 & 51.11 & 114.73 & 44.80 & 115.62 & 0.21 & 2.50 & 11.24 & 30.25 & 11.05 \\
GigaBrain-WBC-0.5 & Full body & 100.00 & 58.39 & 184.07 & 57.82 & 177.16 & 0.08 & 1.25 & 7.75 & 27.96 & 7.75 \\
ProtoMotions3 & Full body & 81.75 & 61.29 & 177.81 & 60.50 & 177.86 & 0.06 & 1.07 & 6.41 & 25.43 & 5.24 \\
SONIC 1.4.1 & Full body & 18.61 & 96.74 & 237.17 & 114.13 & 260.51 & $<0.01$ & 0.04 & 0.31 & 2.21 & 0.06 \\
YAHMP & Full body & 13.23 & 36.05 & 82.87 & 38.81 & 83.36 & 0.02 & 0.38 & 2.78 & 17.27 & 0.37 \\
\addlinespace[1.6pt]
SteerWBC & Six poses & 100.00 & 19.74 & 65.11 & 19.67 & 65.06 & 8.35 & 36.34 & 60.58 & 77.62 & 60.58 \\
SteerWBC & Wrist pose (varying) & 100.00 & 13.50 & 60.19 & 13.46 & 60.13 & 17.73 & \textbf{54.95} & 72.19 & 82.46 & 72.19 \\
SteerWBC & Wrist pose (fixed) & 100.00 & 12.90 & 55.24 & 12.87 & 55.16 & \textbf{18.25} & 54.17 & 72.61 & 83.51 & 72.61 \\
METATRON & Our wrist adapter & 88.72 & 76.82 & 189.32 & 80.00 & 190.46 & 0.01 & 0.17 & 1.23 & 7.62 & 1.09 \\
CEER2 & Wrist adapter & 100.00 & 59.91 & 238.59 & 59.91 & 238.59 & 0.71 & 4.43 & 18.63 & 44.19 & 18.63 \\
\addlinespace[1.6pt]
\rowcolor[HTML]{E4F3EF}Gungnir (Adaptive SL) & Single XYZ path & 100.00 & 17.20 & 50.55 & 17.20 & 50.54 & 2.36 & 15.83 & 43.26 & 72.48 & 43.26 \\
\rowcolor[HTML]{E4F3EF}Gungnir (WA) & Single XYZ path & 100.00 & \textbf{9.66} & \textbf{32.41} & \textbf{9.66} & \textbf{32.41} & 10.79 & 42.93 & \textbf{74.92} & \textbf{89.50} & \textbf{74.92} \\
\midrule
\multicolumn{12}{@{}l}{\textbf{C. Ankles} \quad 4,000 clips \quad 711,318 scheduled frames} \\
METATRON & Full body & 99.41 & 28.67 & 70.40 & 23.66 & 66.56 & 0.88 & 12.15 & 37.99 & 57.63 & 37.76 \\
HoloMotion 1.4.1 & Full body & 96.68 & 56.70 & 215.85 & 64.31 & 218.48 & 0.11 & 3.29 & 17.35 & 35.33 & 16.77 \\
HoloMotion 1.5 & Full body & 97.62 & 82.61 & 333.29 & 81.99 & 304.84 & 0.06 & 1.61 & 9.99 & 21.34 & 9.75 \\
GigaBrain-WBC-0.5 & Full body & 100.00 & 111.69 & 502.90 & 138.92 & 532.52 & $<0.01$ & 0.03 & 0.22 & 1.64 & 0.22 \\
ProtoMotions3 & Full body & 54.22 & 35.17 & 90.77 & 36.66 & 92.88 & 0.03 & 0.86 & 6.23 & 29.96 & 3.38 \\
SONIC 1.4.1 & Full body & 27.24 & 120.99 & 277.90 & 120.95 & 275.62 & $<0.01$ & 0.02 & 0.20 & 1.33 & 0.05 \\
YAHMP & Full body & 36.39 & 23.76 & 58.46 & 27.53 & 66.97 & 0.06 & 1.68 & 12.51 & 47.28 & 4.55 \\
\addlinespace[1.6pt]
SteerWBC & Six poses & 100.00 & 36.65 & 73.60 & 36.65 & 73.60 & 1.72 & 3.84 & 7.90 & 22.64 & 7.90 \\
SteerWBC & Pelvis + both ankles & 100.00 & 33.37 & 71.07 & 33.37 & 71.07 & 2.25 & 5.60 & 12.30 & 30.38 & 12.30 \\
\addlinespace[1.6pt]
\rowcolor[HTML]{E4F3EF}Gungnir (Adaptive SL) & Single XYZ path & 100.00 & 14.51 & 43.64 & 14.51 & 43.64 & 11.37 & 26.22 & 50.52 & 77.35 & 50.52 \\
\rowcolor[HTML]{E4F3EF}Gungnir (WA) & Single XYZ path & 100.00 & \textbf{9.24} & \textbf{37.45} & \textbf{9.24} & \textbf{37.45} & \textbf{36.64} & \textbf{57.38} & \textbf{73.85} & \textbf{87.37} & \textbf{73.85} \\
\bottomrule
\end{tabular}}
\par\smallskip
\begin{minipage}{\linewidth}\footnotesize
\textbf{Metrics.} B and C partition the clips in A. Bold marks the best value per column among rows with all scheduled frames recorded. Offset-corrected error removes the offset at the first paired frame (71 METATRON wrist-adapter clips lack frame zero). Hits use world-frame error. We retain failures. Missing frames count as misses in the last column.\par
\textbf{Protocols.} Commands, sensing and initialization vary (Table~\ref{tab:all-interfaces}). Full-body baselines include SONIC~\citep{sonic} and HoloMotion~\citep{holomotion1,holomotion15}. METATRON~\citep{metatron} uses no guards and its wrist adapter uses sampled reads. The CEER2~\citep{luo2026ceer2} adapter fixes the root command. GigaBrain-WBC~\citep{gigawbc} uses disturbances and scores palm sites on hand tasks except Chinese writing. ProtoMotions3~\citep{protomotions3} aligns references. YAHMP~\citep{yahmp} localizes onboard.\par
SteerWBC~\citep{zhang2026steerwbc} uses up to 0.64\,s of preview and either tracks wrist orientation or holds its initial world orientation in wrist-pose mode. Both Gungnir conditions retain a 200-frame history of estimated root motion and disable Teacher GAC.
\end{minipage}
\endgroup
\end{minipage}\par
\FloatBarrier

\subsection{From a single hand path to a continuous kitchen task}\label{sec:cleanup}

\begin{figure}[!htbp]
\centering
\includegraphics[width=\linewidth]{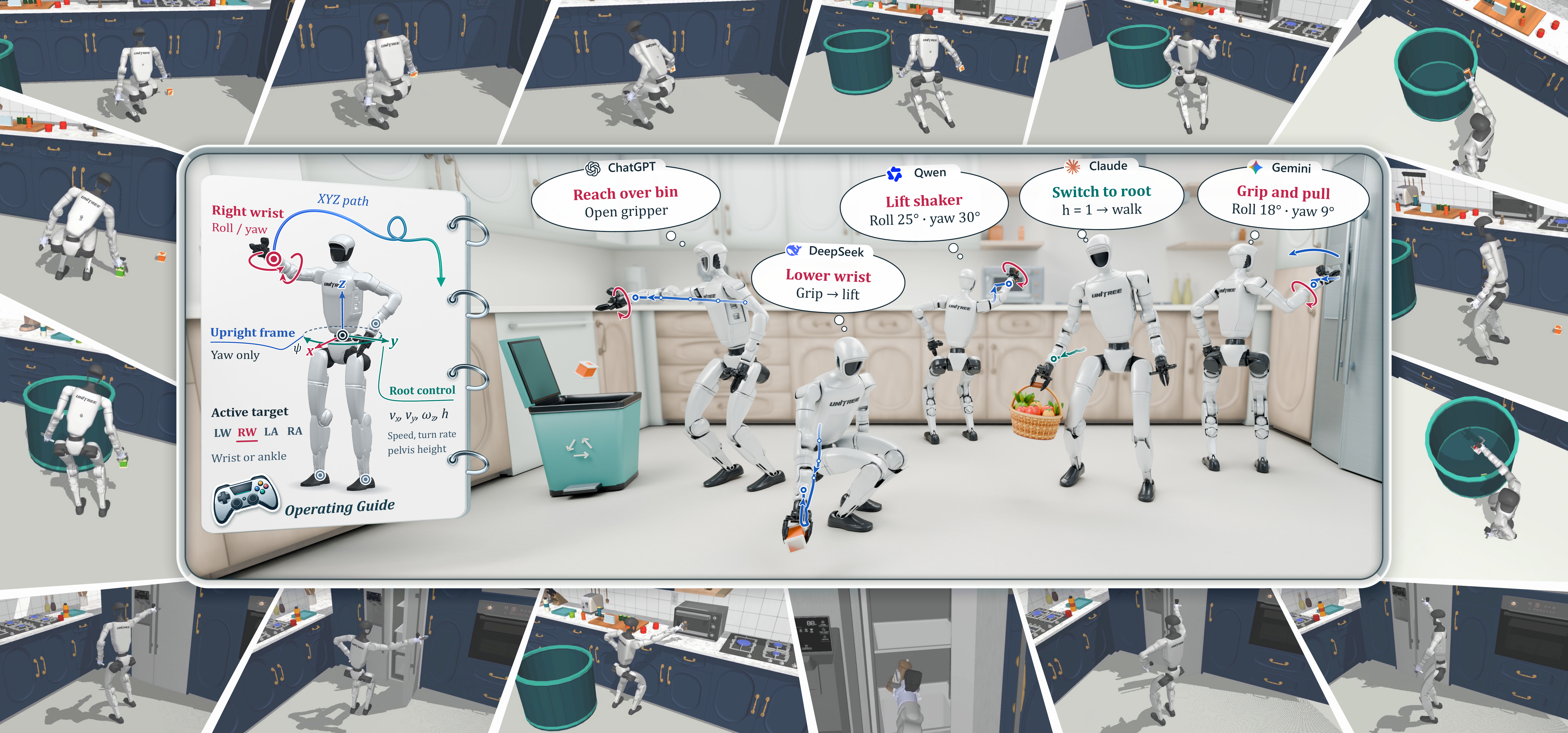}
\caption{\textbf{Combining wrist and locomotion commands in a kitchen.} The 16 outer frames show one uninterrupted MuJoCo rollout. A script switches between wrist and root commands and controls the gripper as the G1 clears three cartons and stores a shaker. The center restages five poses with illustrative commands, logos and props. Appendix~\ref{sec:cleanup-record} shows the sequence with timestamps.}
\label{fig:control-overview}\label{fig:cleanup}
\end{figure}

\topic{Single-hand reaching.} In the \emph{Direct} condition (one uncorrected hand path, no walking command), horizontal base displacement at the first gripper close command was 1.54\,m for Gungnir and 0.17\,m for METATRON~\citep{metatron}. Both missed the handle. METATRON tracked a nearby circle more closely (Appendix~\ref{sec:kitchen}).

\topic{Continuous kitchen rollout.} In Figure~\ref{fig:control-overview}, we tested whether a G1 with Dex1-1 grippers could clear three cartons from the floor and store a shaker in the refrigerator without a reset. We used a modified RoboCasa kitchen~\citep{robocasa2024} in MuJoCo~\citep{mujoco}.

\topic{Control and sensing.} A script used taught waypoints, gripper aperture and onboard head and wrist RGB-D images to issue online commands (Free mode) at 50\,Hz (PPO update 14,250). It controlled the right wrist position, roll, yaw and gripper, switching to root velocity and height commands for transport. The policy received only commands, IMU readings and joint proprioception. We used no external arm IK or motion capture. Simulator poses and external views were reserved for evaluation.

\topic{Floor pickup.} After each successful grasp the script raised the normalized root height command to 1 before walking to the bin. It switched back to wrist control to release the carton over the bin. The third carton required a second grasp. The cartons entered the bin at 30.08, 77.52 and 135.86\,s and remained there.

\topic{Refrigerator storage.} From 141.46\,s onward, the robot followed right-wrist commands without further root commands. The first pull opened the door only \(12.3^\circ\) before it swung shut. The robot then pushed the inner edge to open the door to \(90^\circ\), nudged it back to \(69.5^\circ\) and retrieved the shaker. The shaker came to rest on its side on the shelf, 2.53\,m horizontally from its starting point. The door swung open again as the hand withdrew. The robot reached around the door, pushed it shut in stages and stepped clear at 287\,s.

The script switches between wrist and root commands, unlike the single-path tests in Section~\ref{sec:reach}. This selected rollout does not estimate a success rate.
\FloatBarrier

\clearpage

\subsection{Workspace coverage and kinematic fit of generated data}\label{sec:exp-coverage}\label{sec:exp-data}
\topic{Workspace cell coverage at matched path lengths.} We compare our three-way mix of candidate paths with AMASS, BONES, LAFAN1 and MotionDecode~\citep{amass,bonesseed,lafan1,motiondecode}. We match the total path length for each hand across sources (9.02\,km left, 8.80\,km right) and sample every 5\,mm on the same 5\,cm grid. Coverage ranges from 39.3 to 48.5\% for the left hand and from 40.1 to 48.3\% for the right hand across the four datasets. Our mix covers 83.4\% and 82.4\%, respectively (Table~\ref{tab:app-coverage}).

\begin{figure}[!htbp]
\centering
\includegraphics[width=.75\linewidth]{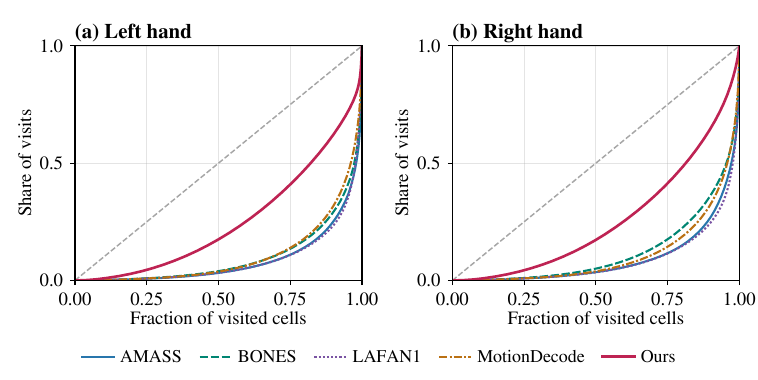}
\caption{Lorenz curves~\citep{lorenz} of visits to occupied cells at matched path lengths. We sort cells from least to most visited. Curves closer to the diagonal indicate more even sampling.}
\label{fig:main-lorenz}
\end{figure}

Visits are also more evenly distributed across the cells each source reaches (Figure~\ref{fig:main-lorenz}). The Gini coefficients~\citep{gini1921} for our mix are 0.501 (left) and 0.488 (right), compared with 0.787--0.829 and 0.754--0.822 across the four datasets.

Do the generated paths cover regions absent from all four samples? We take the union of their visited cells for each hand. Of the cells visited by our mix, 27.0\% on the left and 26.3\% on the right lie outside this union. The mix also misses some cells in the union (Appendix~\ref{sec:app-data-exp}). These figures describe candidate paths before inverse kinematics and do not establish physical reachability.

\topic{IK quality and the generated corpus.}
The hand corpus contains 4,144 solved clips at 50\,Hz with a mean position residual of 6.4\,mm. The separate v3 batch contains 10,000 clips per effector. Mean IK fitting residuals are 2.336 and 2.305\,mm for the wrists and 0.254 and 0.115\,mm for the feet. These are kinematic fitting errors. Appendix~\ref{sec:app-data-exp} details the workspace scale-up and foot-kick data.

\subsection{Teacher GAC during training and unguided evaluation}\label{sec:arm-train}
We trained two policies for 1,000 PPO updates on end-effector tasks. We varied the activation probability of the shared arm gate of Teacher GAC (0\% or 100\%), keeping guidance for the selected ankle enabled. Over training, arm guidance increased the fraction of active wrist steps within 5\,cm from 6.12\% to 15.17\% and the mean active wrist reward rate from 0.594 to 0.901. We then disabled Teacher GAC for both policies. Across 1,234 matched wrist starts, the policy trained with arm guidance had lower mean wrist error on observed steps (40.61 vs.\ 42.02\,cm) but shorter episodes (66.67 vs.\ 77.00 steps). With zero reward after termination, it earned less per scheduled step (0.232 vs.\ 0.274) over the 200-step horizon (Appendix~\ref{sec:early-gac}).

\clearpage

\subsection{CMP versus AMP on four-dimensional commands}
\label{sec:exp-cmp}

We train two standalone policies on the four-dimensional root-command task (PureTwist). CMP supplies the actor with 29 features from a predictor trained to estimate the next reference joint pose. AMP uses a discriminator reward. Both use the same analytic motion generator (Appendix~\ref{sec:cmp-amp}).

\begin{figure}[!htbp]
\centering
\includegraphics[width=.82\linewidth]{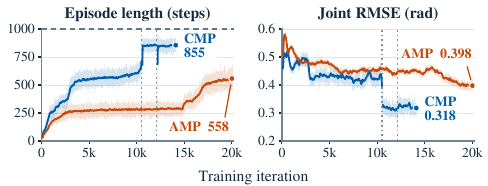}
\caption{PureTwist training. The right panel reports joint RMSE at reset. We show CMP through iteration 14,099, just before adding supine get-up commands, and the full AMP run through 19,999. Faint lines show logged values and bold lines show trailing 100-iteration means within each segment. Vertical lines mark CMP restarts. CMP uses 16,384 parallel environments and AMP uses 8,192. Figure~\ref{fig:cmp-amp-full} shows both complete histories.}
\label{fig:cmp-amp-training}
\end{figure}

\topic{Training dynamics.} Over iterations 14,000--14,099, CMP averaged 855 steps per episode and 0.318\,rad joint RMSE at reset (Figure~\ref{fig:cmp-amp-training}). From that window to iterations 19,900--19,999, AMP improved from 287 to 558 steps and its joint RMSE fell from 0.451 to 0.398\,rad. The plotted endpoints differ in both iteration count and training budget.

\topic{Checkpoint evaluation.} We use CMP checkpoint 15,300 and AMP checkpoint 19,999. Each policy runs deterministically on 88 command templates with 12 initial phases for 1,000 steps per environment, resetting after early termination. We compute RMSE across joints at each non-reset step and average over those steps.

\begin{table}[!htbp]
\centering
\caption{Standalone root control. Time-limit rates use all completed episodes (2,021 for CMP and 3,012 for AMP). Task reward excludes the AMP bonus. AMP's final discriminator scores both policies before time-step scaling.}
\label{tab:cmp-main}
\small
\begin{tabular}{@{}lrr@{}}
\toprule
Metric & CMP (ours) & AMP\\
\midrule
Mean episode length (steps) & 516.98 & 341.73\\
Episodes reaching 1,000 steps (\%) & 47.50 & 29.71\\
Mean per-step joint RMSE (rad) & 0.2364 & 0.2502\\
Task reward per step & 0.1035 & 0.1005\\
Raw AMP style score & 0.2324 & 0.2684\\
\bottomrule
\end{tabular}
\end{table}

CMP reached the time limit 17.79 percentage points more often and averaged 175.25 additional steps per episode (Table~\ref{tab:cmp-main}). AMP earned a higher raw style score \(b_t\) under its own discriminator, which does not directly assess command adherence. Unlike the velocity-conditioned locomotion discriminator of \citet{cstgate}, our discriminator receives no command.

CMP and AMP used approximately 6.0 and 3.9 billion training transitions, respectively. With one checkpoint per method, different inputs and unequal budgets, we cannot attribute the gap to the predictor alone.

\FloatBarrier

\section{Discussion and Conclusion}

One XYZ path can guide a humanoid beyond the reach of a fixed shoulder without a commanded gait or external localization. With support-foot odometry, the wrist lies outside the initial reach sphere in at least 60.59\% of frames with targets outside it. Only 16.66\% of these 880,873 frames meet the 10\,cm tracking tolerance. The gap to world-assisted replay motivates better proprioceptive displacement estimates, especially through foot slip and support changes. Testing hardware accuracy and handoffs remains future work.

\FloatBarrier

\clearpage
\appendix

\section{Data Synthesis and Core IK Details}\label{sec:app-data}

The synthesis library, Motion DR, uses a \(20\times27\times29\) grid of 5 cm cells and removes pelvis \(xy\) and yaw while keeping world height. Paths are sampled at 5 mm arc length. Let \(m\) be the number of visited cells and \(n_{(1)}\leq\cdots\leq n_{(m)}\) their positive visit counts. Coverage uses the entire grid, while the Gini coefficient measures concentration among visited cells:
\[
C=\frac{m}{15{,}660},\qquad
G=\frac{2\sum_{k=1}^{m}k\,n_{(k)}}{m\sum_{k=1}^{m}n_{(k)}}-\frac{m+1}{m}.
\] The 108 parametric families are organized in eight groups (A--H); 79 survive an exclusion list that removes grids and scans. The walker uses a 5 mm step, 25 cm turn radius and six candidate headings. The fixed path budgets are 9,016.11 m for the left hand and 8,802.70 m for the right.

The hand generator covers only part of the training mix. The final clip list includes \texttt{family/train}, \texttt{text/train}, \texttt{left\_family/train} and \texttt{left\_text/train} as synthetic hand sources, plus \texttt{foot\_kick\_20k/train}, \texttt{sixm/train} hand rows, \texttt{rise/train}, and the later \texttt{chain4/\allowbreak{}train}, \texttt{chain4\_\allowbreak{}lowband\_\allowbreak{}1h/train}, \texttt{chain4\_\allowbreak{}100k/train} and \texttt{chinese4\_20k/train} four-effector corpora; \texttt{all4/train} is excluded. The foot clips use the separate Motion DR \texttt{ankle\_track}/\texttt{foot\_track} modules, and the remaining clips include retargeted material. The 10-variable IK, coverage metric and 4,144-clip count below describe the hand source only; they do not establish coverage of feet or of the mixed corpus.

At frame \(i\), the optimization variables are the three waist joints and seven joints of the tracked arm, \(x_i\in\mathbb{R}^{10}\); root and leg joints are not inner variables. The residuals are
\begin{equation}
\IKResidual,
\end{equation}
with \(b(x_i)=\max(x_i-u_i,0)-\max(l_i-x_i,0)\). Here \(q_{\mathrm{ref}}(s_i)\) interpolates a standing and a fully crouched reference (root height, pitch and 12 leg joints) at \(s_i\in[0,1]\), with feet pinned and soles flat. The default G1 values are \(w_{\mathrm{ee}}=4000\), \(\lambda=1000\), \(\gamma=100\), \(w_{\mathrm{lim}}=300\), \(w_{\mathrm{col}}=10000\), \(m_{\mathrm{col}}=0.005\) m, \(\min_{\mathrm{ee}}=0.01\) m, \(\Delta=0.03\) m, \(\delta_{\min}=0.012\) m and a joint margin of 0.02 rad. The solve is bounded trust-region reflective least squares with an analytic palm Jacobian and \(J^\top J\)-scaled variables; the default limit is 120 function evaluations per frame.

A frame is flagged unreachable if the hand bearing leaves its hand-specific window (right \([-85^\circ,30^\circ]\), left mirrored), the knee-down rule is violated, the up angle falls below \(-85^\circ\), the torso-root angle exceeds \(60^\circ\), or the residual exceeds \(\min_{\mathrm{ee}}\). The z-branch changes the crouch depth \(s_i\) in steps of 0.12, keeps both feet pinned and solves the legs for sole flatness, and re-solves the upper body. The xy-branch first searches root yaw, then loses waist twist by multiplying the previous value by 0.70, then translates the root in xy; it re-solves the upper body after each accepted step. Post-processing performs xyz snap, sole flattening, jump insertion and stepping (root displacement above 0.10 m or yaw change above \(12^\circ\)). The reported 4,144 clips have a mean position residual of 6.4 mm.

\section{Implementation Details}\label{sec:app-impl}

The shared actor normalizes the 353 base features after masking. On EE steps the RoC block retains only the three displacement estimates and one height error. On RoC steps the EE block retains four wrist commands. Arm holding additionally fills four six-dimensional slots with the two wrists' measured positions, held goals, coarse errors and fine errors. Each slot contains two three-vectors. These entries replace padding and leave the input width unchanged.

The actor appends three temporal streams on EE steps. A \(150\to32\) network encodes the current target and the next 49 samples, all expressed relative to the current base and heading. We drop the window with probability 0.10 during training and zero it in manual control. Twelve endpoint velocities enter directly. A \(720\to128\to32\) network encodes 12 frames of errors, velocities, gyroscope readings, previous actions and limb flags. All three streams are zero on RoC steps. The critic uses a separate 304-dimensional input. On RoC steps its 170 root-task entries are followed by 48 slots for arm features including padding, a hold indicator and zero padding up to the final four shared entries.

\begin{table}[!htbp]
\centering
\small
\caption{Inputs to the shared actor. On EE steps the policy observes four goal slots, with one selected for spatial tracking. The three temporal streams are zero on RoC steps.}
\label{tab:branches}
\begin{tabular}{@{}p{.16\linewidth}p{.15\linewidth}p{.63\linewidth}@{}}
\toprule
Branch & Dimension & Role \\
\midrule
EE base & 215 & four targets, flags, errors, proprioception, predictor descriptors, wrist roll/yaw \\
RoC base & 136 & root proprioception, predicted DOF/root descriptors, command, anchor orientation \\
Task flag & 2 & masked mode selection \\
Base total & 353 & normalized by one shared normalizer \\
Target window & 150 $\to$ 32 & current and 49 subsequent samples in the live upright frame \\
Endpoint velocity & 12 & four upright-frame XYZ finite differences \\
History & 720 $\to$ 32 & 12 frames of errors, velocities, gyro, actions and limb flags \\
Encoder input & 429 & base + future embedding + velocity + history embedding \\
Action & 29 & joint-position targets \\
Critic & 304 & stored reference, contact and mode features \\
\bottomrule
\end{tabular}
\end{table}

The task flag selects EE or RoC. The limb flag identifies the point receiving the spatial precision objective on EE steps. A shared random gate controls the arm branch of Teacher GAC. Wrist roll and yaw have their own rewards in both tasks. Unselected wrists also receive local position and velocity rewards.

\section{Teacher GAC and evaluation}\label{sec:app-gac}
\subsection{Teacher GAC during rollout collection}\label{sec:guidancemath}
For a selected endpoint \(i\), let \(\mathbf e_t=p_t^\star-p_t\) be its world-frame position residual, \(v_t\) its measured velocity and \(J_i=A_iS_i\) its limb Jacobian. Define \(D_\lambda(J)=J^\top(JJ^\top+\lambda^2 I)^{-1}\) and let \(\mathcal C_b(x)\) clip each component to \([-b,b]\).

\topic{Selected wrist.} At 50\,Hz we preview the active target displacement \(d_t=p^\star_{t+6}-p^\star_t\) along the playback clock. Held targets have zero displacement. The error and displacement together point from the current wrist to the future target. With the five columns for shoulder, elbow and wrist pitch, the update is
\begin{equation}\label{eq:wristpreview}
\delta_t=D_{0.075}(J_i)\big[0.60(\mathbf e_t+d_t)-0.04v_t\big].
\end{equation}
Wrist roll and yaw remain under policy control. We retain small errors near a stationary goal and shed past offsets faster when the error or target motion is large. Specifically,
\begin{equation}\label{eq:wristmemory}
\begin{gathered}
s_t=\operatorname{clip}\big((\|\mathbf e_t\|+\|d_t\|-0.01)/0.05,0,1\big),\qquad
\eta_t=0.025+0.095s_t,\qquad \ell_t=0.001+0.279s_t,\\[2pt]
m_t=\mathcal C_B\big(m_{t-1}+\mathcal C_{\eta_t}(\delta_t-\ell_t m_{t-1})\big).
\end{gathered}
\end{equation}
The joint offset \(m_t\) is bounded by 0.4\,rad at the shoulder and elbow and 0.1\,rad at wrist pitch. It resets at episode boundaries, on deselection, and when Teacher GAC is disabled. The preview branch uses the raw wrist error down to zero.

\topic{Selected ankle.} We zero \(\mathbf e_t\) within 5\,mm and retain velocity damping. With \(\Delta t=0.02\) s, \(M=1.5\), \(K_p=5000\) and \(K_d=4\sqrt{K_pM}\), the desired velocity is
\begin{equation}\label{eq:vd}
v_D=\operatorname{clip}_{\|\cdot\|\leq 1\,{\rm m/s}}\left(v_t+\frac{\Delta t}{M}(K_p \mathbf e_t-K_d v_t)\right).
\end{equation}
With \(\lambda=0.0025\), the damped least-squares update~\citep{wampler1986dls} is
\begin{equation}\label{eq:dls}
u_i=J_i^\top(J_iJ_i^\top+\lambda^2I)^{-1}v_D,\qquad
\Delta q_i=\operatorname{clip}(\Delta t\,u_i,-0.05,0.05).
\end{equation}
We divide each joint increment by its action scale and clip the resulting guidance to \([-2,2]\) before applying Eq.~\eqref{eq:guided-action}. The implementation adds the increment to a copy of the sampled action. The PPO buffer retains the policy sample. No supervised target is constructed from the assisted action.

\topic{Unselected arms.} For each unselected wrist we use the upright-frame error and its negative finite difference in place of \(\mathbf e_t,v_t\) in Eq.~\eqref{eq:vd}. We rotate the desired velocity by the current yaw, exclude wrist roll and yaw from the solve, and use \(0.5\,\mathcal C_{0.025}(\Delta t\,u_i)\) rad. Thus the maximum increment is 0.0125\,rad per joint before action scaling. Manual override bypasses Teacher GAC.

\subsection{Early training with and without the arm branch of Teacher GAC}
\label{sec:early-gac}
We varied the shared arm gate, keeping the selected ankle branch enabled in both runs. This intervention includes assistance to the unselected arm. Both runs used identical initial actor parameters, seed 42, a common subset of 31,700 clips and \(2{,}048\times24\) environment steps per PPO update. We disabled root-command resets and held the last frame at clip end. Every logged step had a single active wrist or ankle. The gain stayed at one throughout. This experiment tests the two extreme probabilities before annealing. It does not evaluate the default 0.4 schedule.

\topic{Training measurements.} We sum the weighted coarse, medium, fine and \(L_1\) position terms, dwell, hold and both velocity terms before time integration. We average this rate over the steps on which the designated effector is active. Inactive-limb and whole-body terms are excluded. Distances are Euclidean errors in the simulator world frame. During the last 100 updates the wrist reward was 0.516 without arm guidance and 0.684 with it. The mean errors in that window were 54.65 and 51.20\,cm. The distribution of visited states changes during learning, so training means do not measure accuracy on a fixed test set.

\begin{table}[!htbp]
\centering\small
\caption{Effect of the Teacher GAC arm gate. Columns give the activation probability during training. We disable Teacher GAC for both policies at evaluation.}
\label{tab:armguide}
\begin{tabular}{@{}lrr@{}}
\toprule
Training probability & 0\% & 100\%\\
\midrule
\multicolumn{3}{@{}l}{\textit{Training, all 1,000 updates}}\\
Active wrist reward rate & 0.594 & 0.901\\
Fine wrist term & 0.0104 & 0.0500\\
Wrist steps within 2\,cm (\%) & 1.18 & 5.49\\
Wrist steps within 5\,cm (\%) & 6.12 & 15.17\\
Mean wrist error (cm) & 41.26 & 34.59\\
Active ankle reward rate & 0.851 & 0.875\\
\midrule
\multicolumn{3}{@{}l}{\textit{Unguided evaluation, 1,234 wrist starts}}\\
Reward per scheduled step & 0.274 & 0.232\\
Reward per observed step & 0.711 & 0.697\\
Mean observed steps & 77.00 & 66.67\\
Completed 200 steps (\%) & 19.45 & 16.61\\
Mean observed wrist error (cm) & 42.02 & 40.61\\
\bottomrule
\end{tabular}
\end{table}

\topic{Unguided evaluation.} After 1,000 updates, we evaluated both policies deterministically with a fresh seed (1234) on the same clip bank. We matched initial clip, frame, effector, joint configuration and target across 2,048 starts, including 814 ankle starts. We disabled Teacher GAC. We retained each initial episode for at most 200 steps and assigned zero reward after termination. The observed-step error excludes the remaining steps. As Table~\ref{tab:armguide} shows, the guided policy had lower observed wrist error but shorter episodes. Its fixed-horizon wrist reward was 15.2\% lower. Fixed-horizon ankle rewards were 0.170 in both groups. One training seed per condition limits conclusions about transfer.

\subsection{Historical four-limb controller}
Table~\ref{tab:gac} isolates immediate geometric feedback by toggling it on a single historical checkpoint with identical policy weights. All four limbs receive feedback in C4. F4 disables it. This comparison measures the effect of assistance during execution. The Teacher GAC experiment in Section~\ref{sec:arm-train} uses two separately trained policies. Differences in platforms and target specifications also preclude direct error comparisons with CEER~\citep{ceer}, ResGAC~\citep{resgac} and PolicyIK~\citep{policyik}.

\begin{table}[!htbp]
\centering
\small
\caption{Historical GAC4 four-limb checkpoint (not the current model), geometric correction off (F4) and on (C4). Mean tracking error in cm.}
\label{tab:gac}
\begin{tabular}{@{}lrrr@{}}
\toprule
 & Correction off (F4) & Correction on (C4) & \(\Delta\) \\
\midrule
Wrists & 11.6 & 6.7 & \(-42.2\%\) \\
Right foot & 21.6 & 12.7 & \(-41.2\%\) \\
Left foot & 25.0 & 19.0 & \(-24.0\%\) \\
All four & 18.9 & 17.5 & \(-7.4\%\) \\
\bottomrule
\end{tabular}
\end{table}

\section{Training and Reward Details}\label{sec:app-training}

\topic{Optimization.} Joint training uses six GPUs with 8,192 environments each and 24 steps per rollout. PPO uses \(\gamma=0.99\), generalized advantage estimation~\citep{schulman2015gae} with \(\lambda=0.95\), clipping at 0.2, five epochs, four mini-batches, entropy coefficient 0.005 and gradient clipping at 1.0. The adaptive KL schedule starts at \(10^{-3}\). The actor and critic each use hidden widths \(1024,768,512,256,128\) with ELU activations. Checkpoints are saved every 250 updates. Iterations below count absolute updates across resumptions. The Gungnir checkpoint evaluated in Appendix~\ref{sec:sl} precedes the introduction of the six-step wrist preview in Teacher GAC described in Appendix~\ref{sec:guidancemath}.

\topic{Task sampling.} Resets first select EE with probability \(17/27\). An independent 10\% override assigns a static EE task sampled from a high-failure bin, giving an expected \(2:1\) ratio of EE to RoC starts. At clip end, 80\% of EE episodes hold the last frame and 20\% switch to RoC. The reset ratio therefore need not equal the fraction of steps in each mode. Wrist and ankle clips can pause up to four times for 10--100 steps, excluding rises. Between updates 1,000 and 5,000 the playback speed range expands from \(1\times\) to \(0.2\)--\(3.0\times\). In both modes we interpolate joint position targets at simulation substeps to introduce up to 12\,ms of execution delay, with the limit increasing over the same interval.

\topic{Predictors and commands.} We update the EE posture predictor on EE steps. The RoC joint predictor (\(93\to512\to256\to128\to29\)) remains fixed at standalone CMP update 15,300. Each task trains a separate \(25\times93\to4\) estimator online using 24 previous frames and the current frame. The displacement target spans ten steps. Wrist roll and yaw share a 3--8\,s refresh clock. We sample neither hand, only the right, only the left, or both with probabilities \(0.40,0.15,0.15,0.30\), respectively. Unselected axes receive neutral commands. Appendix~\ref{sec:app-twist} gives the separate timing of the root commands.

\topic{Endpoint rewards.} The current configuration has 64 reward terms and seven termination terms. For the selected wrist or ankle we use coarse and medium position kernels with widths 0.25 and 0.06\,m and unit weights. The medium kernel was already active for the checkpoint in Appendix~\ref{sec:sl}, before wrist preview. The fine Gaussian width anneals from 0.05 to 0.008\,m and the \(L_1\)-style scale from 0.05 to 0.015\,m, both with weight 2. Define the world-space residual \(\mathbf e_t=p_{i_t}^\star-p_{i_t}\) and its finite difference \(\dot{\mathbf e}_t=(\mathbf e_t-\mathbf e_{t-1})/\Delta t\) on consecutive valid steps for the same clip and limb. The weighted dwell term is
\[
0.5\,\mathbf{1}\{\|\mathbf e_t\|\le0.02\}\exp(-\|\dot{\mathbf e}_t\|^2/0.15^2).
\]
A wrist moving with its target can thus earn the full dwell reward. Separate terms reward holding still near the target (3.0) and tracking world velocity (coarse and fine, 0.25 each), and penalize changes in residual velocity (\(-0.25\)). Reference joint position and velocity have weights 1.0 and 0.3. Joint and waist/hip hinge terms have weights \(-0.5\) and \(-1.0\) with bands 0.35 and 0.20\,rad, respectively. Generic reference terms exclude the active chain and commanded wrist axes where applicable.

\topic{Endpoint termination.} Beginning at the first step, we compare reference and measured forward kinematics (FK), each in its own upright frame. The limit is 0.25\,m, or 0.50\,m on rise clips. For a selected wrist this termination requires both a three-dimensional deviation above the limit and a world-space command error above 0.15\,m for that wrist. A selected ankle uses only the absolute vertical deviation in the upright frame. Manual free control disables this termination. These thresholds do not define evaluation success.

Inactive limbs receive a coarse endpoint kernel (weight 1.0), a pose-reference term (weight 1.0), and wrist-specific position/velocity terms; their direct-distance regularizer used in earlier drafts is retired. Both arms have \texttt{inactive\_wrist\_pos\_coarse/fine/L1} weights \(1.0/2.0/1.0\), \texttt{inactive\_wrist\_vel\_coarse/fine} weights \(0.25/0.25\), and the inactive-wrist pitch hinge weight \(-0.5\). Wrist commands are active on both modes: roll and yaw tracking have weights \(1.0\) each, and each also has a fine-tuned Gaussian term of weight \(1.0\). The two-wrist relative tracking terms on RoC rows have weights \(1.0/2.0\) for coarse/fine position and \(0.25/0.25\) for coarse/fine velocity. Motion tracking terms have weights \(0.5,0.5,1,1,1,1\) for global root position/orientation and body position/orientation/linear velocity/angular velocity; \texttt{com\_over\_support} has weight \(0.5\), the world root-position regularizer \(-0.05\), the active-ankle height fallback \(-0.2\), and the landing-impact term \(-10^{-5}\). The shared safety terms are action-rate \(L_2\) (\(-0.1\)), EMA action-rate (\(-1.0\)), joint limit (\(-10.0\)), self-collisions (\(-10.0\)) and the electrical-power cost (\(-10.0\)). The five inactive-wrist position and velocity weights above are multiplied by \(0.25+0.75\,\mathrm{clip}((k-1000)/4000,0,1)\) at update \(k\).

\topic{Root-command rewards.} The RoC branch uses the RootOnlyControl PureTwist reward set, gated to RoC rows. Its principal terms are root height (1.0, \(\sigma=0.15\)), root \(xy\) (0.5, \(\sigma=0.5\)), body-frame root speed (2.0, \(\sigma=0.5\)), yaw (0.5), tilt (0.5) and full root orientation (1.0, \(\sigma=0.4\)). Reference pose/velocity terms use weights 1.0/0.5; the reference-pose hinge is \(-0.5\) (band 0.35\,rad) and the waist/hip hinge is \(-1.0\) (band 0.20\,rad). The additional RoC wrist-hold/still-root term has weight \(3.0\). Regularizers include root \(xy\) displacement (\(-10.0\)), lying-limb force (\(-0.5\)), supine pose (\(-0.5\)), get-up orientation/waist/hip terms (\(-0.5\) to \(-1.0\)), and the shared safety terms. Table~\ref{tab:twist-rewards} lists the principal RoC terms. Appendix~F gives the command generator and its relation to CMP/AMP.

\topic{Teacher GAC schedule.} The default run uses \(\Pr(b_e=1)=0.4\) and \(\beta_k=\operatorname{clip}((30000-k)/18000,0,1)\), where \(k\) is the absolute PPO iteration including any updates before resumption. The two probabilities in Section~\ref{sec:arm-train} apply only to the short ablation.

\subsection{Tracking from a single trajectory}\label{sec:sl}

\topic{Test data.} We regenerated the test trajectories for the G1 evaluations in Sections~\ref{sec:reach} and~\ref{sec:no-rise}. The full set contains 4,000 wrist and ankle trajectories across six box sizes (0.8--6.0\,m), 5,000 clips comprising 3,000 wrist paths and 2,000 foot motions, 50 Chinese handwriting trajectories and 100 rising motions. Removing the rising motions leaves 5,050 wrist and 4,000 ankle clips for Table~\ref{tab:g1-no-rise}. We use the same target identifiers across controllers within each panel.

\topic{Initialization and inputs.} The paired SL and WA replays in Section~\ref{sec:reach} use the same frozen policy at PPO update 26,250. The following initialization and scoring rules apply to these paired replays. We initialize the robot at the recorded first pose with zero velocity. For each clip we extract one trajectory offline by applying forward kinematics (FK) to the selected wrist-yaw or ankle-roll link origin. This extracted XYZ path is the command and the scoring target. After initialization, Gungnir receives no reference joint states, base trajectory, orientations, contact labels or other limb trajectories. The actor sees a window of 50 samples including the present point (0.98\,s ahead at 50\,Hz). Preview wraps at clip boundaries. We score one traversal, including the initial frame, and hold the three other endpoints' initial local offsets. We disable Teacher GAC and center the auxiliary wrist commands.

\topic{What the sensors supply.} For support-foot kinematic odometry (SL) we use ideal IMU orientation, angular velocity and joint measurements. FK with zero base translation yields both ankles' offsets. We use the lower ankle as the support foot. While support is unchanged, we accumulate the negative horizontal change in its offset. We skip the increment at a support change. Kinematic height relative to the initial value supplies vertical displacement. Equation~\eqref{eq:onboard} converts the path to the current upright frame. Ground-truth base translation is reserved for scoring. In world-assisted replay (WA) the target transformation instead uses the simulator displacement. These runs differ from earlier replays that clamped the preview at clip end.

\topic{Scoring.} Each row in Table~\ref{tab:sl} pools the framewise Euclidean distance to the commanded position before acting. We match dataset identifier, clip fingerprint, effector and length across conditions. All 1,981,971 frames enter the aggregate. We impose no reference-height, joint imitation or tilt filter. Completion does not establish the absence of falls. We do not infer a trajectory success rate from framewise tolerances.

\begin{table}[!htbp]
\centering\small
\caption{\textbf{Tracking on all 9,150 regenerated clips (Section~\ref{sec:reach}, Gungnir update 26,250).} Each group uses the same target frames. Errors are in cm. The four rightmost columns give the percentage of frames within each tolerance in cm. SteerWBC rows use its public demonstration model. Its ankle settings also specify the pelvis and the other ankle.}
\label{tab:sl}
\setlength{\tabcolsep}{3pt}
\fontsize{9}{10.9}\selectfont\begin{tabular*}{\linewidth}{@{\extracolsep{\fill}}lllrrrrrr@{}}
\toprule
Controller & Supplied path & Base & Mean & P95 & \(\le 2\) & \(\le 5\) & \(\le 10\) & \(\le 20\)\\
\midrule
\multicolumn{9}{@{}l}{\emph{All targets (1,981,971 frames)}}\\
Gungnir & One wrist or ankle XYZ & SL & 47.05 & 163.56 & 3.45 & 11.18 & 25.69 & 47.94 \\
Gungnir & One wrist or ankle XYZ & WA & 13.80 & 46.40 & 12.72 & 31.77 & 57.99 & 78.79 \\
\midrule
\multicolumn{9}{@{}l}{\emph{All wrist targets (1,270,653 frames)}}\\
Gungnir & One wrist XYZ & SL & 31.61 & 94.95 & 1.51 & 8.94 & 26.59 & 51.25 \\
Gungnir & One wrist XYZ & WA & 13.12 & 44.83 & 7.38 & 29.56 & 61.77 & 82.33 \\
SteerWBC & Wrist pose (fixed orient.) & WA & 13.52 & 60.30 & 17.98 & 53.38 & 71.61 & 82.50 \\
SteerWBC & Wrist pose (varying orient.) & WA & 14.10 & 64.29 & 17.47 & 54.14 & 71.19 & 81.42 \\
SteerWBC & Six poses & WA & 20.23 & 70.50 & 8.24 & 35.82 & 59.75 & 76.76 \\
\midrule
\multicolumn{9}{@{}l}{\emph{Wrist targets beyond initial reach (880,873 frames)}}\\
Gungnir & One wrist XYZ & SL & 38.95 & 117.14 & 0.55 & 4.54 & 16.66 & 40.23 \\
Gungnir & One wrist XYZ & WA & 15.50 & 51.69 & 5.56 & 24.81 & 54.42 & 76.91 \\
SteerWBC & Wrist pose (fixed orient.) & WA & 16.05 & 70.21 & 17.17 & 50.09 & 66.98 & 78.60 \\
SteerWBC & Wrist pose (varying orient.) & WA & 16.93 & 74.20 & 15.86 & 49.35 & 65.74 & 77.17 \\
SteerWBC & Six poses & WA & 24.93 & 89.75 & 5.97 & 29.21 & 52.76 & 71.35 \\
\midrule
\multicolumn{9}{@{}l}{\emph{All ankle targets (711,318 frames)}}\\
Gungnir & One ankle XYZ & SL & 74.62 & 352.23 & 6.93 & 15.17 & 24.10 & 42.02 \\
Gungnir & One ankle XYZ & WA & 15.03 & 48.18 & 22.26 & 35.70 & 51.25 & 72.47 \\
SteerWBC & Pelvis + both ankles & WA & 33.37 & 71.07 & 2.25 & 5.60 & 12.30 & 30.38 \\
SteerWBC & Six poses & WA & 36.65 & 73.60 & 1.72 & 3.84 & 7.90 & 22.64 \\
\bottomrule
\end{tabular*}
\end{table}

\topic{Comparison protocol.} We retain SteerWBC's public demonstration controller and native simulation~\citep{zhang2026steerwbc} (repository \texttt{SteerWBC/steerwbc.github.io}, revision \texttt{23bca44}). It uses sparse time offsets ranging from \(-8\) to \(+32\) control steps, with 0.64\,s of preview. The fixed-orientation wrist pose condition holds the first world orientation throughout via the native pose interface. The six poses specify the pelvis, head, both wrists and both ankles. We score only the designated endpoint. To match the 46\,mm wrist offset in our target convention, we shift the 51\,mm model's FK target by \(-5\)\,mm along the wrist-pitch link's local \(x\)-axis. We leave its measured link and dynamics unchanged. The comparisons use the same task paths, not identical dynamics or temporal observations. They evaluate the released demonstration on our data and do not reproduce the original paper's benchmark.

\topic{Reach analysis.} We fix the ipsilateral shoulder-pitch center at its initial position and sum the link lengths to the wrist-yaw origin. We take the longer wrist variant for both controllers (\(L=0.415394\)\,m). The resulting ball is an outer bound. Joint limits can make some points inside it unreachable. At \(g_t>0.25\)\,m there are 530,429 frames across 2,451 paths. Mean error and P95 are 52.02 and 154.92\,cm with proprioception, 19.47 and 61.53\,cm with WA, and 22.72 and 91.49\,cm for the WA wrist-pose baseline. On those same frames the fractions within 10\,cm are 6.05\%, 44.99\% and 54.76\%, respectively. The geometric test becomes easier as the gap grows, even as metric accuracy deteriorates. We report both for this reason.

\topic{Adaptive proprioceptive odometry.} In Section~\ref{sec:no-rise}, both Gungnir conditions use the same policy at PPO update 31,750 and start from the reference pose. Adaptive SL estimates displacement from ideal IMU measurements and joint kinematics using 28 candidate contact points across both soles. On ankle tasks we blend the kinematic estimate with the previous output of a frozen GRU. The GRU weight is \(1-0.9s\), where \(s\) denotes support confidence. Relative offsets computed by subtracting simulated base position from link positions are equivalent to FK. We use no ground-truth displacement, velocity or contact labels to correct the estimate. WA uses simulator base displacement to transform the targets. Both conditions score the measured endpoint in world coordinates.

\section{Data-generation experiment details}\label{sec:app-data-exp}

\subsection{Coverage study: full per-hand table}
Table~\ref{tab:app-coverage} compares the four datasets, two generator components and our equal three-way mix. AMASS, BONES and LAFAN1 use G1 retargets. Each source uses the same grid and 5\,mm sampling interval. Total path lengths match the per-hand budgets within 0.24\%. The number of motions varies with clip duration. Section~\ref{sec:app-mix} details the components and budgets.

\begin{table}[!htbp]
\centering
\small
\caption{Hand coverage and visit concentration at matched path lengths. \(C\) is grid coverage (\%), \(G\) is the Gini coefficient, and \(F_{50}\) is the smallest fraction of occupied cells accounting for half of all visits. Top 1\% gives the share of visits to the busiest 1\% of occupied cells. IoU gives the intersection over union of occupied cells with each dataset for the same hand. \(F_{50}\), Top 1\% and IoU are percentages. The mix has no single clip count.}
\label{tab:app-coverage}
\setlength{\tabcolsep}{3.1pt}
\fontsize{8.4}{10.5}\selectfont
\begin{tabular}{@{}llrrrrrrrrrr@{}}
\toprule
 & & & & & & \multicolumn{2}{c}{Concentration} & \multicolumn{4}{c}{IoU with each dataset} \\
\cmidrule(lr){7-8}\cmidrule(l){9-12}
Source & Hand & Clips & km & \(C\) & \(G\) & \(F_{50}\) & Top 1\% & AMASS & BONES & LAFAN1 & MotionDecode \\
\midrule
AMASS & L & 1,389 & 9.012 & 39.3 & 0.828 & 2.0 & 40.7 & -- & 63.1 & 56.5 & 64.3 \\
BONES & L & 2,471 & 9.020 & 48.2 & 0.800 & 2.7 & 36.3 & 63.1 & -- & 61.4 & 68.2 \\
LAFAN1 & L & 169 & 9.016 & 40.2 & 0.829 & 2.3 & 33.8 & 56.5 & 61.4 & -- & 61.1 \\
MotionDecode & L & 378 & 9.011 & 48.5 & 0.787 & 3.9 & 28.7 & 64.3 & 68.2 & 61.1 & -- \\
Uniform fill & L & 17,313 & 9.016 & 77.6 & 0.171 & 38.0 & 1.9 & 49.3 & 56.9 & 46.5 & 62.4 \\
Chained families & L & 2,058 & 9.016 & 86.7 & 0.511 & 18.9 & 4.4 & 44.7 & 52.7 & 43.4 & 53.3 \\
\rowcolor[HTML]{E4F3EF}
Three-way mix (ours) & L & -- & 9.016 & 83.4 & 0.501 & 17.9 & 15.7 & 46.8 & 55.1 & 45.5 & 58.1 \\
\midrule
AMASS & R & 1,369 & 8.801 & 44.1 & 0.814 & 2.8 & 36.5 & -- & 65.9 & 56.6 & 65.0 \\
BONES & R & 2,336 & 8.802 & 48.3 & 0.754 & 4.5 & 29.1 & 65.9 & -- & 61.4 & 69.9 \\
LAFAN1 & R & 169 & 8.803 & 40.1 & 0.822 & 2.3 & 35.2 & 56.6 & 61.4 & -- & 61.7 \\
MotionDecode & R & 364 & 8.782 & 48.3 & 0.781 & 4.2 & 26.7 & 65.0 & 69.9 & 61.7 & -- \\
Uniform fill & R & 17,790 & 8.803 & 75.2 & 0.177 & 37.5 & 1.9 & 55.1 & 58.1 & 47.2 & 64.1 \\
Chained families & R & 2,086 & 8.803 & 85.8 & 0.512 & 18.8 & 4.4 & 50.2 & 52.9 & 43.6 & 54.3 \\
\rowcolor[HTML]{E4F3EF}
Three-way mix (ours) & R & -- & 8.803 & 82.4 & 0.488 & 18.7 & 7.7 & 52.3 & 55.4 & 45.5 & 58.6 \\
\bottomrule
\end{tabular}
\end{table}

\topic{Overlap with all four samples.} The union of the four matched samples contains 9,941 left-hand and 10,048 right-hand cells. Our mix visits 13,064 and 12,897 cells, including 3,532 and 3,390 outside the respective unions. It misses 409 and 541 cells inside them. This analysis pools four separate budgets to identify shared regions. It does not treat the union as another matched-length dataset.

\topic{Path length and coverage.} The full unbudgeted real corpus has 20,000 clips per hand (124.05 and 122.09\,km) and covers 69.8\% and 66.0\% of the grid. Its left-hand Gini coefficient is 0.859. We remove pelvis \(xy\) and yaw while retaining world height as in Section~\ref{sec:data}.

\subsection{Generator components and merge budgets}\label{sec:app-mix}
The three-way merge splits each hand's path budget between the real corpus, chained family curves and even-fill pursuit; each component is regenerated at its share and the exact-5-mm visit grids are summed element-wise. It is a budget allocation, not interpolation, and the merged result is what enters the IK stage. Table~\ref{tab:app-mix} reports all three mixes used in the study.

\begin{table}[!htbp]
\centering
\small
\caption{Generator-component and merge-budget comparison at the matched path budget. Even fill and chained are not IK-validated; pure rows are component controls.}
\label{tab:app-mix}
\begin{tabular}{@{}lrrrr@{}}
\toprule
Mix / component & \(C_L\) & \(G_L\) & \(C_R\) & \(G_R\) \\
\midrule
Real corpus (pure) & 45.1 & 0.805 & 47.8 & 0.636 \\
Chained families (pure) & 86.7 & 0.511 & 85.8 & 0.512 \\
Even fill 25 cm (pure) & 77.6 & 0.171 & 75.2 & 0.177 \\
Three-way, 1/3 each & 83.4 & 0.501 & 82.4 & 0.488 \\
Half real, quarter chain, quarter even & 82.1 & 0.586 & 81.1 & 0.544 \\
Half real, half even & 77.6 & 0.507 & 75.2 & 0.459 \\
\bottomrule
\end{tabular}
\end{table}

The even fill is smooth but is a 25 cm-radius grid pursuit with no arm-reach, joint-limit or self-collision check; the chained curves can have pen-up jumps. Their low Gini values are coverage ceilings, not deployable robot motion. We use the equal three-way mix in the main comparison.

\subsection{IK quality and scale-up batches}
The main hand-source corpus has 4,144 clips, 50 Hz, and a 6.4 mm mean position residual. The scale-up batches below are separate datasets generated with the same IK core (2.5 cm coverage grids); their coverage values are on different masks and should not be compared numerically to the 5 cm study.

\begin{table}[!htbp]
\centering
\small
\caption{Scale-up batches from the data-generation reports. ``Bad'' is the batch's clip-level rule (p95 \(>30\) mm or mean \(>15\) mm); it is not the frame-level bad rate of the held-out tests.}
\label{tab:app-scale}
\begin{tabular}{@{}llrrrrrr@{}}
\toprule
Batch & Effector & Clips & EE mean (mm) & EE p95 (mm) & Bad (\%) & Coverage (\%) & Gini \\
\midrule
v3 (40k) & left wrist & 10,000 & 2.336 & 8.92 & 1.11 & 38.63 & 0.657 \\
v3 (40k) & right wrist & 10,000 & 2.305 & 8.16 & 1.02 & 38.22 & 0.657 \\
v3 (40k) & left foot & 10,000 & 0.254 & 5.03 & 1.31 & 23.99 & 0.435 \\
v3 (40k) & right foot & 10,000 & 0.115 & 1.97 & 0.28 & 22.12 & 0.441 \\
\midrule
6 m batch & left wrist & 8,581 & 2.247 & 9.269 & 1.22 & 6.09 & 0.632 \\
6 m batch & right wrist & 8,293 & 2.256 & 9.197 & 1.28 & 5.84 & 0.636 \\
6 m batch & left foot & 10,000 & 0.240 & 4.657 & 1.25 & 23.48 & 0.446 \\
6 m batch & right foot & 10,000 & 0.112 & 1.928 & 0.28 & 21.74 & 0.456 \\
\bottomrule
\end{tabular}
\end{table}

The v3 batch contains 40,000 clips (10,000 per effector) in the four-effector summary snapshot. The 6 m batch contains 36,874 clips and 6,592,857 frames. Its wrist slots saturate at 8,581/8,293 of the planned 10,000, with 7,047 give-up proposal slots on one host; this is a sign that the generator's reachable palm cloud, not a mask edge, caps wrist yield. Feet reach 10,000 per side but cover only about 22--23\% of their small 6 m mask; the foot recovery is limited to about 0.37 m of translation.

The 20,000-clip foot-kick batch contains 3,595,168 frames at 50 Hz, accepts 20,000/20,000 slots, and has first/last foot height equal to 0.0350 m in 100\% of clips. Its mean bad-frame rate is 0.095\% (max 5.000\% in a clip), with clip mean EE p50 0.019 mm and clip p95 max 9.518 mm. The independent 2,000-clip foot-kick test set accepts all clips, has mean bad-frame rate 0.110\% and clip p95 max 2.314 mm. The 2,176-clip rise corpus and the 1,000-pose initial pack are additional data sources; the initial pack spans root height 0.380--0.784 m over 25 depths. These batches are not merged into the 4,144-clip hand-source number and are not used as a second controller evaluation.

\begin{table}[!htbp]
\centering
\small
\caption{Held-out wrist tests (1,000 clips per box): frame-level bad rate (\%), error \(>10\) mm.}
\label{tab:app-wrist-tests}
\begin{tabular}{@{}lrrr@{}}
\toprule
Box & text & graceful & family \\
\midrule
1 m & 0.00 & 0.00 & 0.00 \\
3 m & 3.48 & 2.02 & 0.50 \\
6 m & 8.40 & 1.03 & 0.00 \\
\bottomrule
\end{tabular}
\end{table}

Across the 1/3/6 m tests the clip-mean EE errors are 2.02--2.21, 2.12--2.89 and 2.05--3.36 mm, with p95 ranges 4.58--6.72, 6.36--27.80 and 5.82--34.80 mm at the three boxes.

The held-out wrist tests show the main limit: larger glyph-like text targets degrade p95 and bad-frame rate at the far edge of the workspace (6 m: 34.80 mm p95, 8.40\% bad for text), while family curves remain below 6 mm p95. These are different source classes, not a comparison of controller variants. The complete reports also record the known limitations: wrist yaw coverage is biased, foot recovery does not span the 6 m region, rise clips have limited yaw diversity, and the v3/6 m batches are separate snapshots rather than one final unified corpus.

\section{Root-command (twist) branch}\label{sec:app-twist}

\subsection{Command and analytic animation reference}
The root-command branch, called RoC in the task router, is not driven by a motion clip. Its command is
\begin{equation}\label{eq:twist-command}
u_t=(v_x,v_y,\omega_z,z^\star)_t,
\end{equation}
where \(v_x\in[-1.5,2.0]\) and \(v_y\in[-1,1]\) are body-frame velocities in m/s, \(\omega_z\in[-0.7,0.7]\) is the yaw rate in rad/s, and the commanded height \(z^\star\in[0,1]\) ranges from a ground pose to standing. During joint training we resample the three velocity components every 2\,s of RoC time. Height has its own clock. We draw the initial and destination heights uniformly on \([0,1]\), then draw a new destination at each segment boundary. With \(r\sim U[0.15,0.45]\) in \(\mathrm{s}^{-1}\), set \(T=\max(0.2,|z_1-z_0|/r)\) in seconds. For elapsed fraction \(x\in[0,1]\), the fourth input is \(z^\star=z_0+(z_1-z_0)(3x^2-2x^3)\). The two candidate reset masks for ordinary and supine get-up each have probability 0.25. Supine takes precedence on overlap. These masks do not fix the height endpoints. This schedule describes joint training, separate from the standalone CMP and AMP runs.

The reference is generated analytically by \texttt{RootCmdReference}, not by a generative network. In the current SplitHead configuration \texttt{heading\_mode="yaw\_only"}: the command frame integrates only yaw rate,
\begin{equation}\label{eq:twist-yaw}
\psi^{\mathrm{ref}}_{t+1}=\operatorname{wrap}\!\left(\psi^{\mathrm{ref}}_t+\omega_z\Delta t\right),
\end{equation}
so \(v_x,v_y\) are pure translations and do not rotate the body. The feasible world velocity is
\begin{equation}\label{eq:twist-vel}
v^{\mathrm{w}}_{t+1}=R_z(\psi^{\mathrm{ref}}_t)
\begin{bmatrix}v_x\\v_y\end{bmatrix}\rho_t,\qquad
\rho_t=\operatorname{clamp}\!\left(\frac{\mathrm{ref\_speed}_t}{\sqrt{v_x^2+v_y^2}},0,1\right),
\end{equation}
and the reference root integrates \(p^{\mathrm{ref}}_{xy,t+1}=p^{\mathrm{ref}}_{xy,t}+v^{\mathrm w}_{t+1}\Delta t\). The speed state is slew-limited at \(2.0\ \mathrm{m/s^2}\) and capped by the height-dependent \(v_{\max}(z)=v_{\mathrm{ground}}+(2.5-v_{\mathrm{ground}})z\), with \(v_{\mathrm{ground}}=0.54\) m/s in prone and \(0.40\) m/s in the other ground modes. Manual height retargeting uses a nominal rate of 0.3 per second. Gait phase advances using the dominant gait bank.

The joint animation is selected from the RootOnlyControl gait-and-height bank: four ground modes (prone, supine, left side, right side), a height path, a crouch ladder, and stand/crawl gait banks. The solver blends these banks by \(z\), speed and phase; mode switching occurs only above the crouch hand-off \(z\ge0.5\) and is cross-faded over 0.25 s. In \texttt{yaw\_only} mode the reference has no velocity-direction steering term; sideways and backward commands still evaluate the forward sagittal gait bank at \(\sqrt{v_x^2+v_y^2}\), so the animation translates sideways/backward rather than using a distinct lateral gait. This is a known limitation of the present reference generator. On twist rows the command manager applies \texttt{mask\_to\_mode=True}, so the reference and metrics advance only on RoC rows. In training the reset for those rows teleports the robot to the reference pose; the EE rows do not use this reset.

\begin{figure}[!htbp]
\centering
\includegraphics[width=\textwidth]{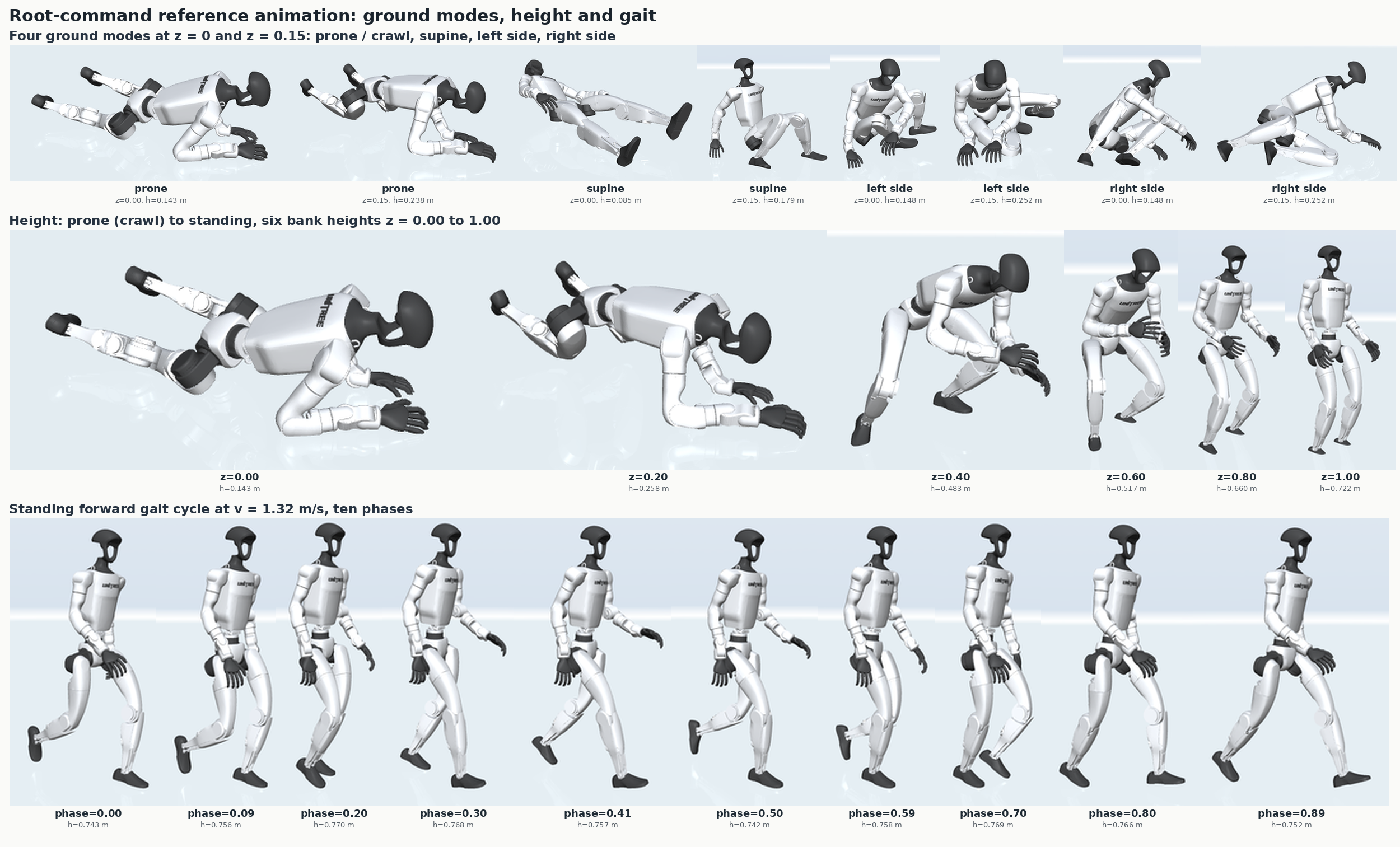}
\caption{Root-command reference animation. Top row: four ground modes shown at \(z=0\) and \(z=0.15\) using actual bank samples (prone/crawl, supine, left side, right side); no interpolated poses. Middle: six bank heights along the prone-to-standing ladder for ground mode 0, \(z=0,0.2,0.4,0.6,0.8,1.0\); labels give bank root height \(h\). Low poses are rendered with a small display lift to keep all body meshes above the floor. Bottom: standing forward gait cycle at \(v=1.32\) m/s across ten phases. These are rendered reference-bank poses, not policy rollouts.}
\label{fig:root-animation}
\end{figure}

Figure~\ref{fig:root-animation} visualizes the four ground-mode references, representative bank poses at different heights and gait phases. The panels within each row overlap at their blank margins. They are MuJoCo renders of the reference bank, not rollouts or evaluations of a trained controller.

\subsection{Rewards on the twist rows}
The twist branch uses the RootOnlyControl PureTwist reward set, gated to rows whose mode flag is twist; the EE terms are zero there. The principal terms are listed in Table~\ref{tab:twist-rewards}. The speed reward is the body-frame tracking form,
\begin{equation}\label{eq:twist-speed}
R_{\mathrm{speed}}=\exp\!\left(
-\frac{(v_x-v^{\mathrm{body}}_x)^2+(v_y-v^{\mathrm{body}}_y)^2+(v^{\mathrm{body}}_z)^2}{0.5^2}
\right),
\end{equation}
with weight 2.0; it uses the raw command targets, not the feasible slewed reference. The height and position rewards compare the robot root with the generated reference, and the yaw, tilt and full-orientation terms compare the robot root quaternion with the reference quaternion.

\begin{table}[!htbp]
\centering
\small
\caption{Principal root-command rewards and regularizers in joint training. The listed terms apply on RoC steps. Wrist roll and yaw tracking and global safety terms apply in both modes.}
\label{tab:twist-rewards}
\begin{tabular}{@{}p{.292\linewidth}p{.465\linewidth}rr@{}}
\toprule
Term & Definition / parameters & Weight & Gate \\
\midrule
\texttt{root\_height} & \(\exp(-(z_{\mathrm{robot}}-z_{\mathrm{ref}})^2/0.15^2)\) & 1.0 & RoC \\
\texttt{root\_xy} & \(\exp(-\|p_{xy}-p^{\mathrm{ref}}_{xy}\|^2/0.5^2)\) & 0.5 & RoC \\
\texttt{root\_speed} & body-frame \((v_x,v_y)\) plus vertical-velocity error, width 0.5 & 2.0 & RoC \\
\texttt{root\_yaw} & \(\exp(-\Delta\psi^2/0.5^2)\) & 0.5 & RoC \\
\texttt{root\_tilt} & yaw-free quaternion error, width 0.4 & 0.5 & RoC \\
\texttt{ref\_root\_ori} & full root-quaternion error, width 0.4 & 1.0 & RoC \\
\texttt{ref\_joint\_pos} & joint position tracking excluding wrist roll and yaw, width 0.35 rad & 1.0 & RoC \\
\texttt{ref\_joint\_vel} & joint velocity tracking excluding wrist roll and yaw, width 2.0 rad/s & 0.5 & RoC \\
\texttt{root\_xy\_delta\_reg} & \(\|(\Delta p^{\mathrm{ref}}_{xy}-\Delta p_{\mathrm{robot},xy})\|\) penalty & \(-10.0\) & RoC \\
\texttt{lying\_limb\_force\_reg} & squared capped excess over 50 N on elbow/wrist/knee contacts, for \(z_{\mathrm{ref}}\le0.25\) or descending & \(-0.5\) & RoC \\
\texttt{supine\_pose} & mean squared joint deviation in supine mode only, \(z_{\mathrm{ref}}\le0.10\) & \(-0.5\) & RoC \\
\texttt{getup\_ori\_reg} & full orientation error for \(0.25\le z_{\mathrm{ref}}\le0.55\) & \(-1.0\) & RoC \\
\texttt{waist\_joint\_reg} & waist joint L2 reference difference, all heights & \(-0.5\) & RoC \\
\texttt{getup\_hip\_reg} & hip joint deviation for \(0.25\le z_{\mathrm{ref}}\le0.55\) & \(-0.5\) & RoC \\
\texttt{ref\_joint\_pos\_hinge} & clipped mean absolute reference-joint error, band 0.35 rad & \(-0.5\) & RoC \\
\texttt{ref\_joint\_hinge\_waist\_hip} & clipped waist/hip reference error, band 0.20 rad & \(-1.0\) & RoC \\
\texttt{roc\_wrist\_hold\_still\_root} & root-frame wrist stillness during held RoC arms, std 0.15, radius 0.04 & 3.0 & RoC \\
\bottomrule
\end{tabular}
\end{table}

Both modes include action-rate, joint-limit and self-collision penalties. Separate commands specify wrist roll and yaw. The generic joint tracking terms retain wrist pitch.

\FloatBarrier
\subsection{Relation to AMP and motion tracking}
Clip tracking supplies a time-indexed pose~\citep{beyondmimic,omnih2o2024}. Adversarial priors learn a motion score from examples~\citep{amp,ase}. In our implementation, the CMP predictor and the AMP discriminator both learn from the same command-driven analytic generator. The AMP baseline pools transitions across commands and uses a single discriminator.

\subsection{Command-Conditioned Motion Priors versus AMP}
\label{sec:cmp-amp}

\begin{figure}[!htbp]
\centering
\includegraphics[width=.94\textwidth]{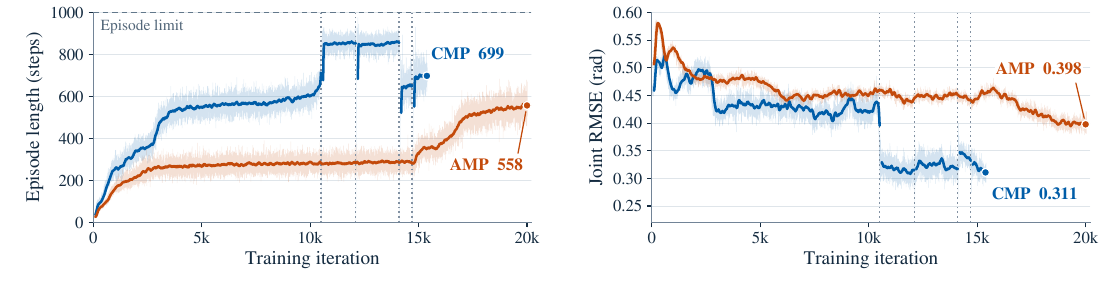}
\caption{Complete PureTwist training histories. Joint RMSE is measured at reset. Vertical lines mark CMP restarts at iterations 10,500, 12,100, 14,100 and 14,700. Faint traces show logged means. Bold lines show trailing 100-iteration averages computed separately within each segment. The endpoints correspond to iteration 15,382 for CMP and 19,999 for AMP.}
\label{fig:cmp-amp-full}
\end{figure}

We evaluate the two PureTwist variants on a simulated G1 independently of the shared controller.

\topic{CMP predictor.} The 136-dimensional actor includes 29 features from a 93--512--256--128--29 predictor. Both actors share a 170-dimensional critic input, task rewards and termination rules. The AMP actor has 107 inputs. For reproducibility, let \(N_q(q)=(q-\mu_q)/\sigma_q\) denote componentwise output normalization. With standardized inputs clipped to \([-10,10]\), the actor receives the network output \(p_\phi\). The supervised path in Eq.~\eqref{eq:cmp-pred} uses \(f_\phi=\mu_q+\sigma_q\odot p_\phi\) against the normalized target. The two scales differ in this checkpoint.

\topic{AMP baseline.} Each frame contains joint angles and velocities, body-frame root linear and angular velocities, projected gravity and root height (68 values). We concatenate successive frames within episodes. Reference pairs receive label \(b=1\), robot pairs \(b=-1\). Let \(N\) standardize each frame using reference statistics. For independently sampled pairs \(y\) from each buffer \(B_b\), set \(X=N(y)+\epsilon\), with \(\epsilon\sim\mathcal N(0,0.05^2 I)\). The discriminator minimizes
\begin{equation}
\ell_b(X)=(D(X)-b)^2+0.05\|\nabla_X D(X)\|^2,\qquad
\mathcal L_D=\sum_{b\in\{-1,1\}}\mathbb E_{y\sim B_b,\epsilon}\ell_b(X).
\end{equation}
At rollout, \(d_t=D(\operatorname{clip}(N(y_t),-10,10))\). The raw AMP bonus is \(b_t=[1-(d_t-1)^2/4]_+\). For valid pairs after the first discriminator update the AMP task adds \(0.02b_t\) to the time-scaled task reward. CMP receives no such bonus.

\topic{Optimization.} The discriminator uses widths 136--1024--512--256--1 with layer normalization~\citep{ba2016layernorm} and ReLU~\citep{nair2010relu} after each hidden linear layer. Each buffer holds 500,000 pairs. We freeze normalization once 1,024 reference pairs are available, flooring standard deviations at \(10^{-3}\). Each iteration includes two Adam updates~\citep{kingma2015adam} with 512 samples per buffer, learning rate \(10^{-4}\) and gradient norm clipped to one.

\topic{Training histories.}
At iteration 14,100, CMP resumed with a sampling probability of 0.25 for supine get-up commands. Figure~\ref{fig:cmp-amp-training} shows CMP up to this change and AMP through its final iteration. Mean CMP episode length fell from 855 steps over iterations 14,000--14,099 to 649 over 14,200--14,699, even after excluding the first 100 iterations following the restart. The logs cannot separate the effects of restarting and changing the command distribution. Over the last 100 iterations of each run, CMP and AMP averaged 699 and 558 steps per episode, respectively, with joint RMSE at reset of 0.311 and 0.398\,rad (Figure~\ref{fig:cmp-amp-full}).

\topic{Evaluation protocol.}
We evaluate deterministic actions on 88 command templates with 12 phase initializations each
(1,056 parallel environments, seed 20261226). Each environment runs for 1,000 steps and resets
after termination. An episode reaches the time limit at 1,000 steps (20\,s). Rates use all
completed episodes as the denominator, including early terminations. Termination flags can
coincide. We average tracking errors over non-reset steps and compute joint RMSE across joints
before averaging over steps.

\begin{table}[!htbp]
\centering
\caption{Standalone four-dimensional root-command evaluation. The task reward excludes the
transition bonus. The final AMP discriminator scores both policies before time-step scaling.}
\label{tab:cmp-amp}
\small
\begin{tabular}{@{}lrr@{}}
\toprule
Metric & CMP (ours) & AMP \\
\midrule
Completed episodes & 2,021 & 3,012 \\
Mean episode length (steps) & 516.98 & 341.73 \\
Episodes reaching 1,000 steps (\%) & 47.50 & 29.71 \\
Orientation termination (\%) & 52.50 & 68.19 \\
Position termination (\%) & 0.00 & 3.45 \\
\midrule
Joint MSE (rad\(^2\)) & 0.0617 & 0.0775 \\
Mean per-step joint RMSE (rad) & 0.2364 & 0.2502 \\
Absolute height error (m) & 0.0279 & 0.0307 \\
Root orientation error (rad) & 0.1039 & 0.1011 \\
Planar velocity error (m/s) & 0.2233 & 0.2267 \\
Absolute yaw error (rad) & 0.1605 & 0.1561 \\
Yaw-rate error (rad/s) & 0.3451 & 0.3630 \\
Task reward per step & 0.1035 & 0.1005 \\
Raw AMP style score & 0.2324 & 0.2684 \\
\bottomrule
\end{tabular}
\end{table}

\FloatBarrier
\topic{Interpretation.}
CMP reached the time limit 17.79 percentage points more often
(Table~\ref{tab:cmp-amp}). AMP received a higher discriminator score and had
slightly lower mean orientation error on observed steps, yet more episodes ended at the
orientation threshold. Shorter episodes change which states contribute to these means.
The discriminator score measures agreement with a learned criterion and does not establish
perceptual motion quality.

CMP (checkpoint 15,300) used approximately 6.0 billion training transitions.
AMP (20,000 iterations, checkpoint 19,999) used approximately 3.9 billion.
The comparison covers one checkpoint per method and changes both actor inputs and training rewards.
It therefore cannot isolate the effect of transition scoring at equal training budgets.

\FloatBarrier
\section{Comparison of humanoid control interfaces}\label{sec:interfaces-extended}
\begin{table}[!htbp]
\centering
\caption{\textbf{Single-endpoint control across humanoid interfaces.} Wrist and ankle indicate whether the caller can select either side alone. The last two columns give the endpoint frame and localization source. Training sources are representative.}
\label{tab:all-interfaces}
\begingroup
\fontsize{9}{11}\selectfont
\setlength{\tabcolsep}{2.4pt}
\renewcommand{\arraystretch}{1.32}
\newcommand{\iyes}{\textcolor[HTML]{006B51}{\(\checkmark\)}}
\newcommand{\ino}{\textcolor[HTML]{A34632}{\(\times\)}}
\newcommand{\ifocus}[1]{\cellcolor[HTML]{DBF1E5}#1}
\begin{tabular*}{\textwidth}{@{\extracolsep{\fill}}lllcccc@{}}
\toprule
\textbf{Method} & \makecell[l]{\textbf{Training}\\\textbf{source}} & \textbf{Command} & \textbf{Wrist} & \textbf{Ankle} & \makecell{\textbf{Path}\\\textbf{frame}} & \makecell{\textbf{Base}\\\textbf{localization}}\\
\midrule
SONIC 1.4.1~\citep{sonic} & Human motion & Full body & \ino & \ino & -- & --\\
HoloMotion 1.4.1~\citep{holomotion1} & Video + MoCap & Full body & \ino & \ino & -- & --\\
HoloMotion-1.5~\citep{holomotion15} & Retargeted clips & Full body & \ino & \ino & -- & --\\
GigaBrain-WBC-0.5~\citep{gigawbc} & Motion + terrain & Full body & \ino & \ino & -- & --\\
ProtoMotions3~\citep{protomotions3} & BONES-SEED & Full body & \ino & \ino & -- & --\\
YAHMP~\citep{yahmp} & AMASS + OMOMO & Full body & \ino & \ino & -- & --\\
ScaleBFM-XL~\citep{scalebfm} & Retargeted clips & Full body & \ino & \ino & -- & --\\
Holosoma-Local~\citep{cao2026holosoma} & Public clips & Full body & \ino & \ino & -- & --\\
METATRON~\citep{metatron} & MoCap + synthesis & Full body & \ino & \ino & -- & --\\
\midrule
METATRON (wrist adapter)$^{a}$ & MoCap + synthesis & Hand increments & \ifocus{\iyes} & \ino & -- & --\\
SuperSONIC~\citep{supersonic} & Motion + synthesis & 14 body targets & \ino & \ino & -- & --\\
HoloMotion-2~\citep{holomotion2} & Video + MoCap & Five points & \ino & \ino & -- & --\\
CEER~\citep{ceer} & Human motion & Hands + root & \ino & \ino & -- & --\\
AnyBody~\citep{anybody} & BONES-SEED & Masked points & \ifocus{\iyes} & Mask & Robot anchor & --\\
ResGAC~\citep{resgac} & Arm configurations & Wrists + base & \ino & \ino & World & OptiTrack\\
HiWET~\citep{hiwet} & Sampled poses & Wrist poses & \ifocus{\iyes} & \ino & World & LiDAR + IMU\\
SteerWBC~\citep{zhang2026steerwbc} & MoCap + simulation & Masked poses & \ifocus{\iyes} & \ino & World & MoCap\\
\midrule
\textbf{Gungnir} & \ifocus{Coverage sampling} & \ifocus{One XYZ path} & \ifocus{\iyes} & \ifocus{\iyes} & \ifocus{Initial base} & \ifocus{IMU + joints}\\
\bottomrule
\end{tabular*}
\par\smallskip
\begin{minipage}{\textwidth}
\small
Symbols apply only to the listed mode. \iyes\ denotes a single target and \ino\ excludes it. AnyBody permits arbitrary masks but reports paired ankles. Dashes mean unreported or inapplicable. OMOMO denotes the dataset of \citet{li2023omomo}.\par\smallskip $^{a}$Our METATRON wrist adapter uses incremental hand commands. Appendix~\ref{sec:kitchen} evaluates METATRON's native hand command separately. Our path frame stays fixed at the initial base pose. We use joint and IMU measurements for onboard odometry. SL and Adaptive SL use different support estimates (Appendix~\ref{sec:sl}). WA uses simulator base displacement.
\end{minipage}
\endgroup
\end{table}

\clearpage
\section{Single-hand control in a simulated kitchen}\label{sec:kitchen}

\topic{Paired trials.} For each of four tasks and three command conditions, we run each controller once on a simulated G1 with Dex1-1 grippers (24 trials). Each pair shares its initial state, 50\,Hz hand path and gripper schedule.

\begin{figure}[!htbp]
\centering
\includegraphics[width=\linewidth]{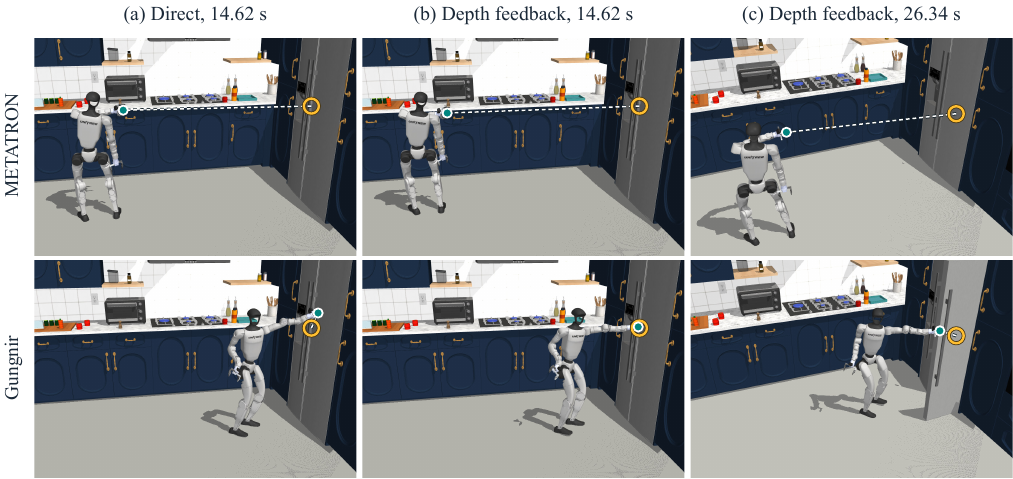}
\caption{\textbf{Reaching for the refrigerator.} Gold rings mark targets and teal dots mark gripper centers. Matched views show the first close command (a,b) and the subsequent pull (c). Dashed lines indicate separation in the image plane.}
\label{fig:kitchen}
\end{figure}

\topic{Interfaces.} METATRON~\citep{metatron} receives one native hand target with fixed heading and zero steering velocity. Gungnir uses wrist increments in Free mode (PPO update 14,250). We convert gripper offsets by forward kinematics. Both policies use proprioception, with no walking or wrist rotation commands and no external arm IK. We reserve simulator poses and external views for evaluation.

\topic{Command feedback.} \emph{Direct} sends the uncorrected path. \emph{Bounded} integrates proprioceptive tracking error with a 10\,cm cap per axis. In \emph{Depth}, the operator uses onboard depth and taught landmarks to correct odometry, then integrates path increments and tracking corrections. Each step is limited to 5.8\,mm, but the cumulative offset is unrestricted.

\begin{table}[!htbp]
\centering
\caption{\textbf{Gripper error (cm) and door angle (degrees).} We average 3D error over the 6\,s circle and sample it at the first close command for the floor carton, countertop shaker and handle. All errors use the common task path.}
\label{tab:kitchen}
\small
\setlength{\tabcolsep}{3pt}
\renewcommand{\arraystretch}{1.08}
\begin{tabular*}{\linewidth}{@{\extracolsep{\fill}}llrrrrrr@{}}
\toprule
\textbf{Feedback} & \textbf{Controller} & \textbf{Circle} & \textbf{Carton} & \textbf{Shaker} & \textbf{Handle} & \textbf{Peak} & \textbf{Final}\\
\midrule
Direct & METATRON & 6.97 & 28.71 & 42.55 & 186.02 & 0.0 & 0.0\\
 & Gungnir & 14.56 & 27.95 & 26.63 & 20.06 & 0.0 & 0.0\\
\midrule
Bounded & METATRON & 1.25 & 27.22 & 39.32 & 188.94 & 0.0 & 0.0\\
 & Gungnir & 5.93 & 34.04 & 7.86 & 2.85 & 59.8 & 0.0\\
\midrule
Depth & METATRON & 1.14 & 26.49 & 28.38 & 189.39 & 0.0 & 0.0\\
 & Gungnir & 1.70 & 4.55 & 0.94 & 1.75 & 90.2 & 90.0\\
\bottomrule
\end{tabular*}
\end{table}

\topic{Reach and precision.} In the \emph{Direct} condition, at the first close command in Figure~\ref{fig:kitchen}a, Gungnir missed the handle by 20.06\,cm and METATRON by 186.02\,cm. With \emph{Bounded} feedback, Gungnir pulled the door open \(59.8^\circ\) before it swung shut. With \emph{Depth} feedback, Gungnir opened the door to \(90^\circ\) and, in a separate trial, moved the shaker 1.15\,m horizontally. METATRON tracked the circle more closely in every condition (Table~\ref{tab:kitchen}). Neither controller retained the carton under these single-hand conditions. The cleanup sequence in Section~\ref{sec:cleanup} also permits root and wrist rotation commands. These trials do not estimate success rates.
\clearpage
\section{Kitchen rollout record}\label{sec:cleanup-record}
\subsection{First and second pickups}
\begin{figure}[!htbp]
\centering
{  \begin{minipage}[t]{.244\linewidth}
  \centering\includegraphics[width=\linewidth]{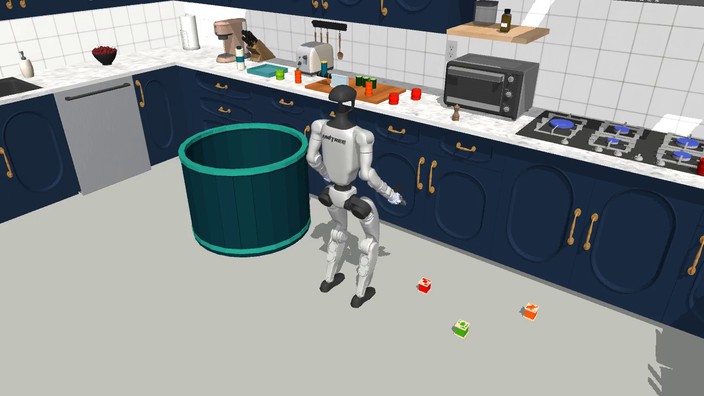}\par
  \vspace{1pt}\noindent{\footnotesize\bfseries Start\hfill{\normalfont\footnotesize\color{refblue}00:00.00}}\par
  \end{minipage}}\hfill%
{  \begin{minipage}[t]{.244\linewidth}
  \centering\includegraphics[width=\linewidth]{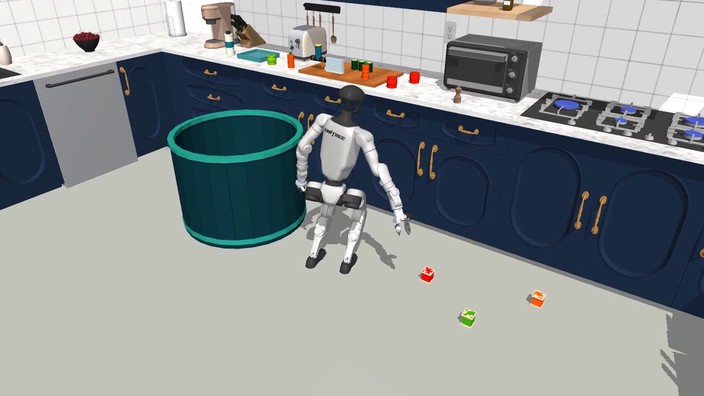}\par
  \vspace{1pt}\noindent{\footnotesize\bfseries Scan floor\hfill{\normalfont\footnotesize\color{refblue}00:03.40}}\par
  \end{minipage}}\hfill%
{  \begin{minipage}[t]{.244\linewidth}
  \centering\includegraphics[width=\linewidth]{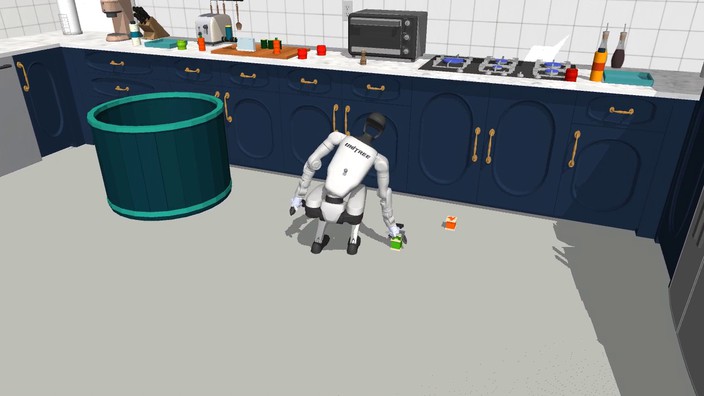}\par
  \vspace{1pt}\noindent{\footnotesize\bfseries Reach down\hfill{\normalfont\footnotesize\color{refblue}00:08.96}}\par
  \end{minipage}}\hfill%
{  \begin{minipage}[t]{.244\linewidth}
  \centering\includegraphics[width=\linewidth]{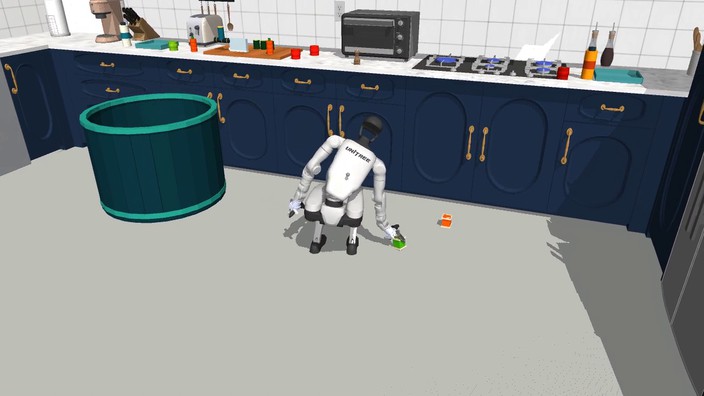}\par
  \vspace{1pt}\noindent{\footnotesize\bfseries Grip green\hfill{\normalfont\footnotesize\color{refblue}00:09.96}}\par
  \end{minipage}}\par\smallskip
{  \begin{minipage}[t]{.244\linewidth}
  \centering\includegraphics[width=\linewidth]{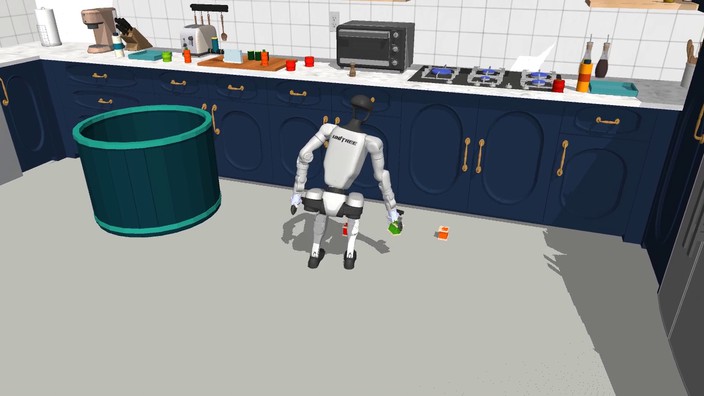}\par
  \vspace{1pt}\noindent{\footnotesize\bfseries Lift clear\hfill{\normalfont\footnotesize\color{refblue}00:11.68}}\par
  \end{minipage}}\hfill%
{  \begin{minipage}[t]{.244\linewidth}
  \centering\includegraphics[width=\linewidth]{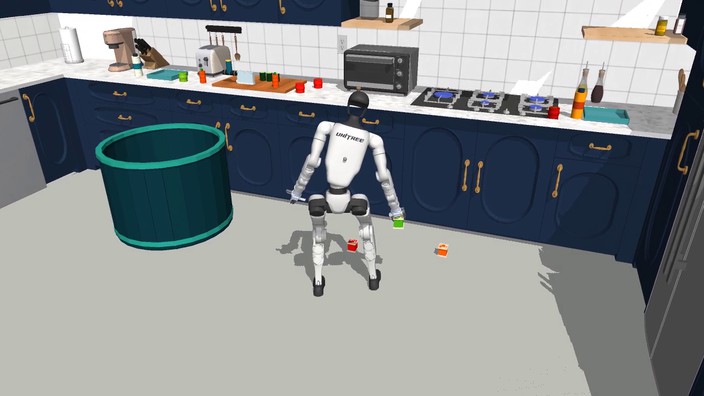}\par
  \vspace{1pt}\noindent{\footnotesize\bfseries Raise root\hfill{\normalfont\footnotesize\color{refblue}00:14.92}}\par
  \end{minipage}}\hfill%
{  \begin{minipage}[t]{.244\linewidth}
  \centering\includegraphics[width=\linewidth]{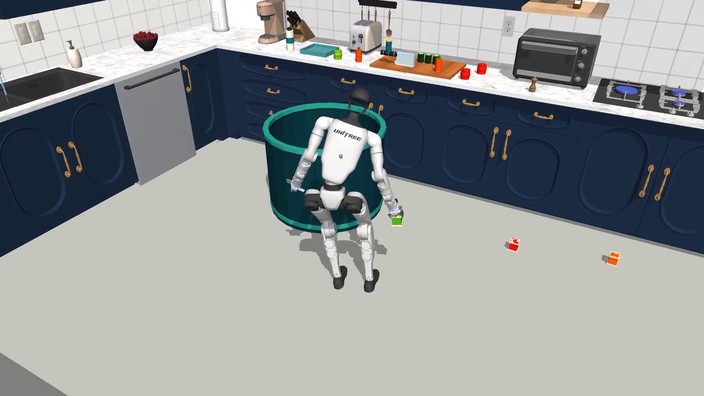}\par
  \vspace{1pt}\noindent{\footnotesize\bfseries Carry\hfill{\normalfont\footnotesize\color{refblue}00:19.56}}\par
  \end{minipage}}\hfill%
{  \begin{minipage}[t]{.244\linewidth}
  \centering\includegraphics[width=\linewidth]{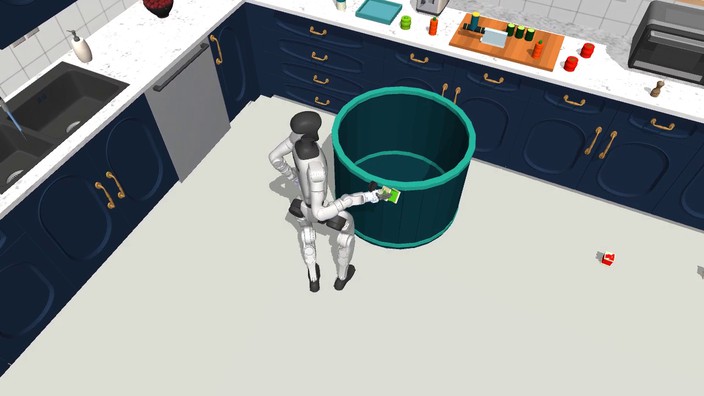}\par
  \vspace{1pt}\noindent{\footnotesize\bfseries Clear rim\hfill{\normalfont\footnotesize\color{refblue}00:25.68}}\par
  \end{minipage}}\par\smallskip
{  \begin{minipage}[t]{.244\linewidth}
  \centering\includegraphics[width=\linewidth]{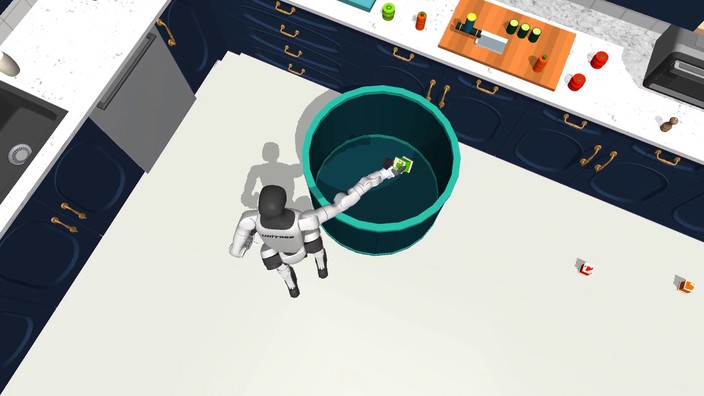}\par
  \vspace{1pt}\noindent{\footnotesize\bfseries Above bin\hfill{\normalfont\footnotesize\color{refblue}00:29.68}}\par
  \end{minipage}}\hfill%
{  \begin{minipage}[t]{.244\linewidth}
  \centering\includegraphics[width=\linewidth]{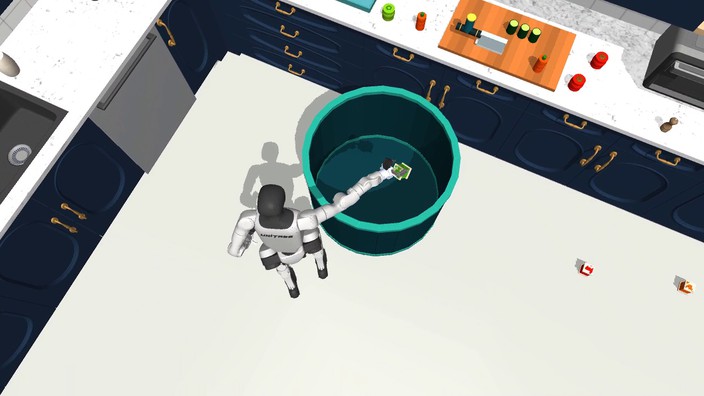}\par
  \vspace{1pt}\noindent{\footnotesize\bfseries Release\hfill{\normalfont\footnotesize\color{refblue}00:29.96}}\par
  \end{minipage}}\hfill%
{  \begin{minipage}[t]{.244\linewidth}
  \centering\includegraphics[width=\linewidth]{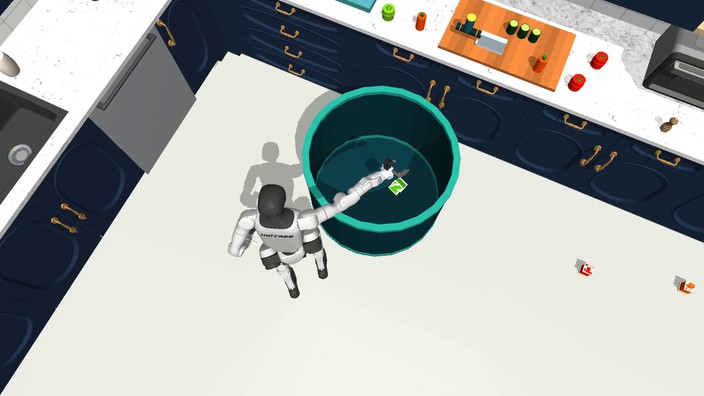}\par
  \vspace{1pt}\noindent{\footnotesize\bfseries First in bin\hfill{\normalfont\footnotesize\color{refblue}00:30.08}}\par
  \end{minipage}}\hfill%
{  \begin{minipage}[t]{.244\linewidth}
  \centering\includegraphics[width=\linewidth]{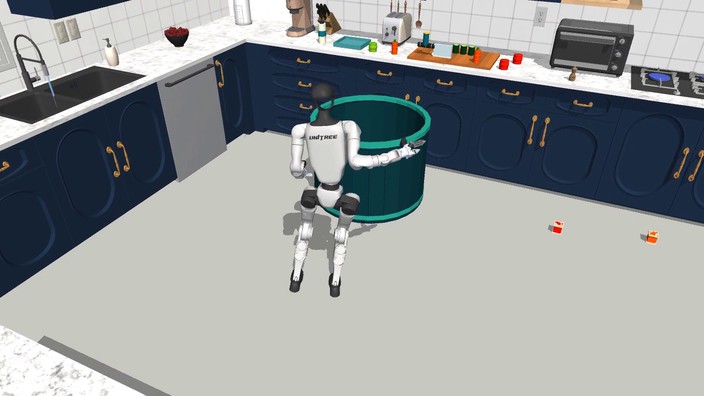}\par
  \vspace{1pt}\noindent{\footnotesize\bfseries Walk back\hfill{\normalfont\footnotesize\color{refblue}00:39.40}}\par
  \end{minipage}}\par\smallskip
{  \begin{minipage}[t]{.244\linewidth}
  \centering\includegraphics[width=\linewidth]{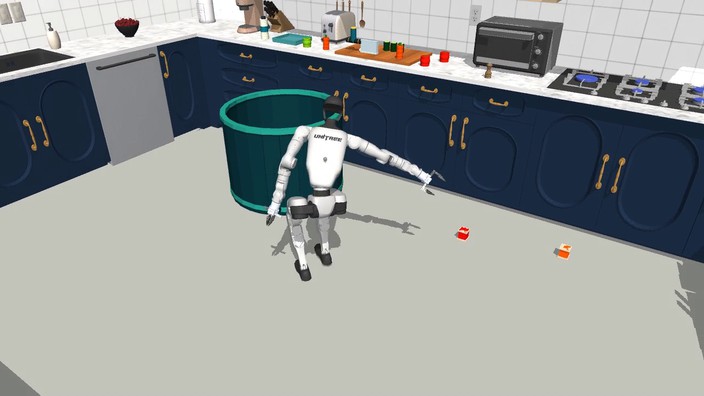}\par
  \vspace{1pt}\noindent{\footnotesize\bfseries Scan floor\hfill{\normalfont\footnotesize\color{refblue}00:48.80}}\par
  \end{minipage}}\hfill%
{  \begin{minipage}[t]{.244\linewidth}
  \centering\includegraphics[width=\linewidth]{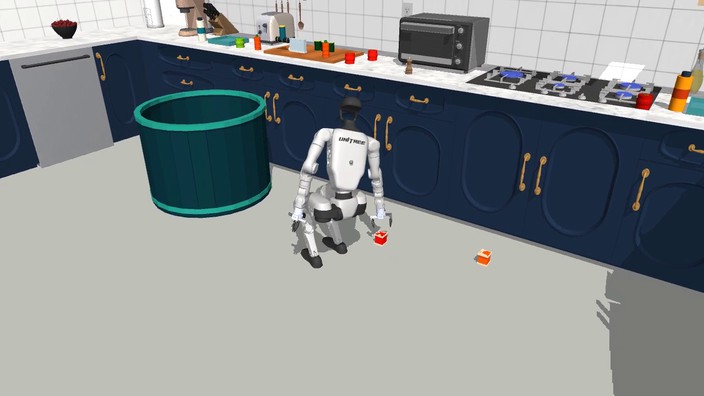}\par
  \vspace{1pt}\noindent{\footnotesize\bfseries Lower wrist\hfill{\normalfont\footnotesize\color{refblue}00:54.56}}\par
  \end{minipage}}\hfill%
{  \begin{minipage}[t]{.244\linewidth}
  \centering\includegraphics[width=\linewidth]{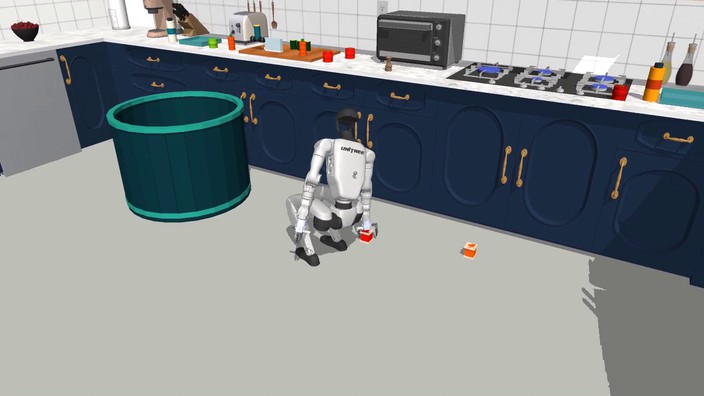}\par
  \vspace{1pt}\noindent{\footnotesize\bfseries Reach down\hfill{\normalfont\footnotesize\color{refblue}00:55.96}}\par
  \end{minipage}}\hfill%
{  \begin{minipage}[t]{.244\linewidth}
  \centering\includegraphics[width=\linewidth]{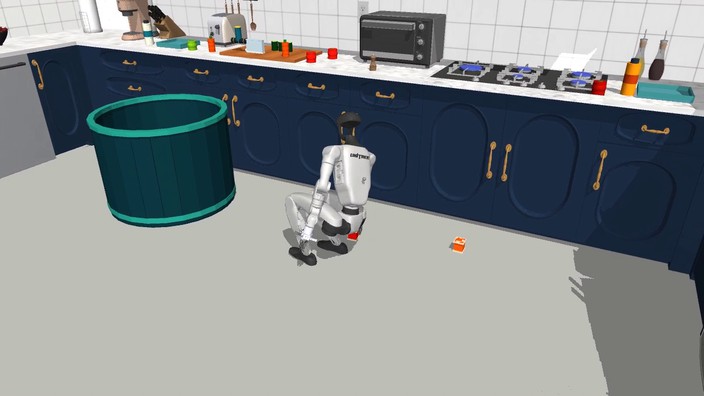}\par
  \vspace{1pt}\noindent{\footnotesize\bfseries Grip red\hfill{\normalfont\footnotesize\color{refblue}00:56.96}}\par
  \end{minipage}}\par\smallskip
{  \begin{minipage}[t]{.244\linewidth}
  \centering\includegraphics[width=\linewidth]{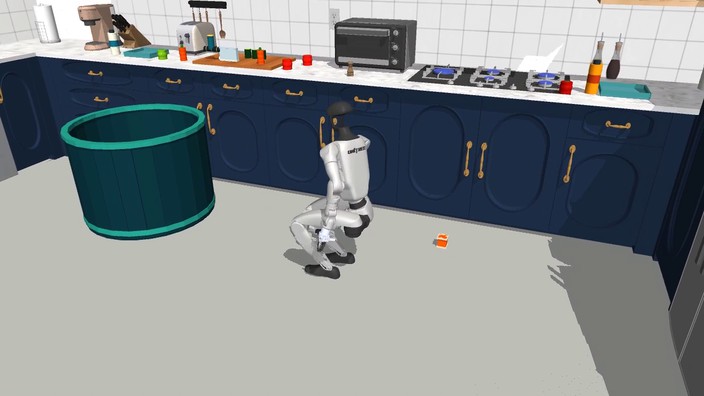}\par
  \vspace{1pt}\noindent{\footnotesize\bfseries Lift clear\hfill{\normalfont\footnotesize\color{refblue}00:58.76}}\par
  \end{minipage}}\hfill%
{  \begin{minipage}[t]{.244\linewidth}
  \centering\includegraphics[width=\linewidth]{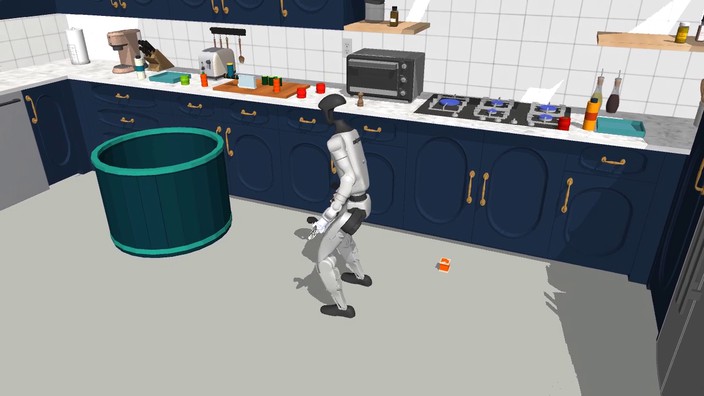}\par
  \vspace{1pt}\noindent{\footnotesize\bfseries Raise root\hfill{\normalfont\footnotesize\color{refblue}01:02.12}}\par
  \end{minipage}}\hfill%
{  \begin{minipage}[t]{.244\linewidth}
  \centering\includegraphics[width=\linewidth]{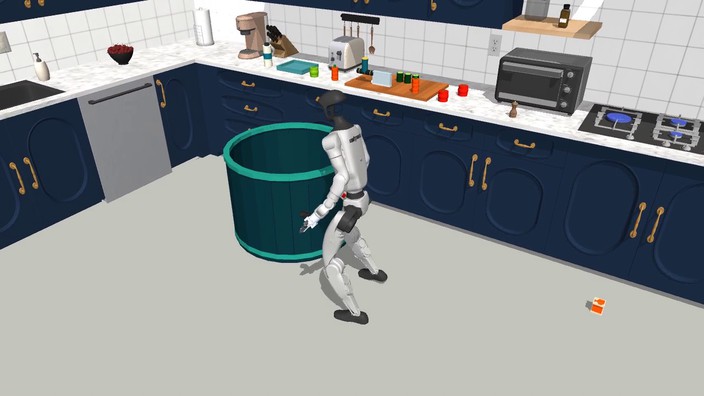}\par
  \vspace{1pt}\noindent{\footnotesize\bfseries Carry\hfill{\normalfont\footnotesize\color{refblue}01:06.64}}\par
  \end{minipage}}\hfill%
{  \begin{minipage}[t]{.244\linewidth}
  \centering\includegraphics[width=\linewidth]{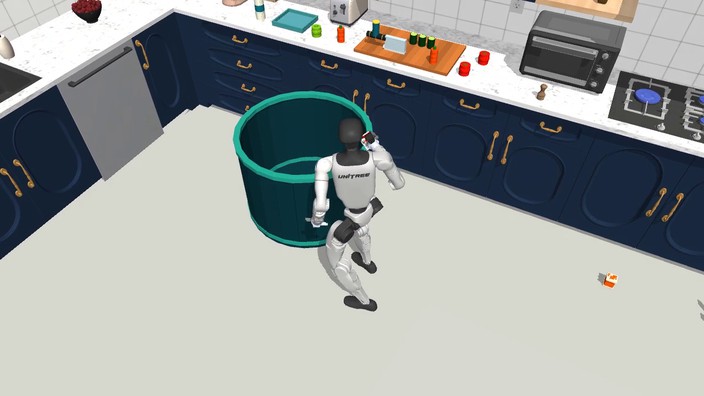}\par
  \vspace{1pt}\noindent{\footnotesize\bfseries Clear rim\hfill{\normalfont\footnotesize\color{refblue}01:12.80}}\par
  \end{minipage}}\par\smallskip
{  \begin{minipage}[t]{.244\linewidth}
  \centering\includegraphics[width=\linewidth]{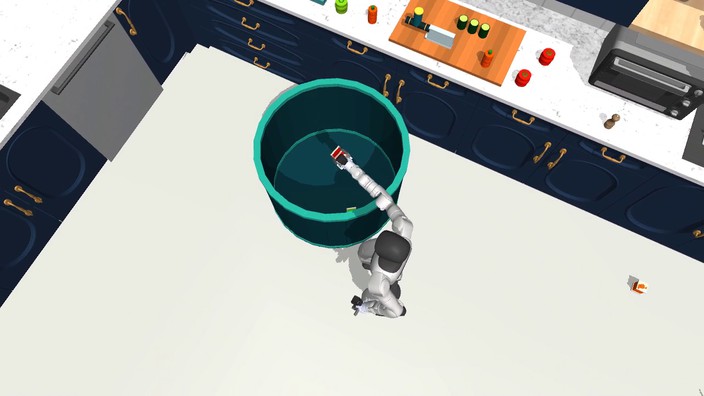}\par
  \vspace{1pt}\noindent{\footnotesize\bfseries Above bin\hfill{\normalfont\footnotesize\color{refblue}01:17.12}}\par
  \end{minipage}}\hfill%
{  \begin{minipage}[t]{.244\linewidth}
  \centering\includegraphics[width=\linewidth]{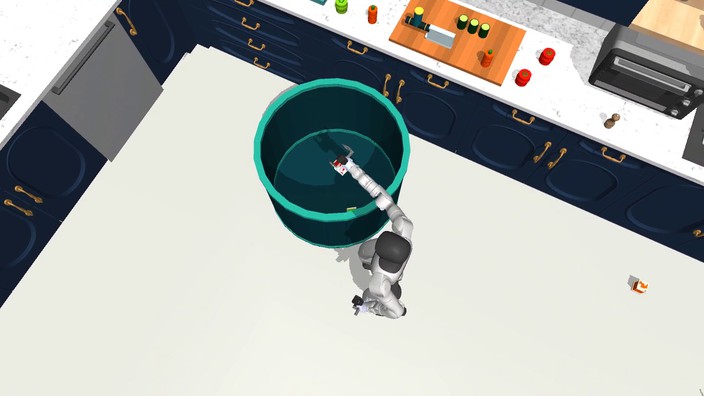}\par
  \vspace{1pt}\noindent{\footnotesize\bfseries Release\hfill{\normalfont\footnotesize\color{refblue}01:17.44}}\par
  \end{minipage}}\hfill%
{  \begin{minipage}[t]{.244\linewidth}
  \centering\includegraphics[width=\linewidth]{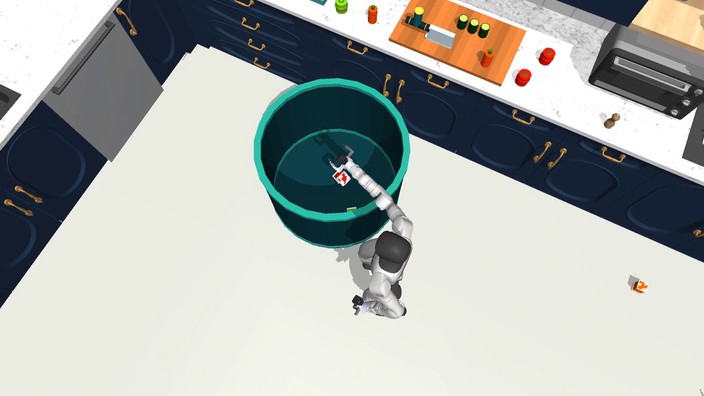}\par
  \vspace{1pt}\noindent{\footnotesize\bfseries Second in bin\hfill{\normalfont\footnotesize\color{refblue}01:17.52}}\par
  \end{minipage}}\hfill%
{  \begin{minipage}[t]{.244\linewidth}
  \centering\includegraphics[width=\linewidth]{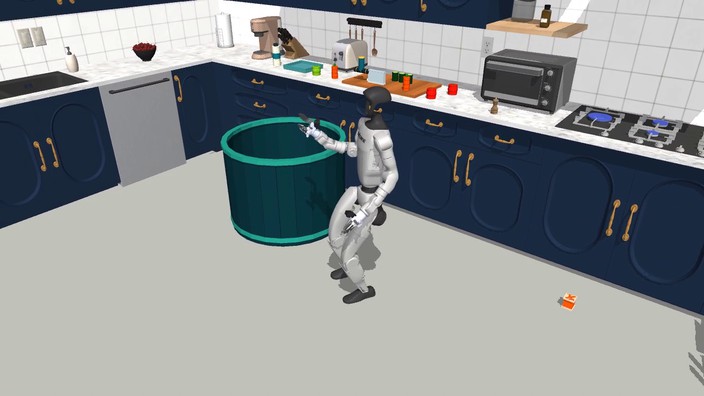}\par
  \vspace{1pt}\noindent{\footnotesize\bfseries Walk back\hfill{\normalfont\footnotesize\color{refblue}01:26.36}}\par
  \end{minipage}}\par\smallskip
\caption{\textbf{First and second trips.} Read each row from left to right. The first three rows show the green carton and the next three show the red carton. Each carton has a mass of 37\,g. The fixed bin has a 0.80\,m inner opening and a rim 0.65\,m above the floor. Measured root heights at the start of the two walks were 0.73 and 0.74\,m.}
\label{fig:cleanup-a}
\end{figure}

\begin{figure}[!htbp]
\centering
{  \begin{minipage}[t]{.244\linewidth}
  \centering\includegraphics[width=\linewidth]{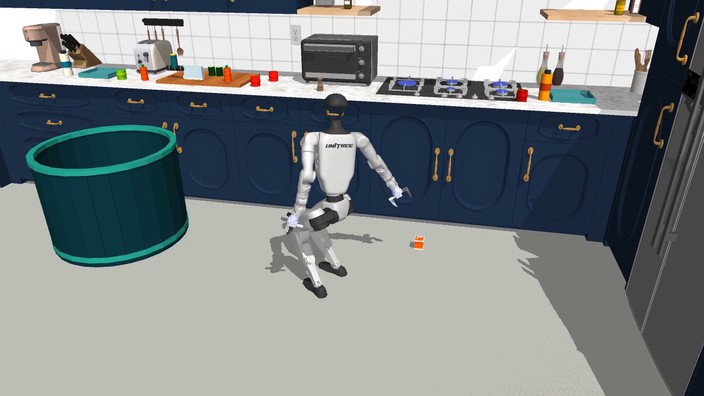}\par
  \vspace{1pt}\noindent{\footnotesize\bfseries Locate orange\hfill{\normalfont\footnotesize\color{refblue}01:39.36}}\par
  \end{minipage}}\hfill%
{  \begin{minipage}[t]{.244\linewidth}
  \centering\includegraphics[width=\linewidth]{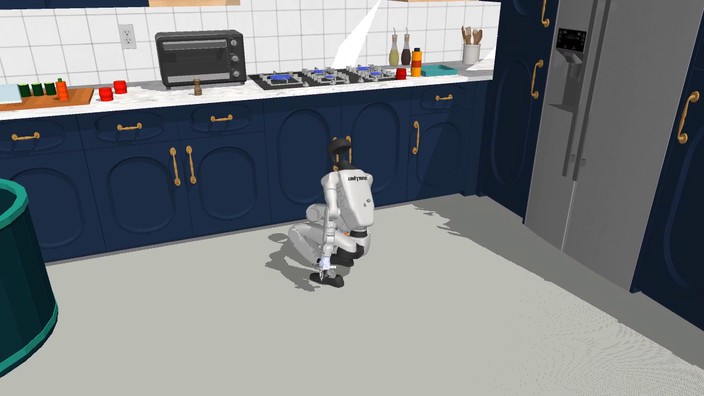}\par
  \vspace{1pt}\noindent{\footnotesize\bfseries First attempt\hfill{\normalfont\footnotesize\color{refblue}01:45.44}}\par
  \end{minipage}}\hfill%
{  \begin{minipage}[t]{.244\linewidth}
  \centering\includegraphics[width=\linewidth]{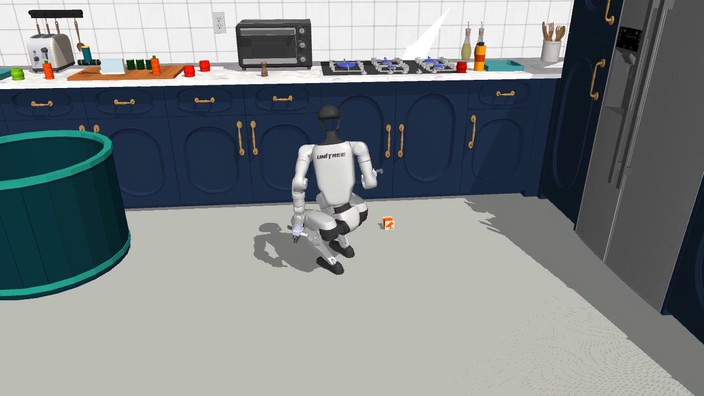}\par
  \vspace{1pt}\noindent{\footnotesize\bfseries Rescan\hfill{\normalfont\footnotesize\color{refblue}01:48.32}}\par
  \end{minipage}}\hfill%
{  \begin{minipage}[t]{.244\linewidth}
  \centering\includegraphics[width=\linewidth]{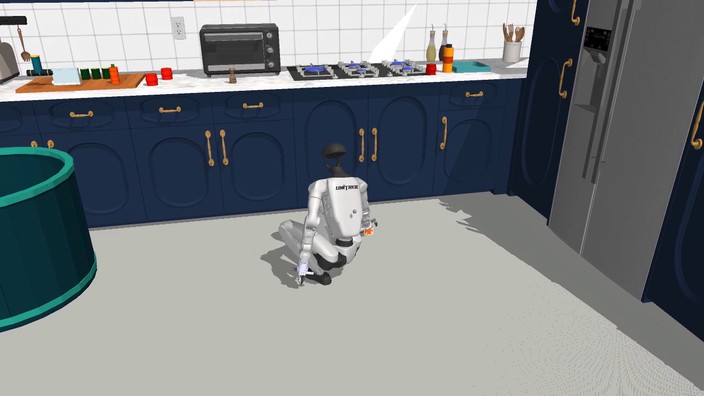}\par
  \vspace{1pt}\noindent{\footnotesize\bfseries Reach again\hfill{\normalfont\footnotesize\color{refblue}01:52.92}}\par
  \end{minipage}}\par\smallskip
{  \begin{minipage}[t]{.244\linewidth}
  \centering\includegraphics[width=\linewidth]{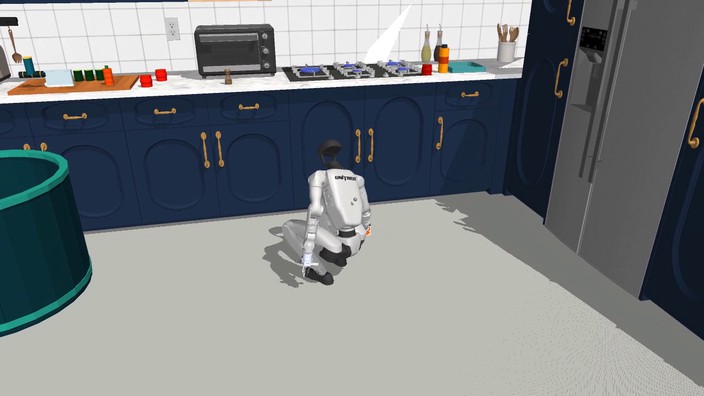}\par
  \vspace{1pt}\noindent{\footnotesize\bfseries Grip orange\hfill{\normalfont\footnotesize\color{refblue}01:53.96}}\par
  \end{minipage}}\hfill%
{  \begin{minipage}[t]{.244\linewidth}
  \centering\includegraphics[width=\linewidth]{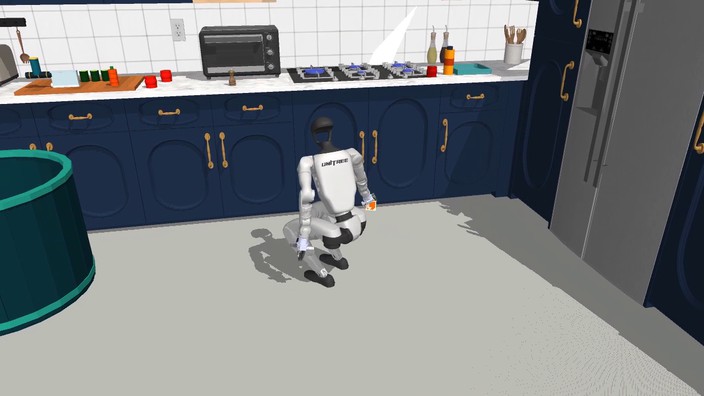}\par
  \vspace{1pt}\noindent{\footnotesize\bfseries Lift clear\hfill{\normalfont\footnotesize\color{refblue}01:55.72}}\par
  \end{minipage}}\hfill%
{  \begin{minipage}[t]{.244\linewidth}
  \centering\includegraphics[width=\linewidth]{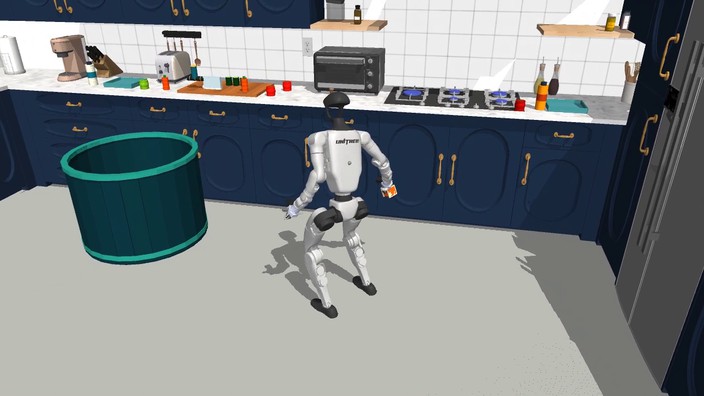}\par
  \vspace{1pt}\noindent{\footnotesize\bfseries Raise root\hfill{\normalfont\footnotesize\color{refblue}01:59.08}}\par
  \end{minipage}}\hfill%
{  \begin{minipage}[t]{.244\linewidth}
  \centering\includegraphics[width=\linewidth]{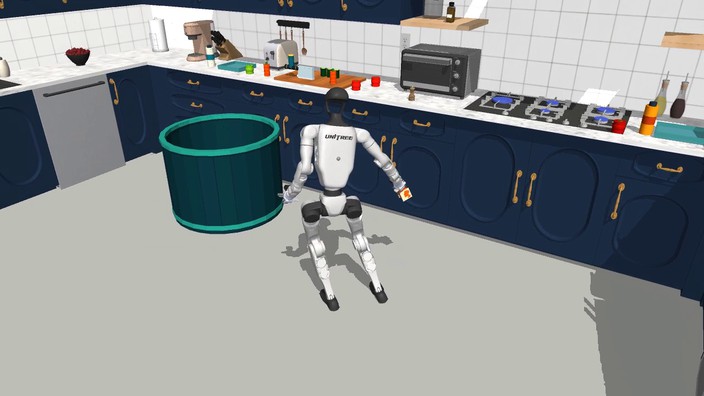}\par
  \vspace{1pt}\noindent{\footnotesize\bfseries Carry\hfill{\normalfont\footnotesize\color{refblue}02:03.60}}\par
  \end{minipage}}\par\smallskip
{  \begin{minipage}[t]{.244\linewidth}
  \centering\includegraphics[width=\linewidth]{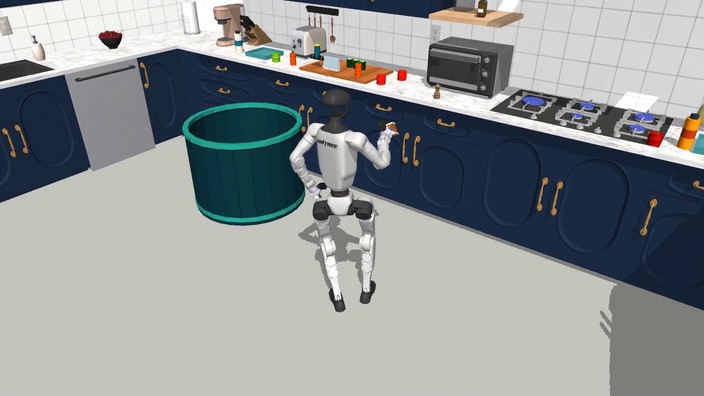}\par
  \vspace{1pt}\noindent{\footnotesize\bfseries Extend\hfill{\normalfont\footnotesize\color{refblue}02:12.28}}\par
  \end{minipage}}\hfill%
{  \begin{minipage}[t]{.244\linewidth}
  \centering\includegraphics[width=\linewidth]{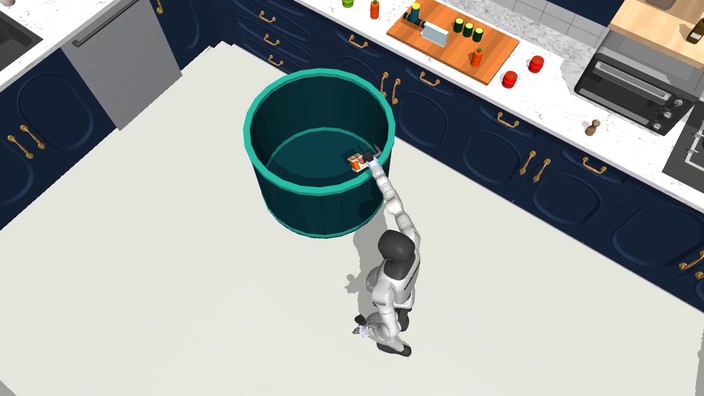}\par
  \vspace{1pt}\noindent{\footnotesize\bfseries Release\hfill{\normalfont\footnotesize\color{refblue}02:15.72}}\par
  \end{minipage}}\hfill%
{  \begin{minipage}[t]{.244\linewidth}
  \centering\includegraphics[width=\linewidth]{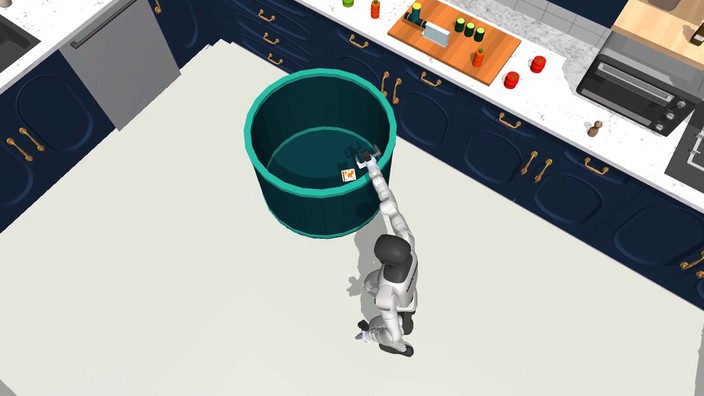}\par
  \vspace{1pt}\noindent{\footnotesize\bfseries Third in bin\hfill{\normalfont\footnotesize\color{refblue}02:15.88}}\par
  \end{minipage}}\hfill%
{  \begin{minipage}[t]{.244\linewidth}
  \centering\includegraphics[width=\linewidth]{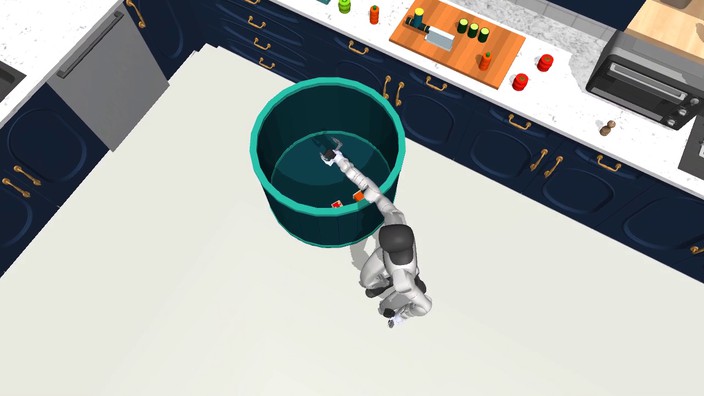}\par
  \vspace{1pt}\noindent{\footnotesize\bfseries Retract\hfill{\normalfont\footnotesize\color{refblue}02:19.32}}\par
  \end{minipage}}\par\smallskip
{  \begin{minipage}[t]{.244\linewidth}
  \centering\includegraphics[width=\linewidth]{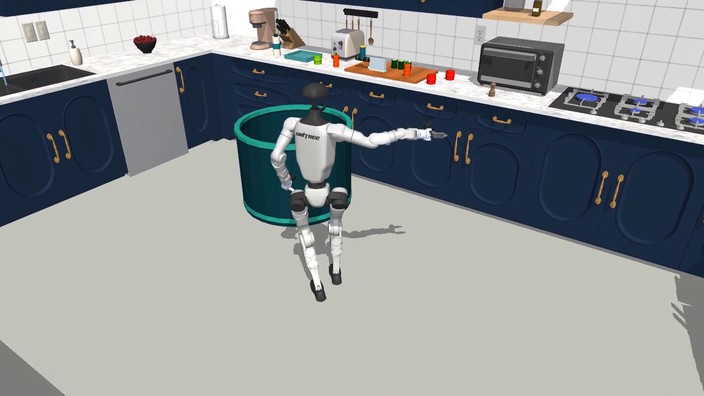}\par
  \vspace{1pt}\noindent{\footnotesize\bfseries Approach\hfill{\normalfont\footnotesize\color{refblue}02:26.68}}\par
  \end{minipage}}\hfill%
{  \begin{minipage}[t]{.244\linewidth}
  \centering\includegraphics[width=\linewidth]{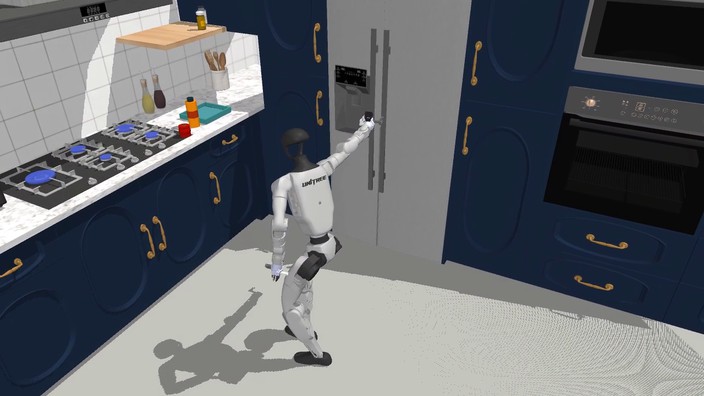}\par
  \vspace{1pt}\noindent{\footnotesize\bfseries Reach handle\hfill{\normalfont\footnotesize\color{refblue}02:35.84}}\par
  \end{minipage}}\hfill%
{  \begin{minipage}[t]{.244\linewidth}
  \centering\includegraphics[width=\linewidth]{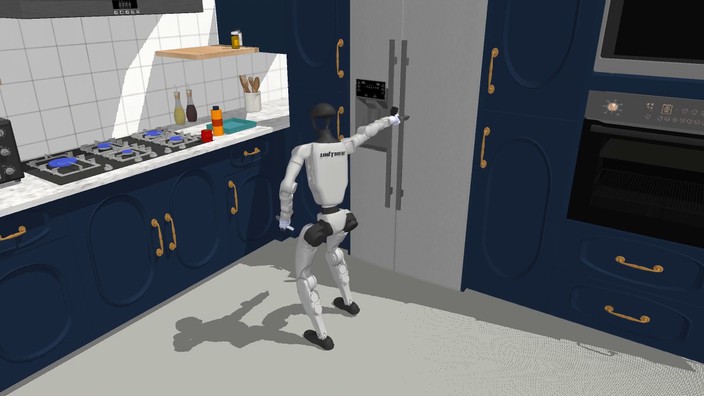}\par
  \vspace{1pt}\noindent{\footnotesize\bfseries Grip handle\hfill{\normalfont\footnotesize\color{refblue}02:40.24}}\par
  \end{minipage}}\hfill%
{  \begin{minipage}[t]{.244\linewidth}
  \centering\includegraphics[width=\linewidth]{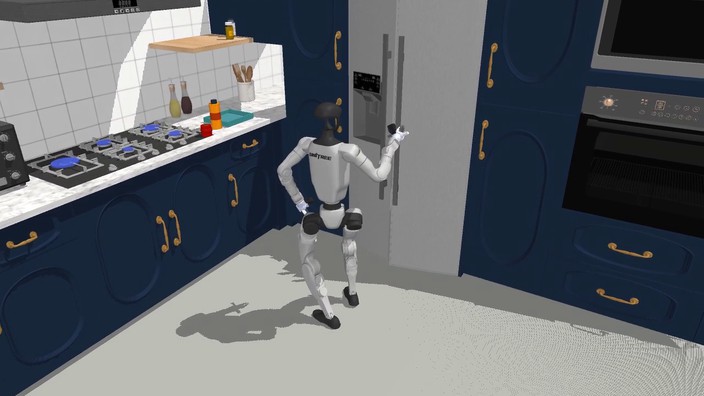}\par
  \vspace{1pt}\noindent{\footnotesize\bfseries First pull\hfill{\normalfont\footnotesize\color{refblue}02:43.72}}\par
  \end{minipage}}\par\smallskip
{  \begin{minipage}[t]{.244\linewidth}
  \centering\includegraphics[width=\linewidth]{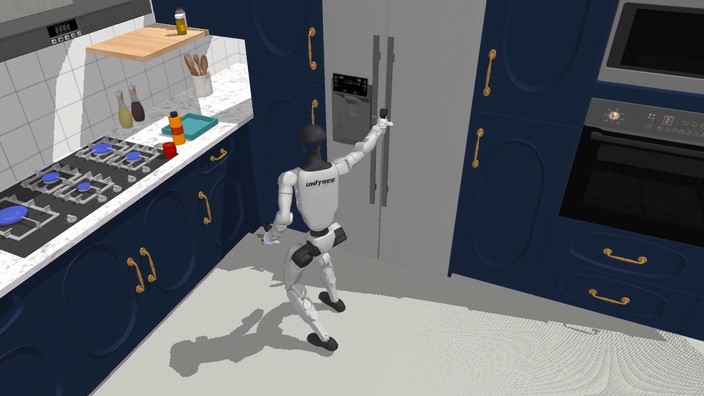}\par
  \vspace{1pt}\noindent{\footnotesize\bfseries Swings shut\hfill{\normalfont\footnotesize\color{refblue}02:48.04}}\par
  \end{minipage}}\hfill%
{  \begin{minipage}[t]{.244\linewidth}
  \centering\includegraphics[width=\linewidth]{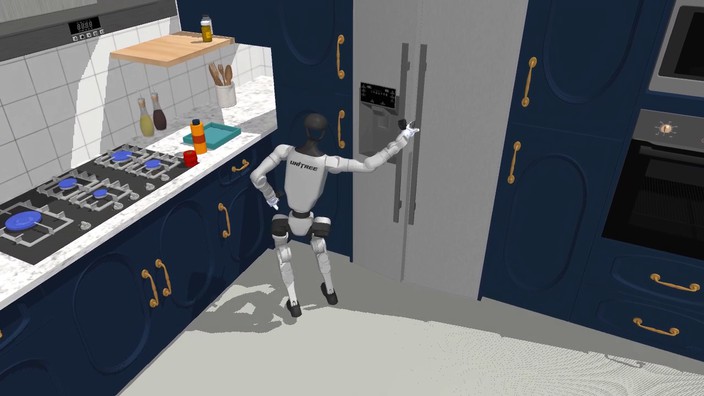}\par
  \vspace{1pt}\noindent{\footnotesize\bfseries Reach inside\hfill{\normalfont\footnotesize\color{refblue}02:53.32}}\par
  \end{minipage}}\hfill%
{  \begin{minipage}[t]{.244\linewidth}
  \centering\includegraphics[width=\linewidth]{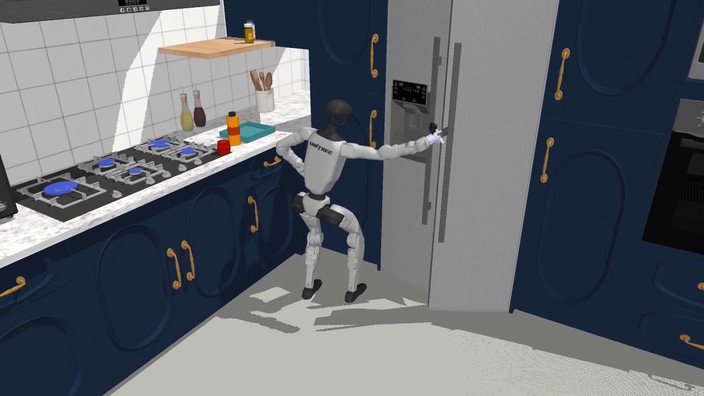}\par
  \vspace{1pt}\noindent{\footnotesize\bfseries Push edge\hfill{\normalfont\footnotesize\color{refblue}02:56.12}}\par
  \end{minipage}}\hfill%
{  \begin{minipage}[t]{.244\linewidth}
  \centering\includegraphics[width=\linewidth]{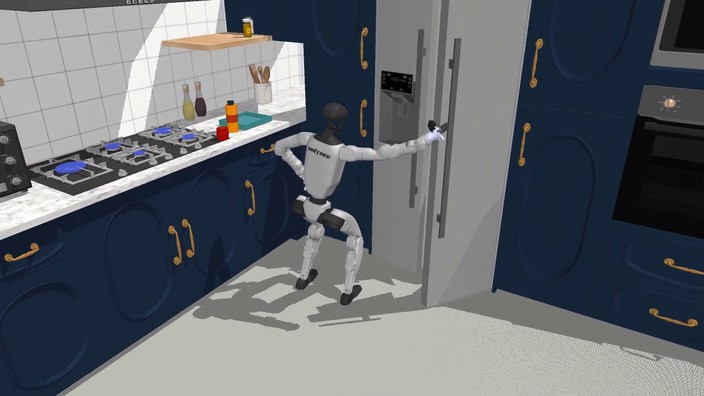}\par
  \vspace{1pt}\noindent{\footnotesize\bfseries Guide door\hfill{\normalfont\footnotesize\color{refblue}02:57.24}}\par
  \end{minipage}}\par\smallskip
{  \begin{minipage}[t]{.244\linewidth}
  \centering\includegraphics[width=\linewidth]{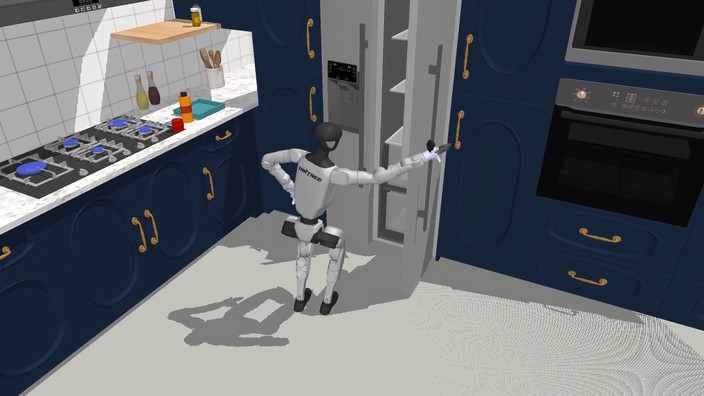}\par
  \vspace{1pt}\noindent{\footnotesize\bfseries Open $90^\circ$\hfill{\normalfont\footnotesize\color{refblue}02:59.32}}\par
  \end{minipage}}\hfill%
{  \begin{minipage}[t]{.244\linewidth}
  \centering\includegraphics[width=\linewidth]{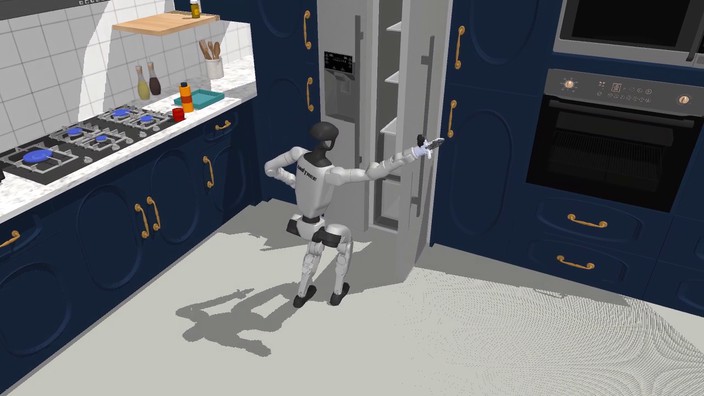}\par
  \vspace{1pt}\noindent{\footnotesize\bfseries Reach rim\hfill{\normalfont\footnotesize\color{refblue}03:04.92}}\par
  \end{minipage}}\hfill%
{  \begin{minipage}[t]{.244\linewidth}
  \centering\includegraphics[width=\linewidth]{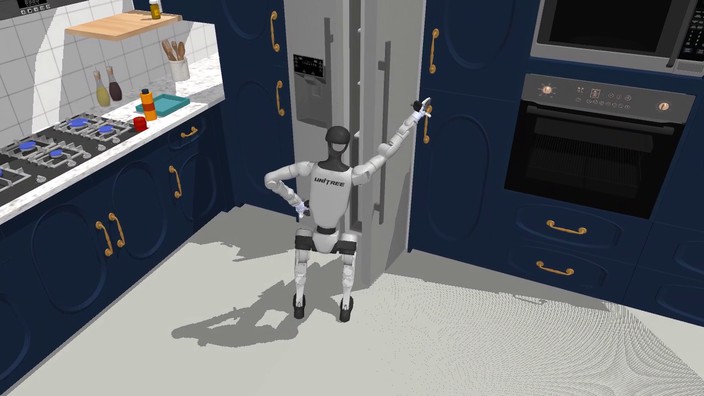}\par
  \vspace{1pt}\noindent{\footnotesize\bfseries Nudge\hfill{\normalfont\footnotesize\color{refblue}03:09.00}}\par
  \end{minipage}}\hfill%
{  \begin{minipage}[t]{.244\linewidth}
  \centering\includegraphics[width=\linewidth]{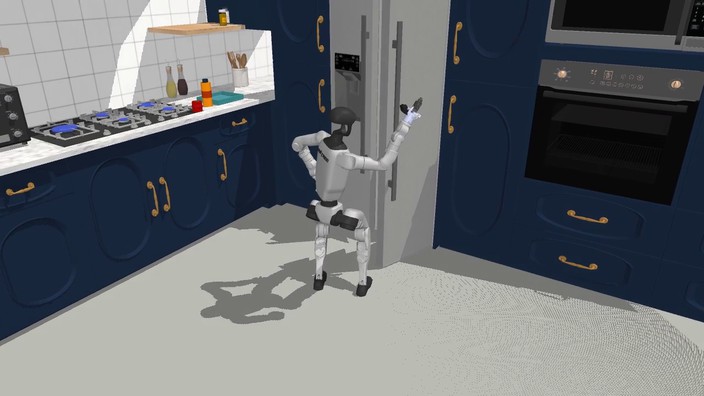}\par
  \vspace{1pt}\noindent{\footnotesize\bfseries Hold $69.5^\circ$\hfill{\normalfont\footnotesize\color{refblue}03:11.80}}\par
  \end{minipage}}\par\smallskip
\caption{\textbf{Third trip and first door contact.} The top three rows show the regrasp and release. We counted a carton as deposited when its center was within 39.8\,cm of the bin axis and between 2.5 and 64\,cm above the floor, and it stayed there through the end of the rollout. The bottom three rows show the initial pull, the door swinging shut, the push to the opening limit and two inward nudges.}
\label{fig:cleanup-b}
\end{figure}

\begin{figure}[!htbp]
\centering
{  \begin{minipage}[t]{.244\linewidth}
  \centering\includegraphics[width=\linewidth]{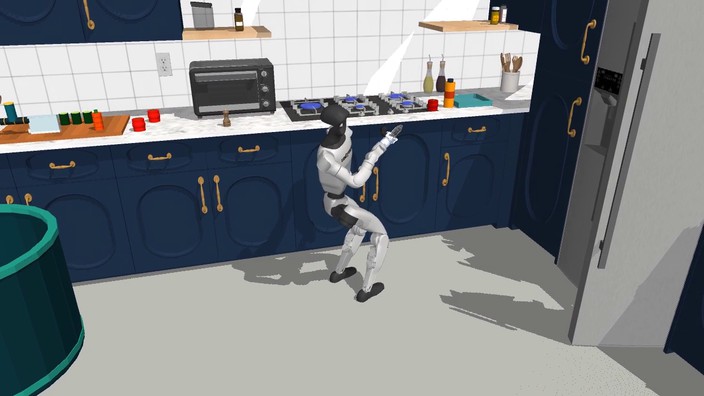}\par
  \vspace{1pt}\noindent{\footnotesize\bfseries Turn back\hfill{\normalfont\footnotesize\color{refblue}03:18.84}}\par
  \end{minipage}}\hfill%
{  \begin{minipage}[t]{.244\linewidth}
  \centering\includegraphics[width=\linewidth]{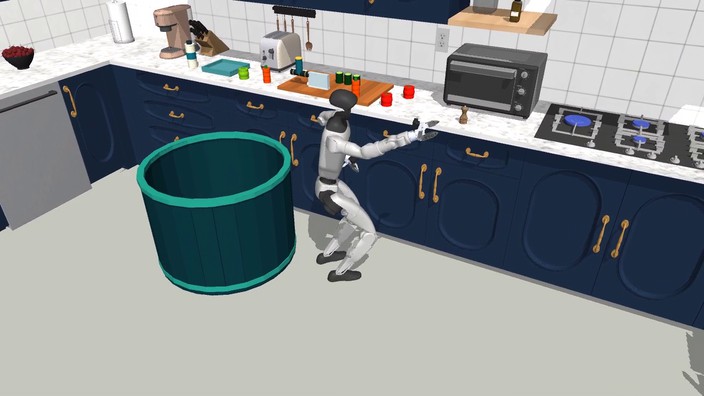}\par
  \vspace{1pt}\noindent{\footnotesize\bfseries Align wrist\hfill{\normalfont\footnotesize\color{refblue}03:37.88}}\par
  \end{minipage}}\hfill%
{  \begin{minipage}[t]{.244\linewidth}
  \centering\includegraphics[width=\linewidth]{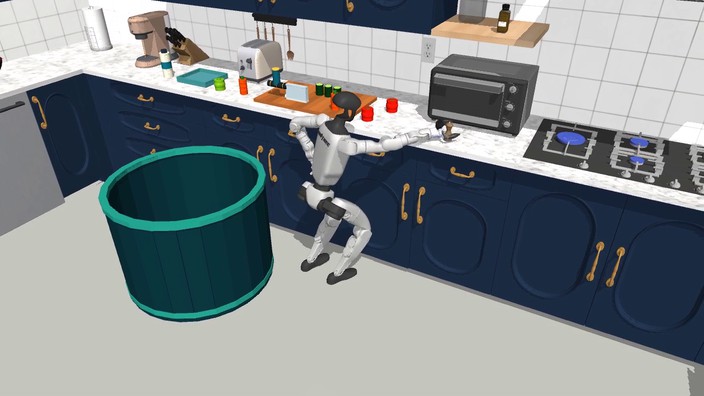}\par
  \vspace{1pt}\noindent{\footnotesize\bfseries Reach\hfill{\normalfont\footnotesize\color{refblue}03:42.80}}\par
  \end{minipage}}\hfill%
{  \begin{minipage}[t]{.244\linewidth}
  \centering\includegraphics[width=\linewidth]{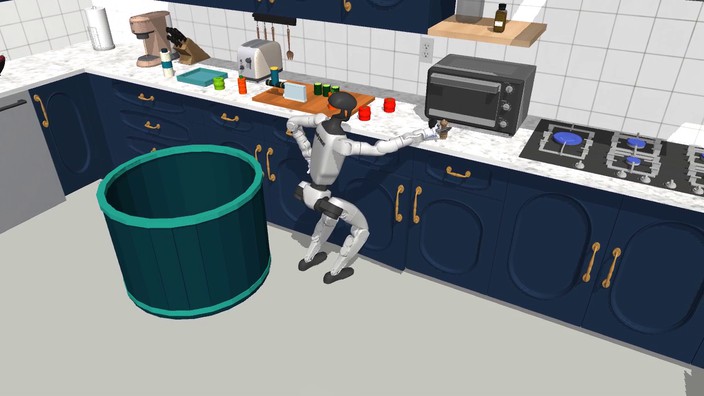}\par
  \vspace{1pt}\noindent{\footnotesize\bfseries Grip shaker\hfill{\normalfont\footnotesize\color{refblue}03:43.92}}\par
  \end{minipage}}\par\smallskip
{  \begin{minipage}[t]{.244\linewidth}
  \centering\includegraphics[width=\linewidth]{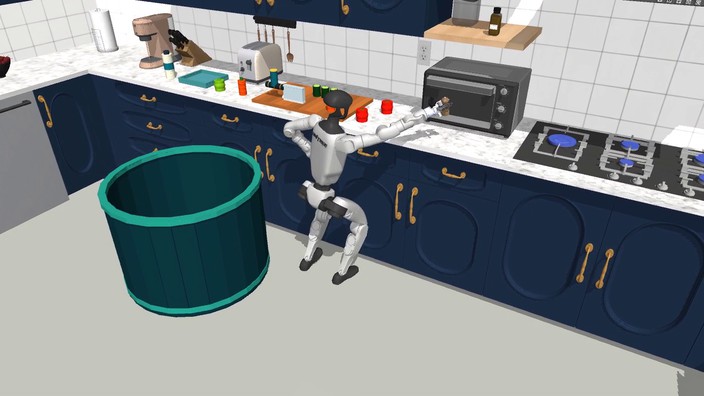}\par
  \vspace{1pt}\noindent{\footnotesize\bfseries Lift clear\hfill{\normalfont\footnotesize\color{refblue}03:45.52}}\par
  \end{minipage}}\hfill%
{  \begin{minipage}[t]{.244\linewidth}
  \centering\includegraphics[width=\linewidth]{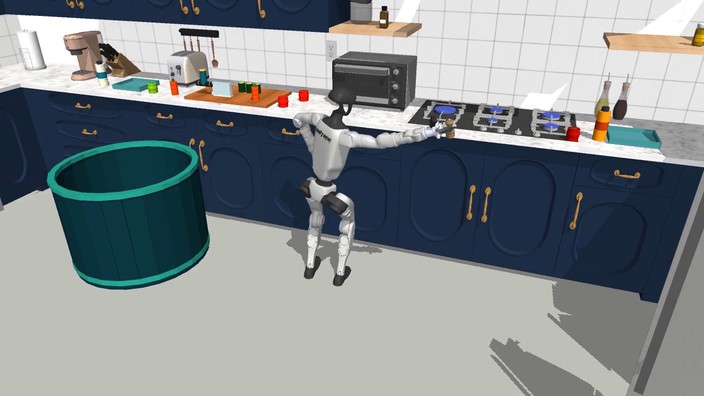}\par
  \vspace{1pt}\noindent{\footnotesize\bfseries Turn\hfill{\normalfont\footnotesize\color{refblue}03:51.56}}\par
  \end{minipage}}\hfill%
{  \begin{minipage}[t]{.244\linewidth}
  \centering\includegraphics[width=\linewidth]{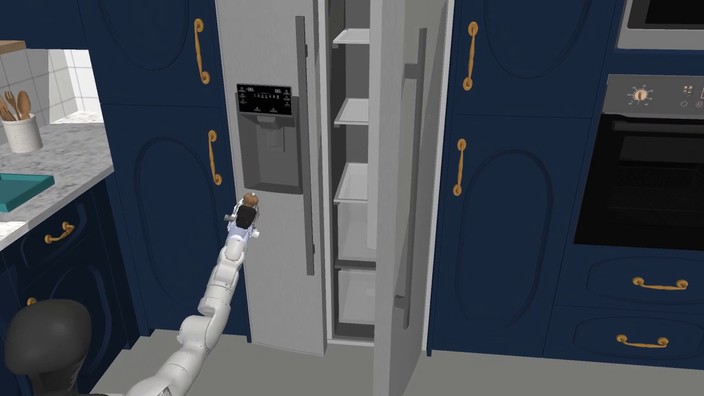}\par
  \vspace{1pt}\noindent{\footnotesize\bfseries Pass door\hfill{\normalfont\footnotesize\color{refblue}03:56.32}}\par
  \end{minipage}}\hfill%
{  \begin{minipage}[t]{.244\linewidth}
  \centering\includegraphics[width=\linewidth]{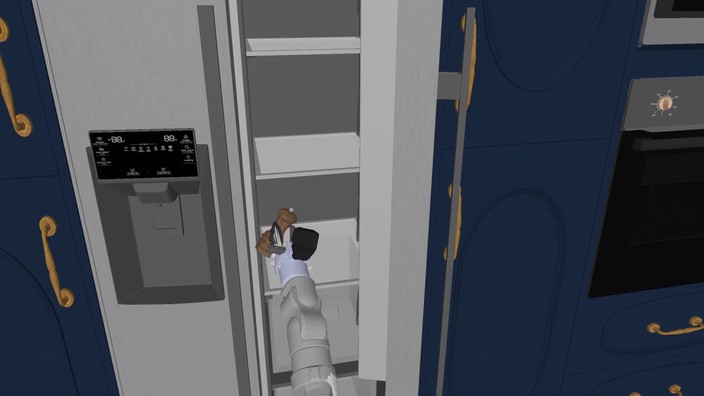}\par
  \vspace{1pt}\noindent{\footnotesize\bfseries Enter fridge\hfill{\normalfont\footnotesize\color{refblue}03:58.84}}\par
  \end{minipage}}\par\smallskip
{  \begin{minipage}[t]{.244\linewidth}
  \centering\includegraphics[width=\linewidth]{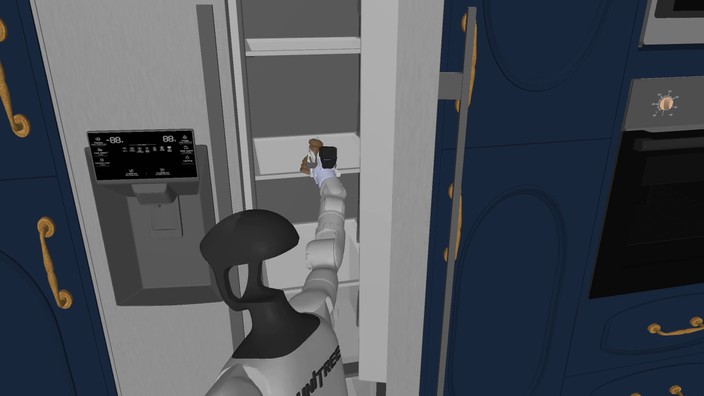}\par
  \vspace{1pt}\noindent{\footnotesize\bfseries Reach shelf\hfill{\normalfont\footnotesize\color{refblue}04:00.76}}\par
  \end{minipage}}\hfill%
{  \begin{minipage}[t]{.244\linewidth}
  \centering\includegraphics[width=\linewidth]{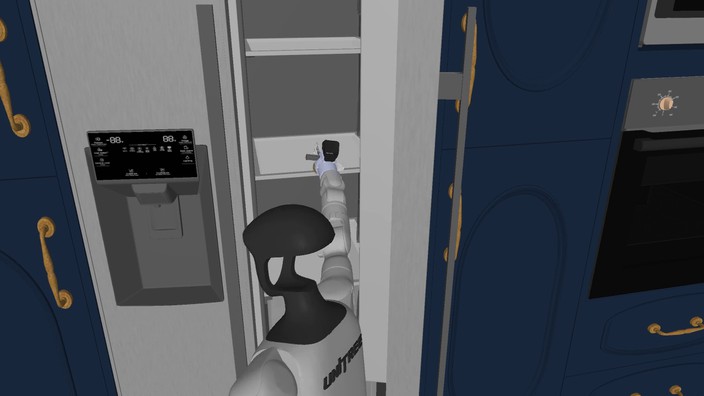}\par
  \vspace{1pt}\noindent{\footnotesize\bfseries Open fingers\hfill{\normalfont\footnotesize\color{refblue}04:01.04}}\par
  \end{minipage}}\hfill%
{  \begin{minipage}[t]{.244\linewidth}
  \centering\includegraphics[width=\linewidth]{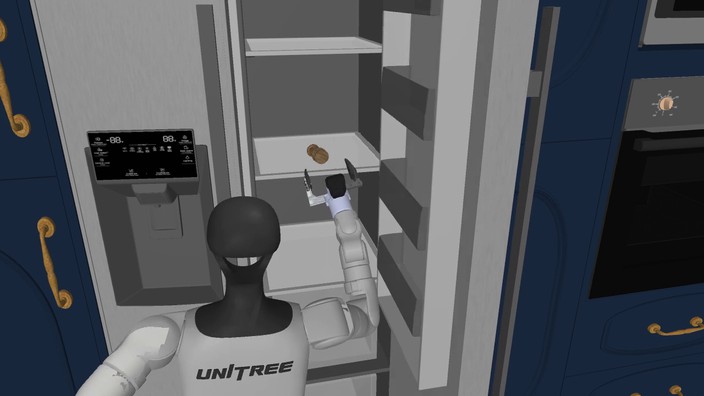}\par
  \vspace{1pt}\noindent{\footnotesize\bfseries Withdraw\hfill{\normalfont\footnotesize\color{refblue}04:04.40}}\par
  \end{minipage}}\hfill%
{  \begin{minipage}[t]{.244\linewidth}
  \centering\includegraphics[width=\linewidth]{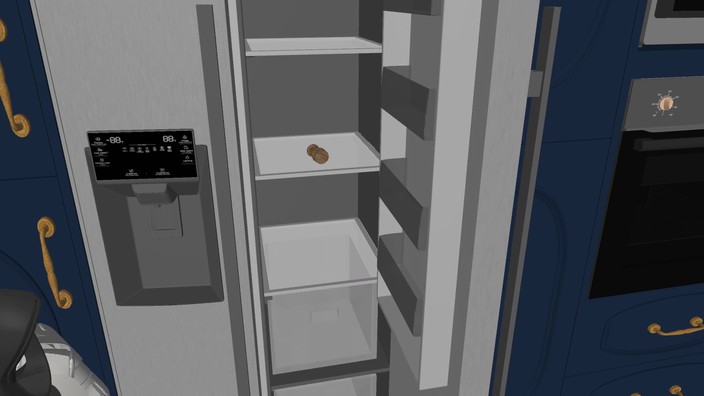}\par
  \vspace{1pt}\noindent{\footnotesize\bfseries On shelf\hfill{\normalfont\footnotesize\color{refblue}04:06.72}}\par
  \end{minipage}}\par\smallskip
{  \begin{minipage}[t]{.244\linewidth}
  \centering\includegraphics[width=\linewidth]{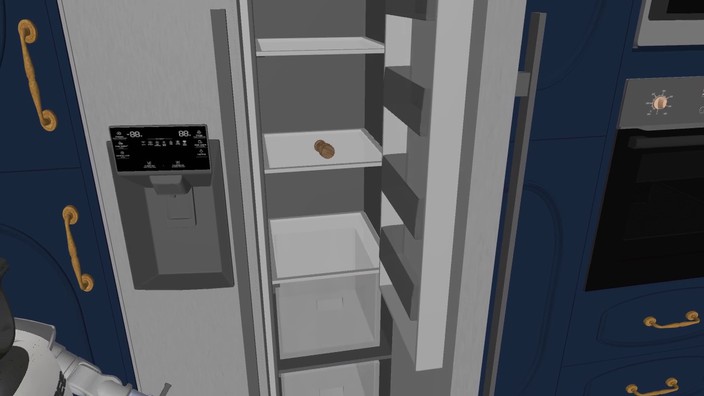}\par
  \vspace{1pt}\noindent{\footnotesize\bfseries Swing back\hfill{\normalfont\footnotesize\color{refblue}04:09.08}}\par
  \end{minipage}}\hfill%
{  \begin{minipage}[t]{.244\linewidth}
  \centering\includegraphics[width=\linewidth]{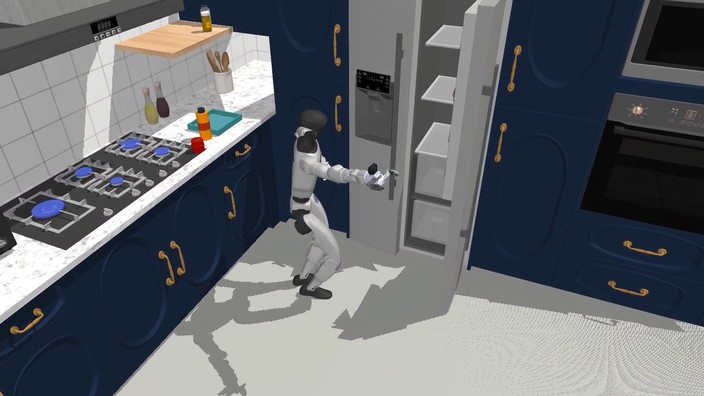}\par
  \vspace{1pt}\noindent{\footnotesize\bfseries Reach around\hfill{\normalfont\footnotesize\color{refblue}04:17.24}}\par
  \end{minipage}}\hfill%
{  \begin{minipage}[t]{.244\linewidth}
  \centering\includegraphics[width=\linewidth]{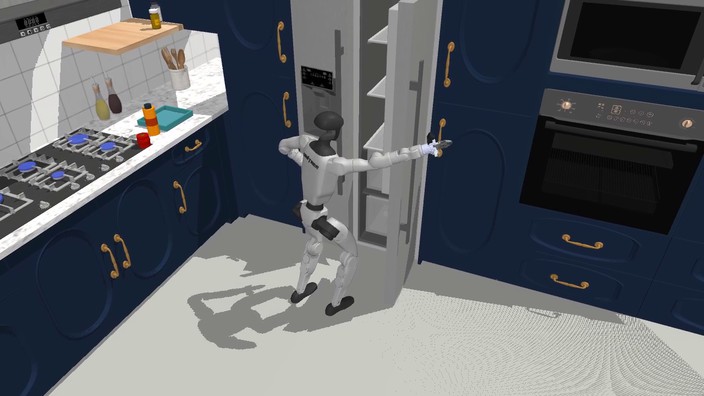}\par
  \vspace{1pt}\noindent{\footnotesize\bfseries Find edge\hfill{\normalfont\footnotesize\color{refblue}04:21.08}}\par
  \end{minipage}}\hfill%
{  \begin{minipage}[t]{.244\linewidth}
  \centering\includegraphics[width=\linewidth]{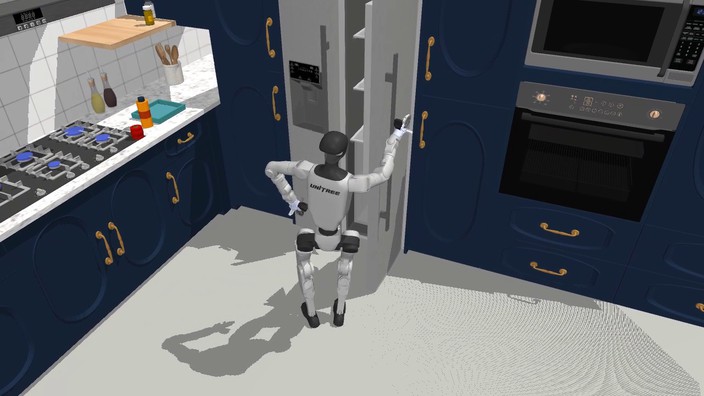}\par
  \vspace{1pt}\noindent{\footnotesize\bfseries Push edge\hfill{\normalfont\footnotesize\color{refblue}04:25.80}}\par
  \end{minipage}}\par\smallskip
{  \begin{minipage}[t]{.244\linewidth}
  \centering\includegraphics[width=\linewidth]{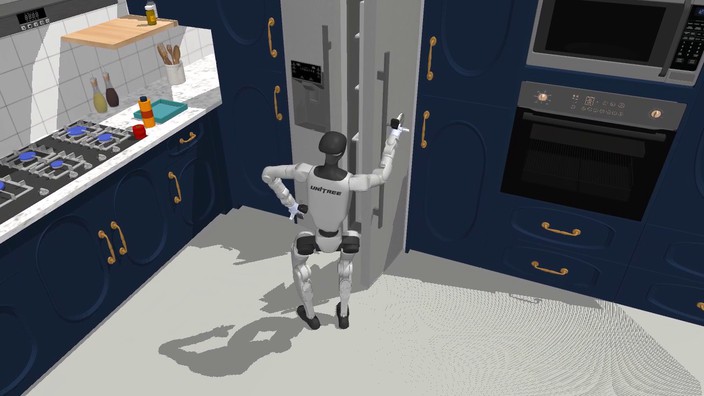}\par
  \vspace{1pt}\noindent{\footnotesize\bfseries Push again\hfill{\normalfont\footnotesize\color{refblue}04:27.32}}\par
  \end{minipage}}\hfill%
{  \begin{minipage}[t]{.244\linewidth}
  \centering\includegraphics[width=\linewidth]{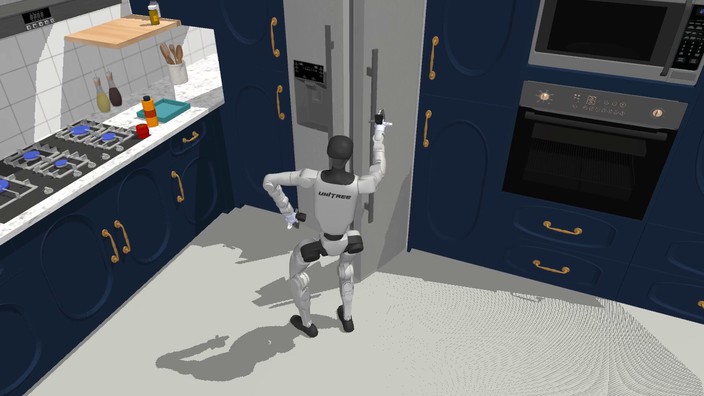}\par
  \vspace{1pt}\noindent{\footnotesize\bfseries Guide door\hfill{\normalfont\footnotesize\color{refblue}04:30.12}}\par
  \end{minipage}}\hfill%
{  \begin{minipage}[t]{.244\linewidth}
  \centering\includegraphics[width=\linewidth]{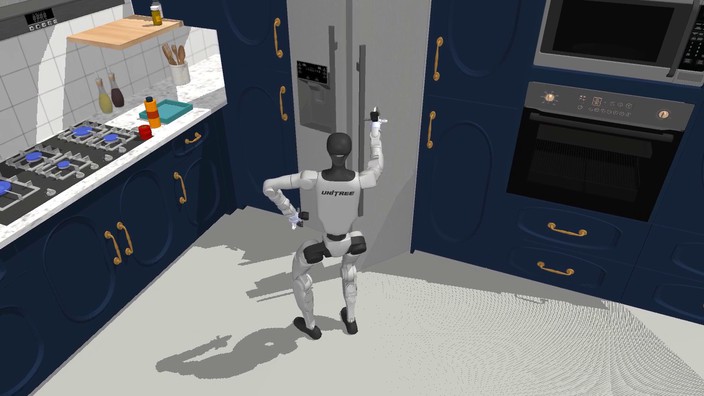}\par
  \vspace{1pt}\noindent{\footnotesize\bfseries Keep closing\hfill{\normalfont\footnotesize\color{refblue}04:32.32}}\par
  \end{minipage}}\hfill%
{  \begin{minipage}[t]{.244\linewidth}
  \centering\includegraphics[width=\linewidth]{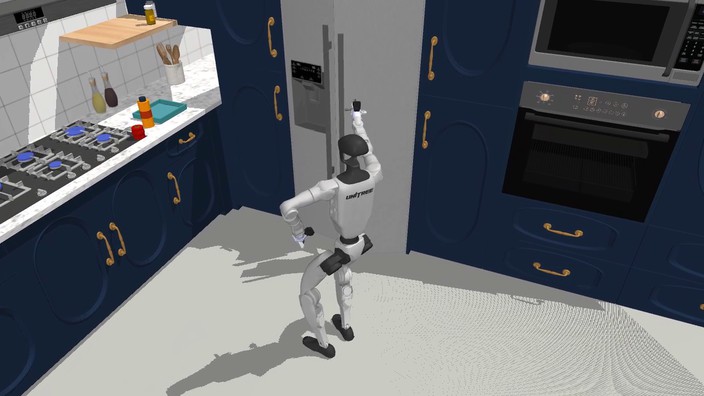}\par
  \vspace{1pt}\noindent{\footnotesize\bfseries Narrow gap\hfill{\normalfont\footnotesize\color{refblue}04:35.16}}\par
  \end{minipage}}\par\smallskip
{  \begin{minipage}[t]{.244\linewidth}
  \centering\includegraphics[width=\linewidth]{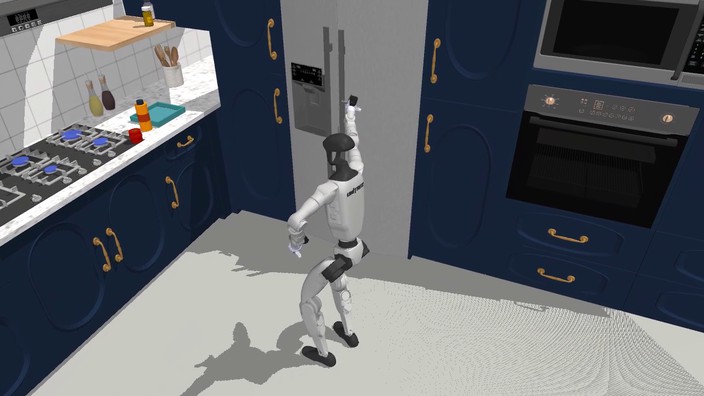}\par
  \vspace{1pt}\noindent{\footnotesize\bfseries Nearly shut\hfill{\normalfont\footnotesize\color{refblue}04:37.48}}\par
  \end{minipage}}\hfill%
{  \begin{minipage}[t]{.244\linewidth}
  \centering\includegraphics[width=\linewidth]{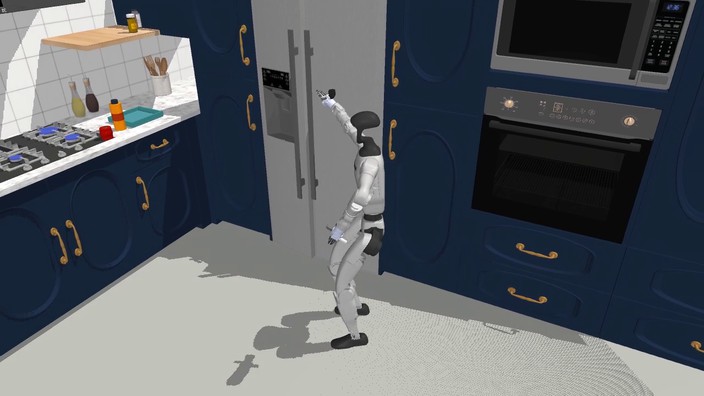}\par
  \vspace{1pt}\noindent{\footnotesize\bfseries Final push\hfill{\normalfont\footnotesize\color{refblue}04:41.16}}\par
  \end{minipage}}\hfill%
{  \begin{minipage}[t]{.244\linewidth}
  \centering\includegraphics[width=\linewidth]{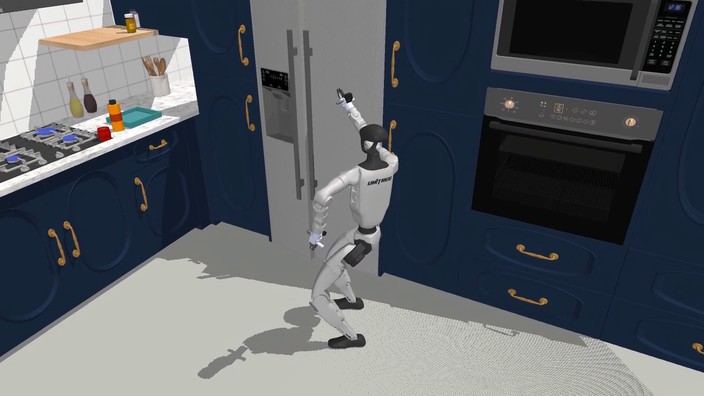}\par
  \vspace{1pt}\noindent{\footnotesize\bfseries Retract\hfill{\normalfont\footnotesize\color{refblue}04:43.56}}\par
  \end{minipage}}\hfill%
{  \begin{minipage}[t]{.244\linewidth}
  \centering\includegraphics[width=\linewidth]{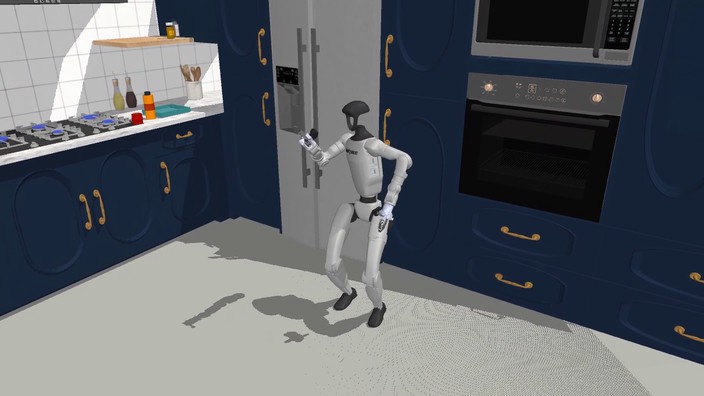}\par
  \vspace{1pt}\noindent{\footnotesize\bfseries Step clear\hfill{\normalfont\footnotesize\color{refblue}04:49.00}}\par
  \end{minipage}}\par\smallskip
\caption{\textbf{Placement and closure.} The robot uses the same right gripper to open the door, carry the shaker and close the door. The script commands release at 241.02\,s. The next video frame is at 241.04\,s. When the door swings back toward its opening limit, the robot moves its hand to the outer edge and follows ten successive waypoints before a final push.}
\label{fig:cleanup-c}
\end{figure}

\topic{Timing and commands.} We recorded 16,500 consecutive control steps over 330\,s, with ten 2\,ms physics steps per command. The script issued 2,711 root commands and 13,789 right-wrist commands. The last movement ended at 287\,s. The 293\,s video omits 37\,s of the final hold. Figures~\ref{fig:cleanup-a}--\ref{fig:cleanup-c} sample the same 25\,Hz recording, with time measured from the start of the simulation.

\clearpage
\subsection{Third pickup and door opening}
\topic{Grasp retry.} The script used color and depth to localize the cartons. On the first attempt at the orange carton the fingers closed past the empty-grasp threshold. The script scanned again and repeated the reach. The second grasp held as the robot rose and carried the carton to the bin.

\clearpage
\subsection{Shaker transfer and door closure}
\topic{Final state.} We checked the last 5\,s of recorded states. The shaker center remained over the shelf, within 2.5\,cm of its resting height of 1.112\,m, and the absolute door angle stayed below \(1^\circ\). A contact check on the final state confirmed that the shelf supported the shaker. The shaker lay on its side.

\clearpage
\newcommand{\kDetail}[5]{%
\begin{minipage}[t]{#1\linewidth}
\centering #2\par\vspace{1.2pt}
{\footnotesize\noindent\textbf{#3}\hfill #4\hfill\textcolor{refblue}{#5}\par}
\end{minipage}}
\subsection{What changed after the missed grasp?}\label{sec:pickup-details}
The first time the fingers closed, the orange carton stayed on the floor. On the second attempt its center reached 0.22\,m at 115.44\,s, before the switch to root control. The robot then straightened and walked while holding the carton. At the bin, a wrist command lifted the carton above the rim.
\begin{figure}[!htbp]
\centering
\kDetail{.324}{\includegraphics[width=\linewidth,trim={280.0bp 166.0bp 360.0bp 194.0bp},clip]{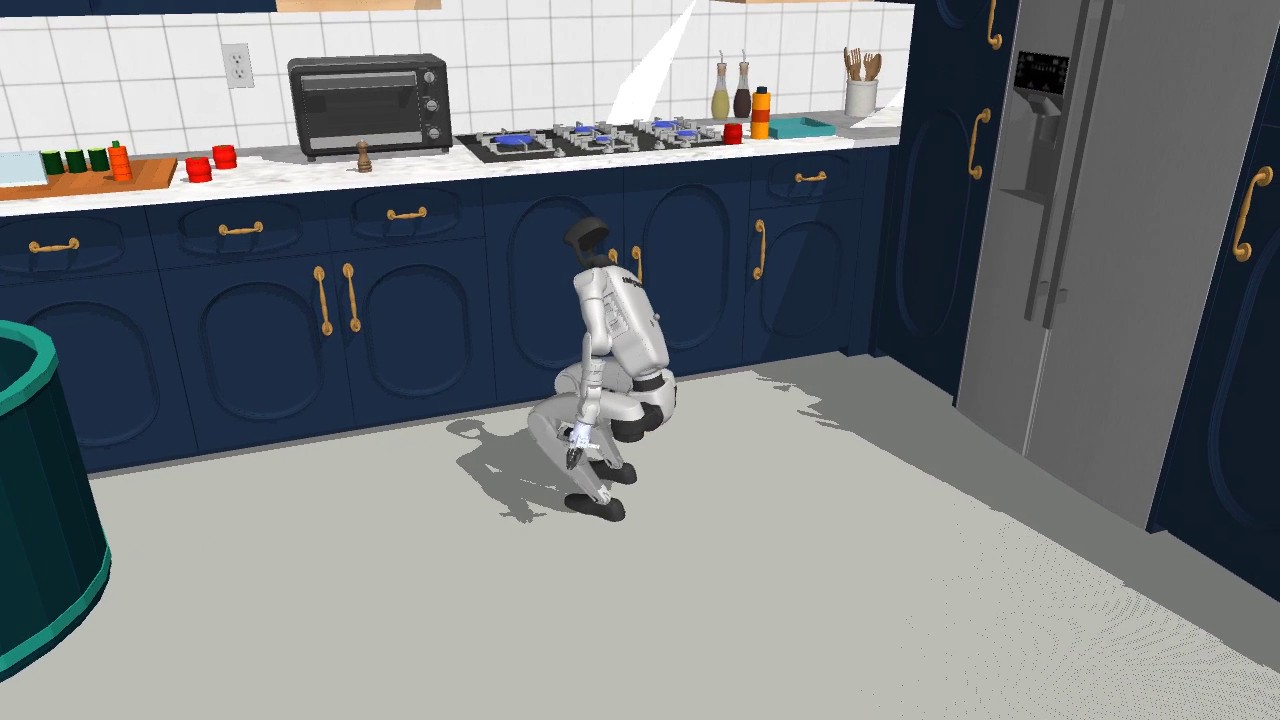}}{Lower wrist}{0.43\,m}{01:44.32}
\hfill%
\kDetail{.324}{\includegraphics[width=\linewidth,trim={305.0bp 140.0bp 335.0bp 220.0bp},clip]{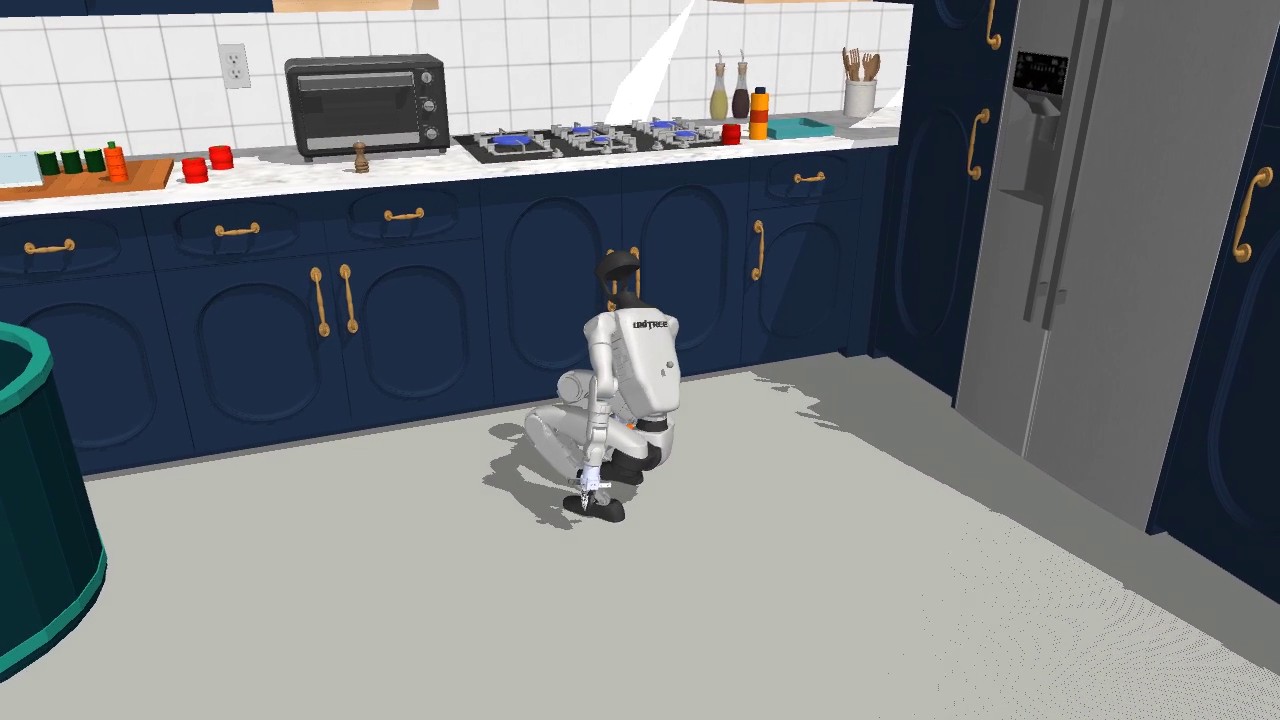}}{Empty grasp}{0.28\,m}{01:45.64}
\hfill%
\kDetail{.324}{\includegraphics[width=\linewidth,trim={302.0bp 162.0bp 338.0bp 198.0bp},clip]{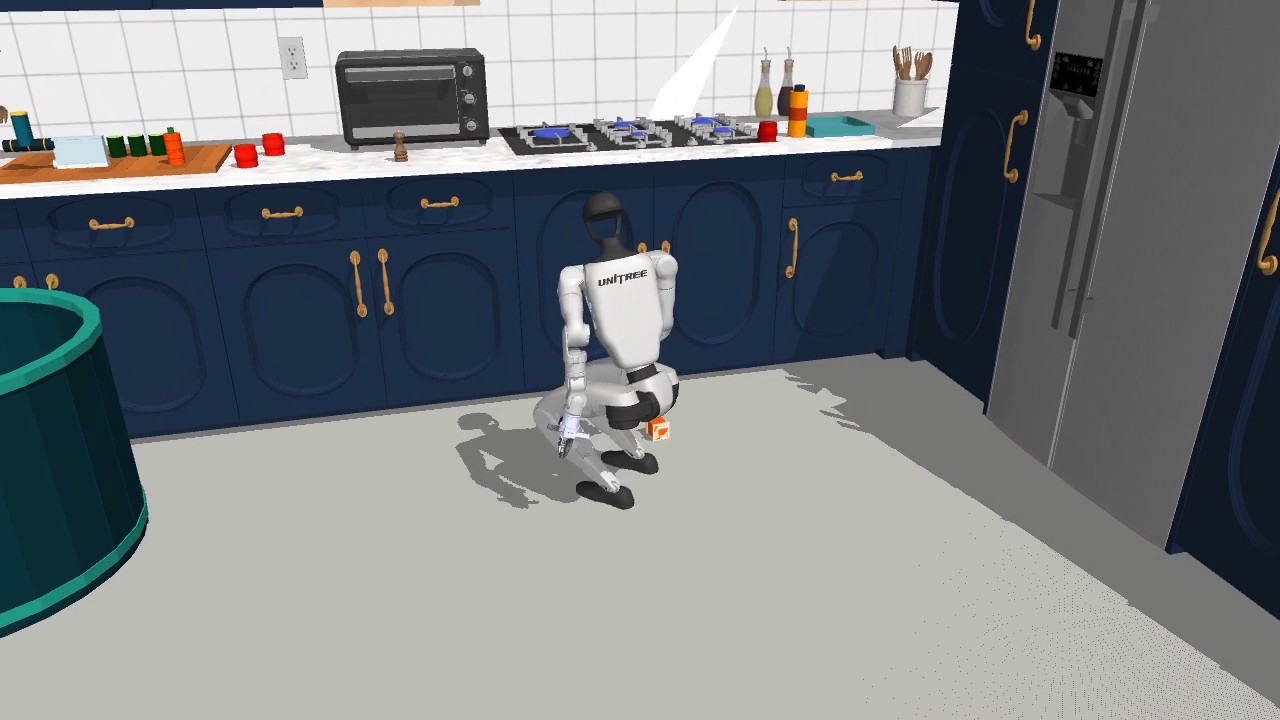}}{Reopen}{0.43\,m}{01:46.84}
\par\smallskip
\kDetail{.324}{\includegraphics[width=\linewidth,trim={310.0bp 159.375bp 310.0bp 189.375bp},clip]{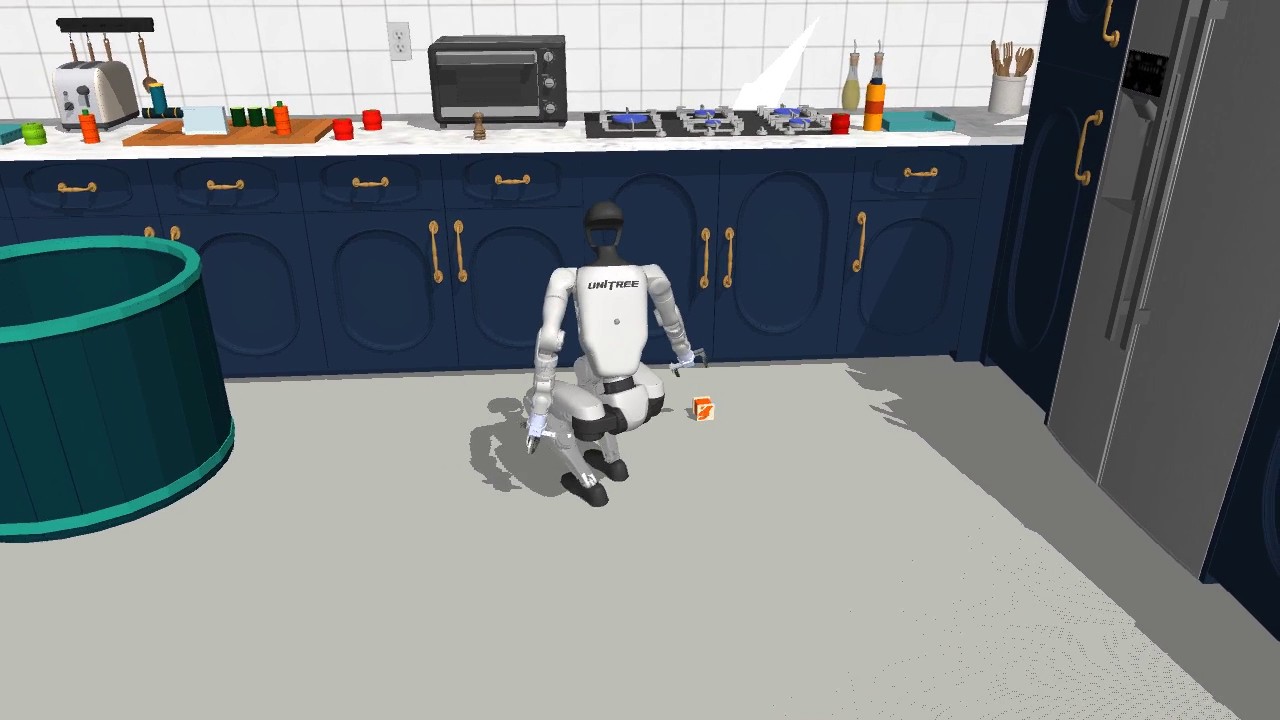}}{Reposition}{0.40\,m}{01:49.96}
\hfill%
\kDetail{.324}{\includegraphics[width=\linewidth,trim={308.0bp 135.0bp 332.0bp 225.0bp},clip]{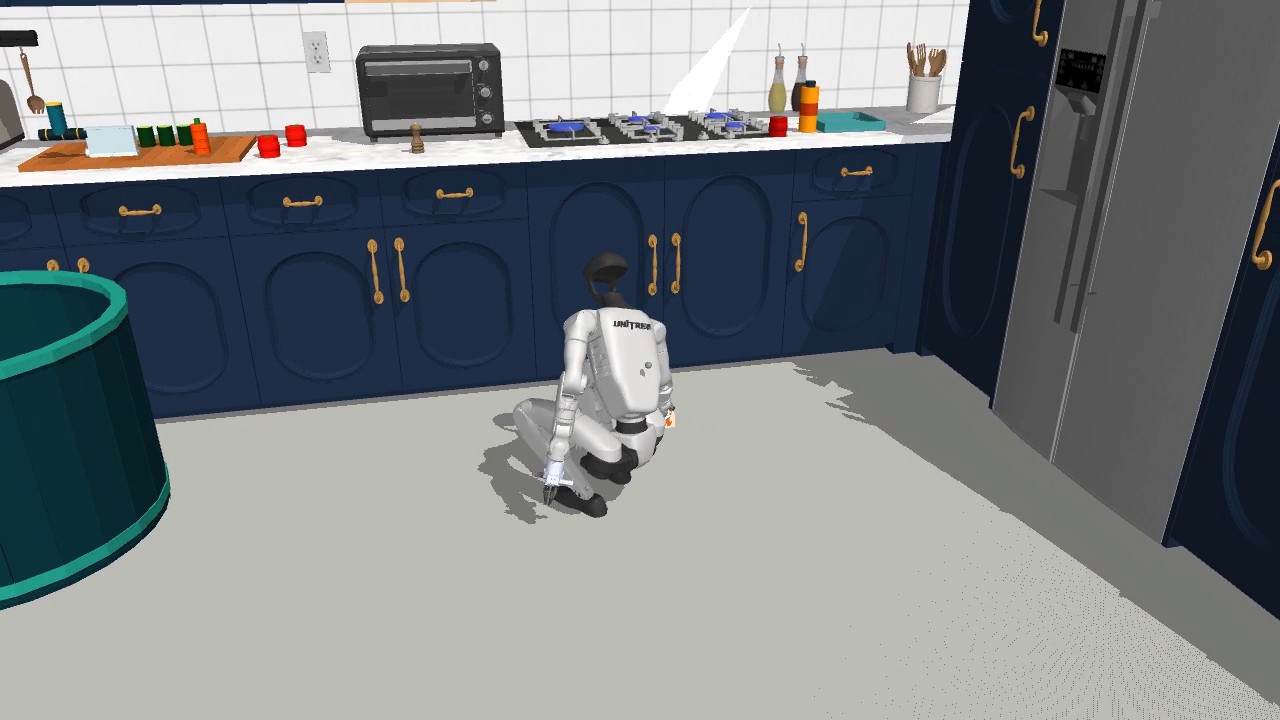}}{Close again}{0.29\,m}{01:53.52}
\hfill%
\kDetail{.324}{\includegraphics[width=\linewidth,trim={308.0bp 151.0bp 332.0bp 209.0bp},clip]{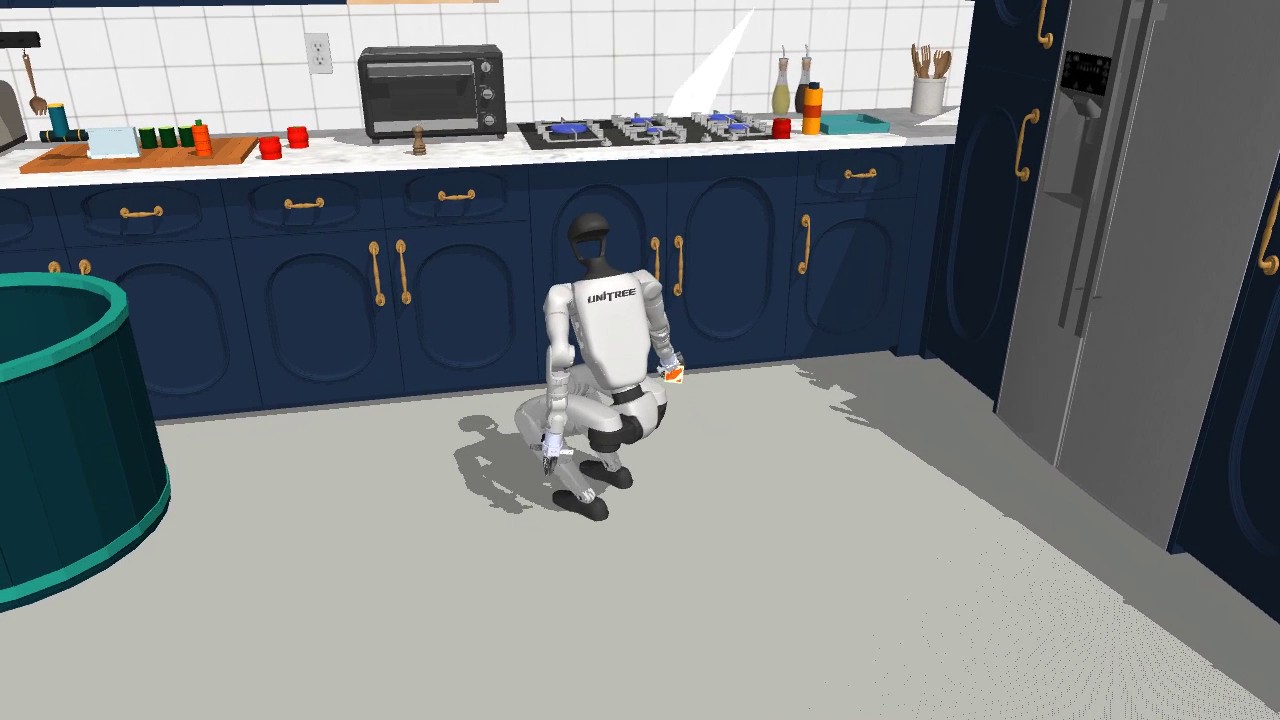}}{Lift carton}{0.39\,m}{01:55.44}
\par\smallskip
\kDetail{.324}{\includegraphics[width=\linewidth,trim={270.0bp 155.5bp 290.0bp 159.5bp},clip]{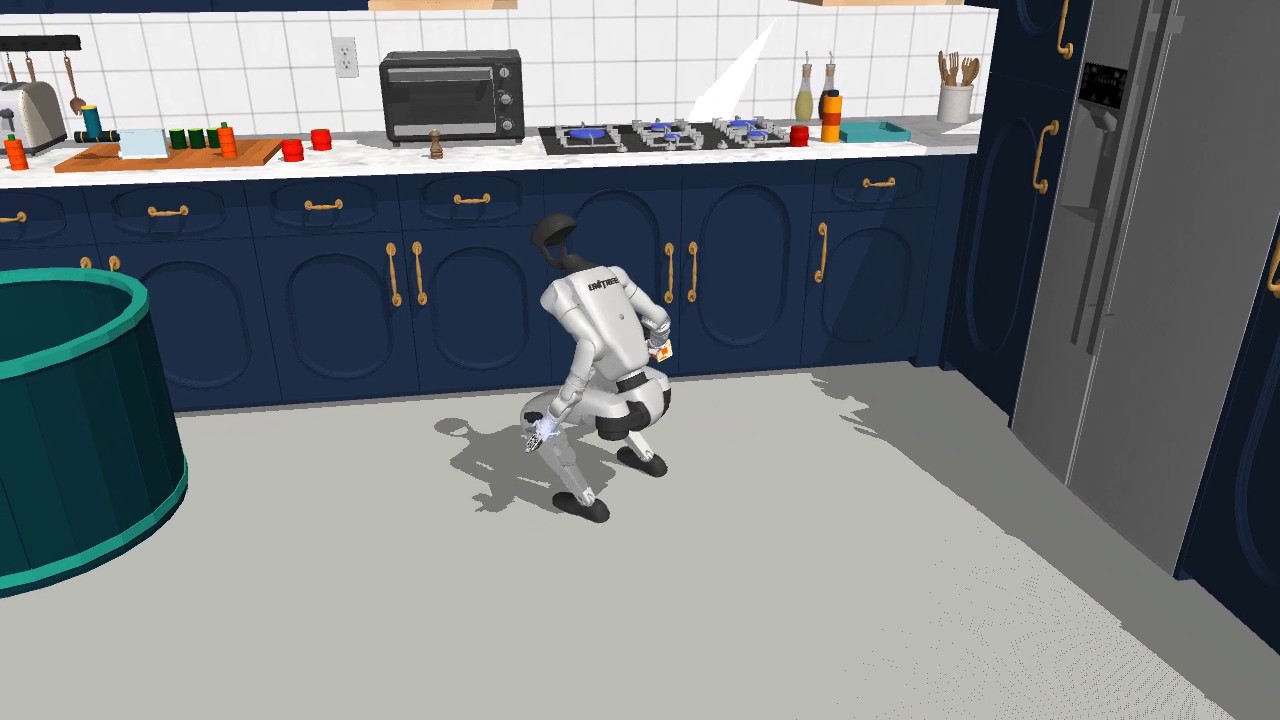}}{Rise}{0.45\,m}{01:56.48}
\hfill%
\kDetail{.324}{\includegraphics[width=\linewidth,trim={136.0bp 108.75bp 304.0bp 138.75bp},clip]{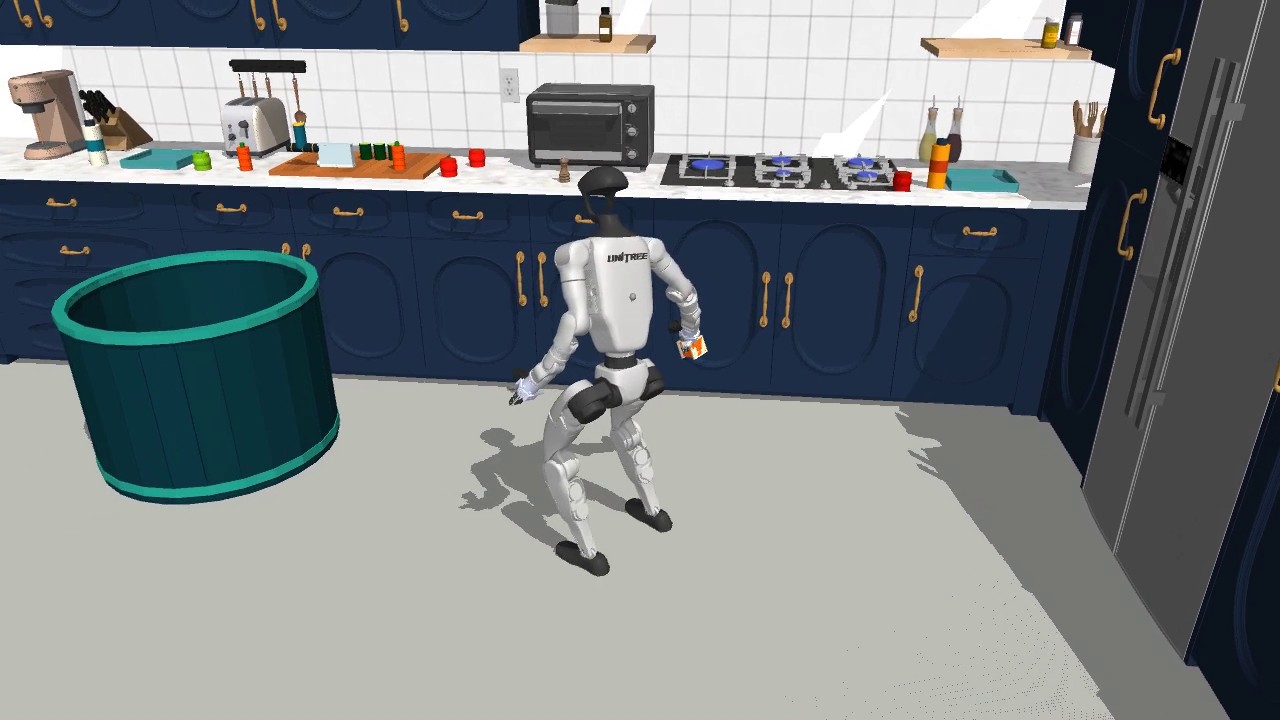}}{Stand}{0.73\,m}{01:58.44}
\hfill%
\kDetail{.324}{\includegraphics[width=\linewidth,trim={65.0bp 98.5bp 335.0bp 126.5bp},clip]{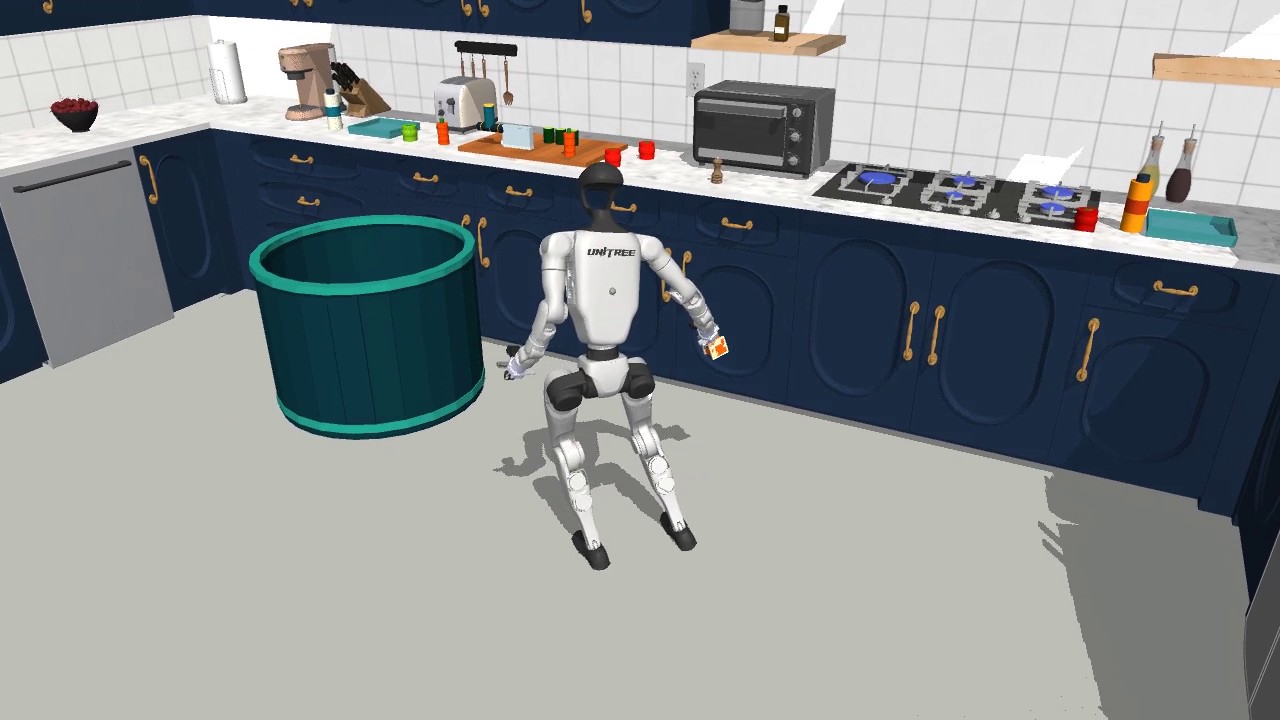}}{Start carry}{0.73\,m}{02:01.00}
\par\smallskip
\kDetail{.324}{\includegraphics[width=\linewidth,trim={84.0bp 107.875bp 328.0bp 123.875bp},clip]{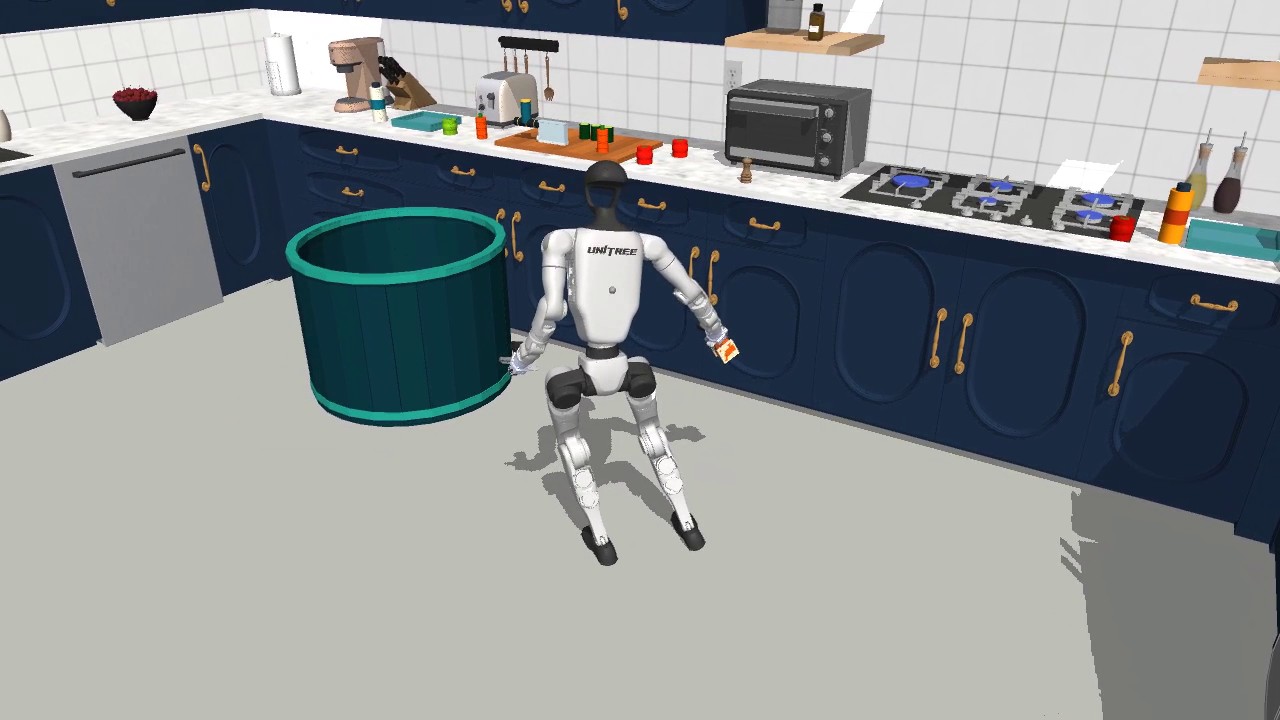}}{Approach bin}{0.73\,m}{02:05.32}
\hfill%
\kDetail{.324}{\includegraphics[width=\linewidth,trim={202.0bp 195.0bp 278.0bp 75.0bp},clip]{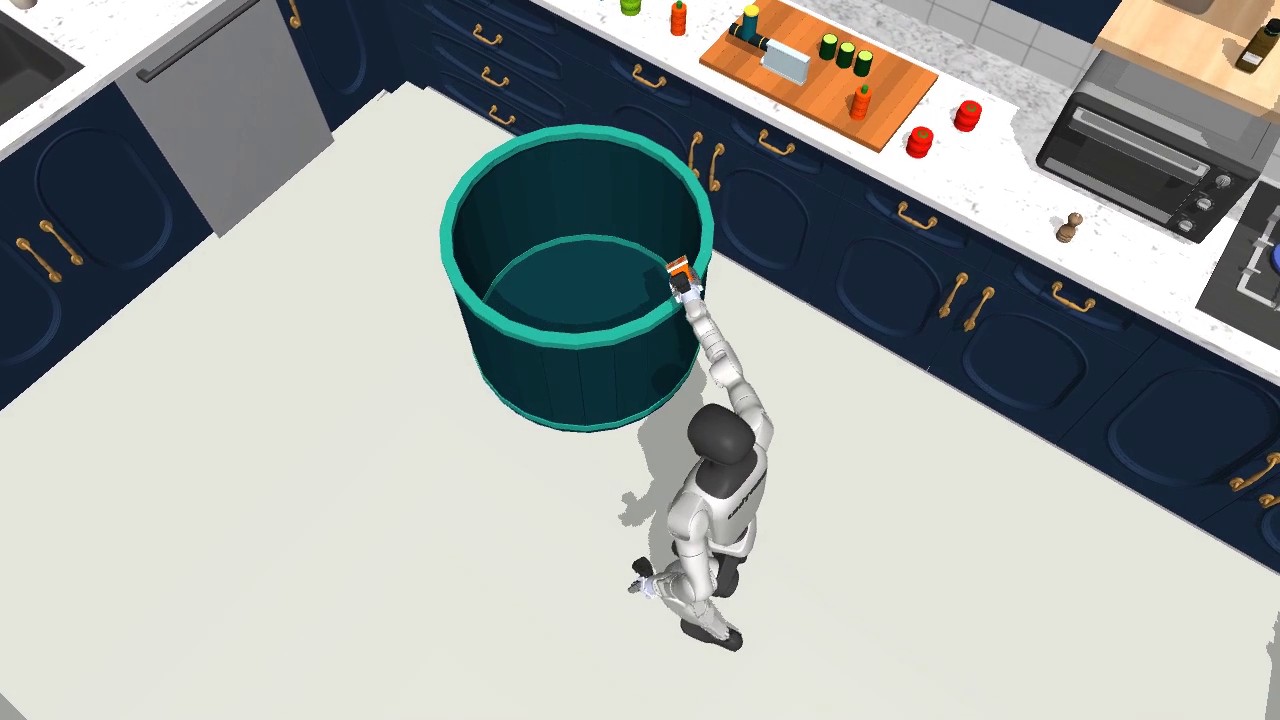}}{Over rim}{0.73\,m}{02:15.48}
\hfill%
\kDetail{.324}{\includegraphics[width=\linewidth,trim={220.0bp 180.0bp 260.0bp 90.0bp},clip]{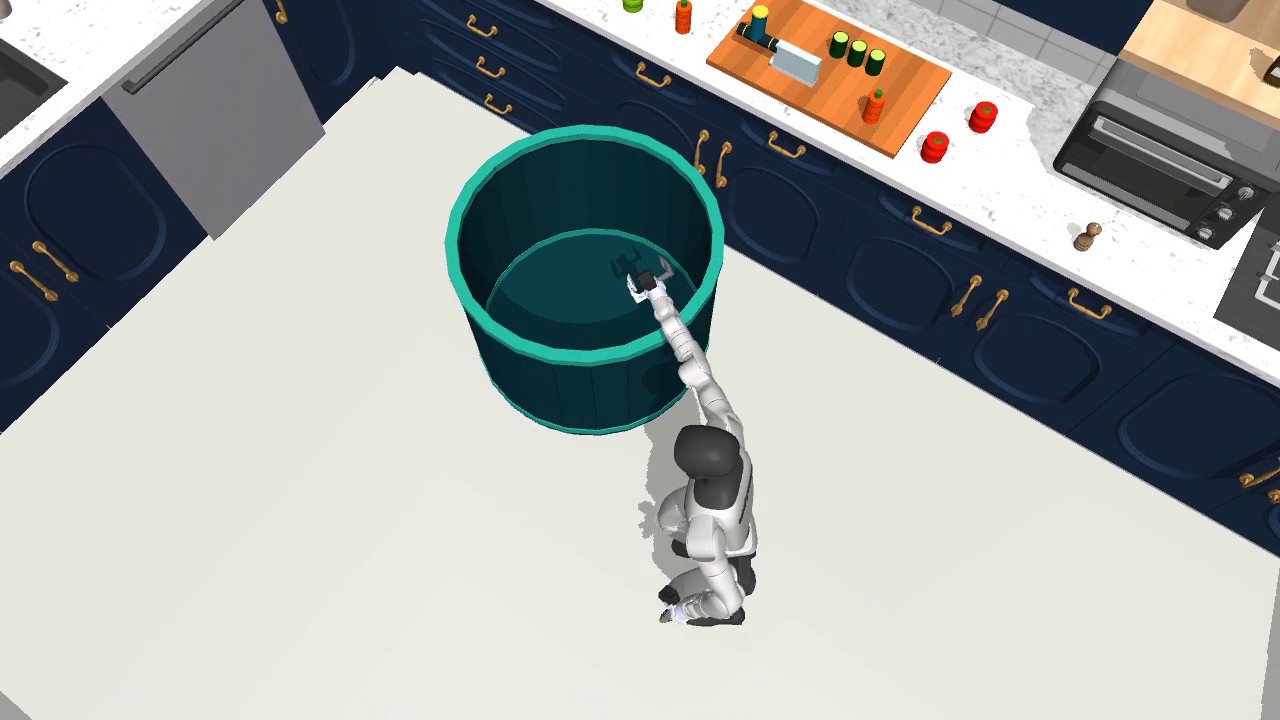}}{After release}{0.72\,m}{02:16.16}
\par\smallskip
\vspace{4pt}
\includegraphics[width=\linewidth]{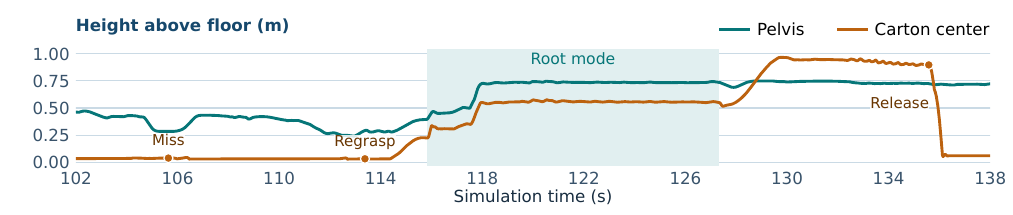}
\caption{\textbf{Two grasp attempts and one delivery.} Each crop gives the measured pelvis height and the video timestamp. The curves use the recorded 50\,Hz simulation states. Shading marks root control from 115.82 to 127.32\,s. The carton rises with the pelvis during this interval and again when the robot extends the wrist over the bin.}
\label{fig:pickup-detail}
\end{figure}
\clearpage
\subsection{How far did the door move during placement?}\label{sec:door-details}
The door stayed near \(69.5^\circ\) while the robot fetched the shaker. The door swung back to its \(90^\circ\) limit as the right gripper withdrew from the shelf. The robot then reached around the outside edge to close the door. The recorded hinge angle lets us distinguish the two openings even when the robot obscures the handle.
\begin{figure}[!htbp]
\centering
\kDetail{.324}{\includegraphics[width=\linewidth,trim={258.0bp 187.125bp 258.0bp 103.125bp},clip]{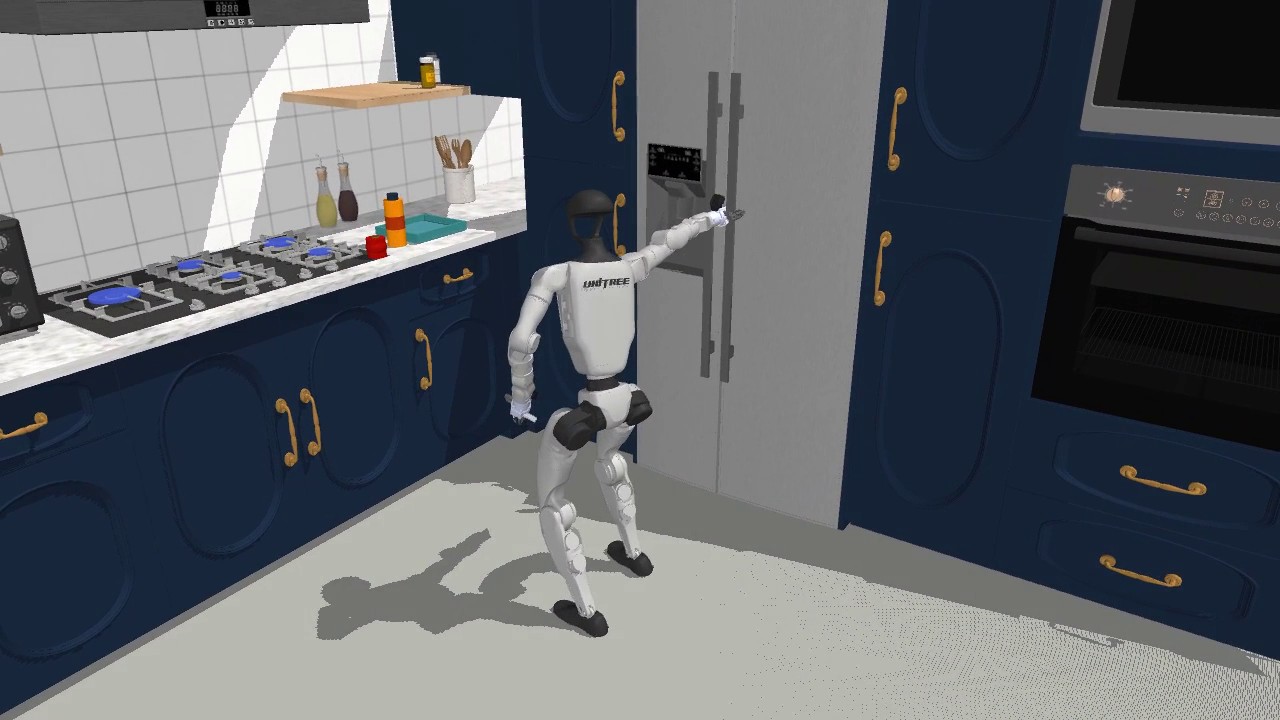}}{Grip handle}{\(0.0^\circ\)}{02:39.96}
\hfill%
\kDetail{.324}{\includegraphics[width=\linewidth,trim={268.0bp 178.0bp 244.0bp 110.0bp},clip]{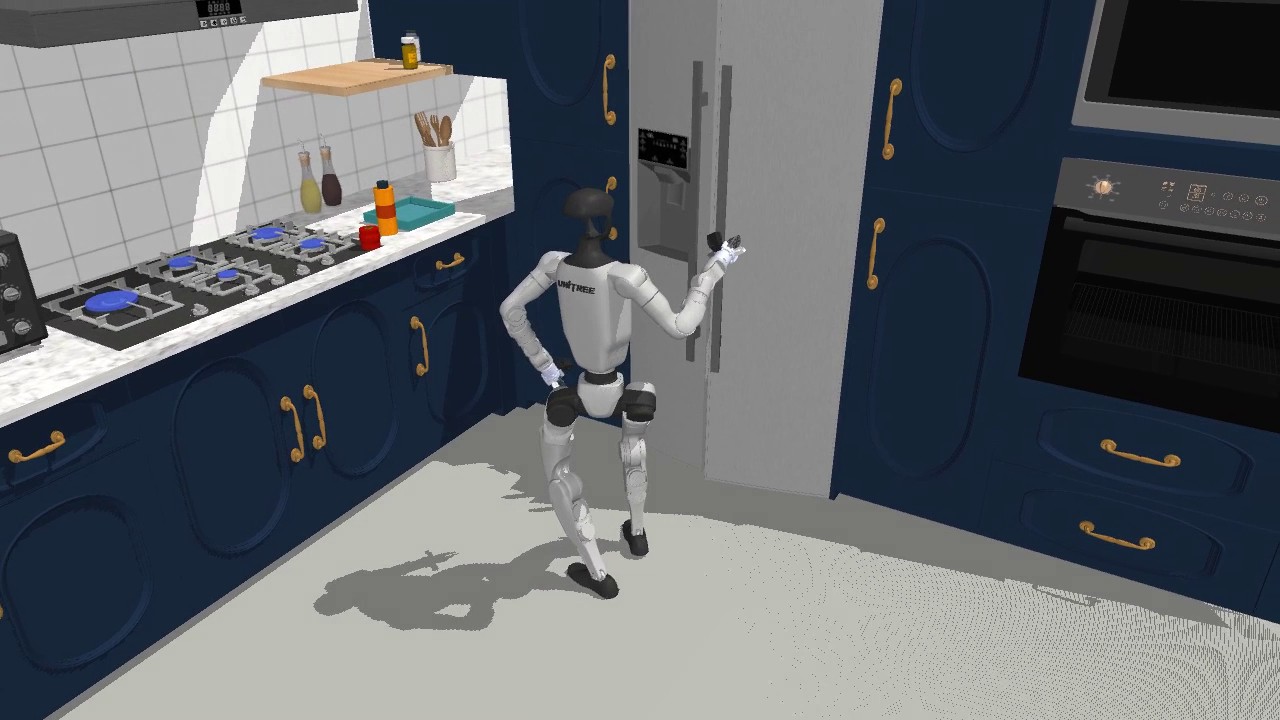}}{First pull}{\(12.3^\circ\)}{02:44.00}
\hfill%
\kDetail{.324}{\includegraphics[width=\linewidth,trim={228.0bp 173.375bp 296.0bp 121.375bp},clip]{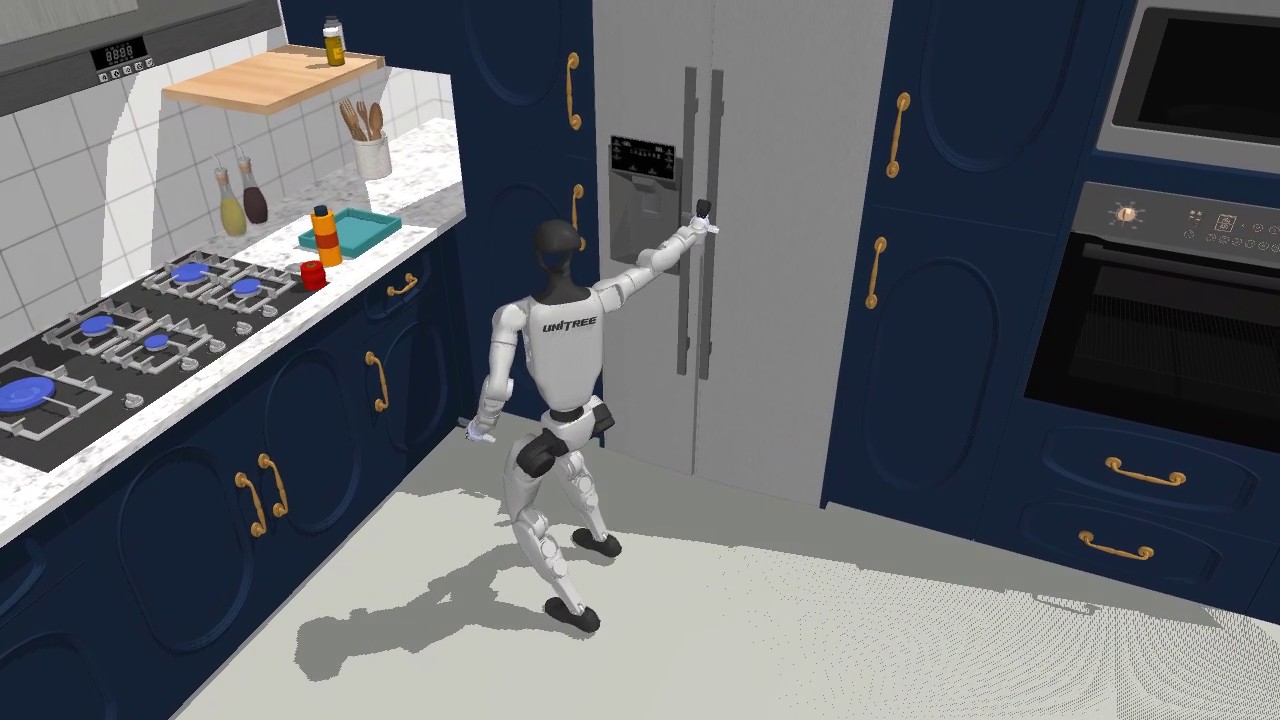}}{Swing shut}{\(0.0^\circ\)}{02:48.40}
\par\smallskip
\kDetail{.324}{\includegraphics[width=\linewidth,trim={228.0bp 169.0bp 252.0bp 101.0bp},clip]{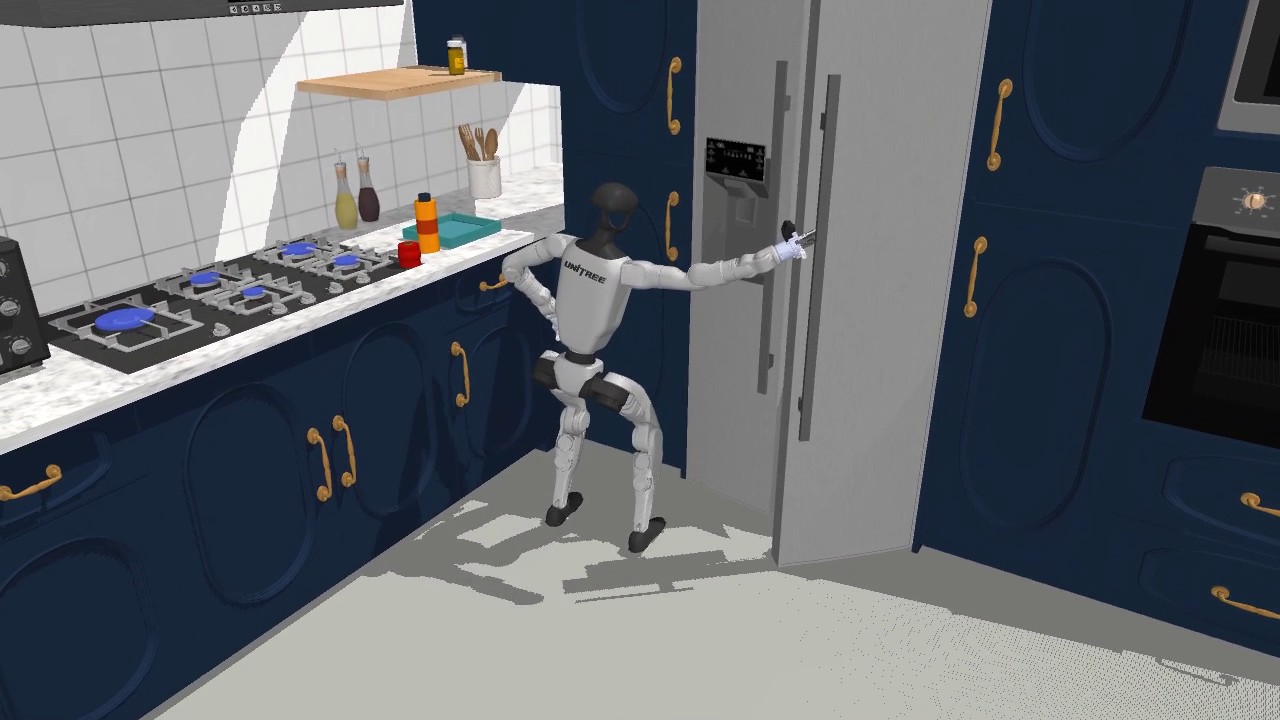}}{Push edge}{\(42.9^\circ\)}{02:56.76}
\hfill%
\kDetail{.324}{\includegraphics[width=\linewidth,trim={227.0bp 160.5bp 205.0bp 82.5bp},clip]{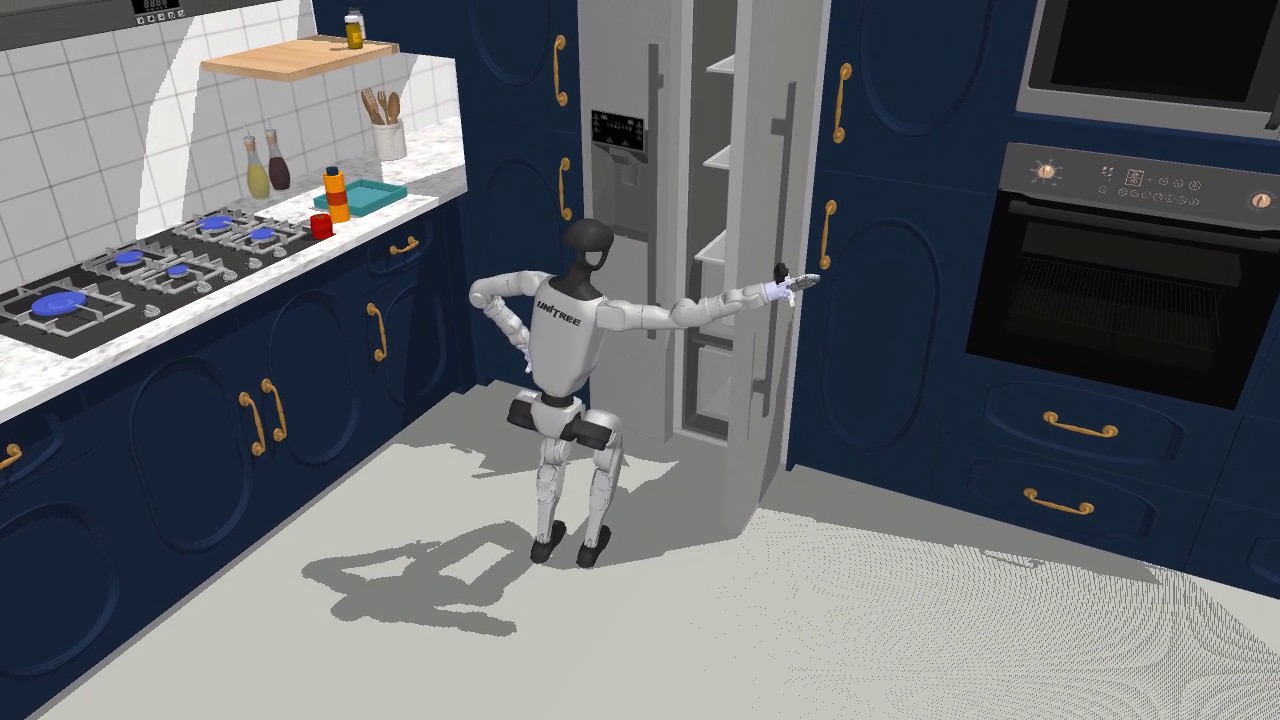}}{Fully open}{\(90.0^\circ\)}{02:59.80}
\hfill%
\kDetail{.324}{\includegraphics[width=\linewidth,trim={252.0bp 160.5bp 180.0bp 82.5bp},clip]{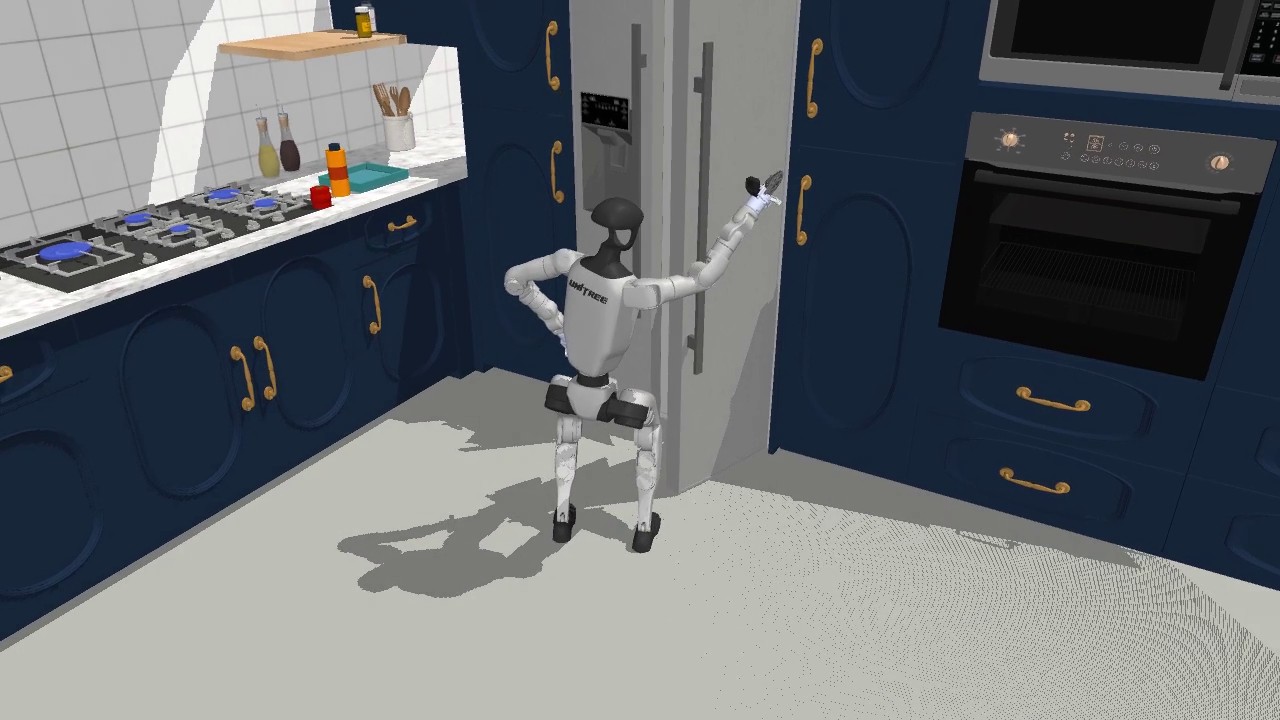}}{After nudges}{\(69.5^\circ\)}{03:10.88}
\par\smallskip
\kDetail{.324}{\includegraphics[width=\linewidth,trim={239.0bp 169.5bp 385.0bp 181.5bp},clip]{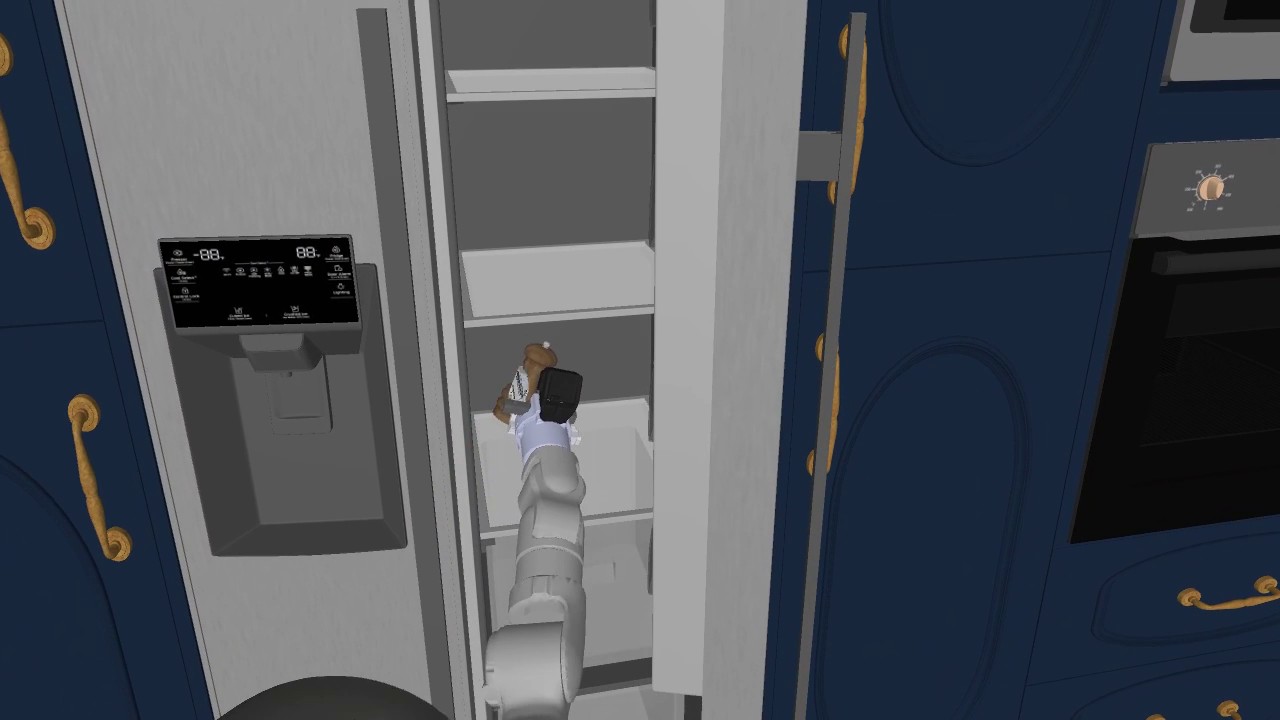}}{Insert shaker}{\(69.5^\circ\)}{03:59.52}
\hfill%
\kDetail{.324}{\includegraphics[width=\linewidth,trim={207.0bp 206.875bp 365.0bp 114.875bp},clip]{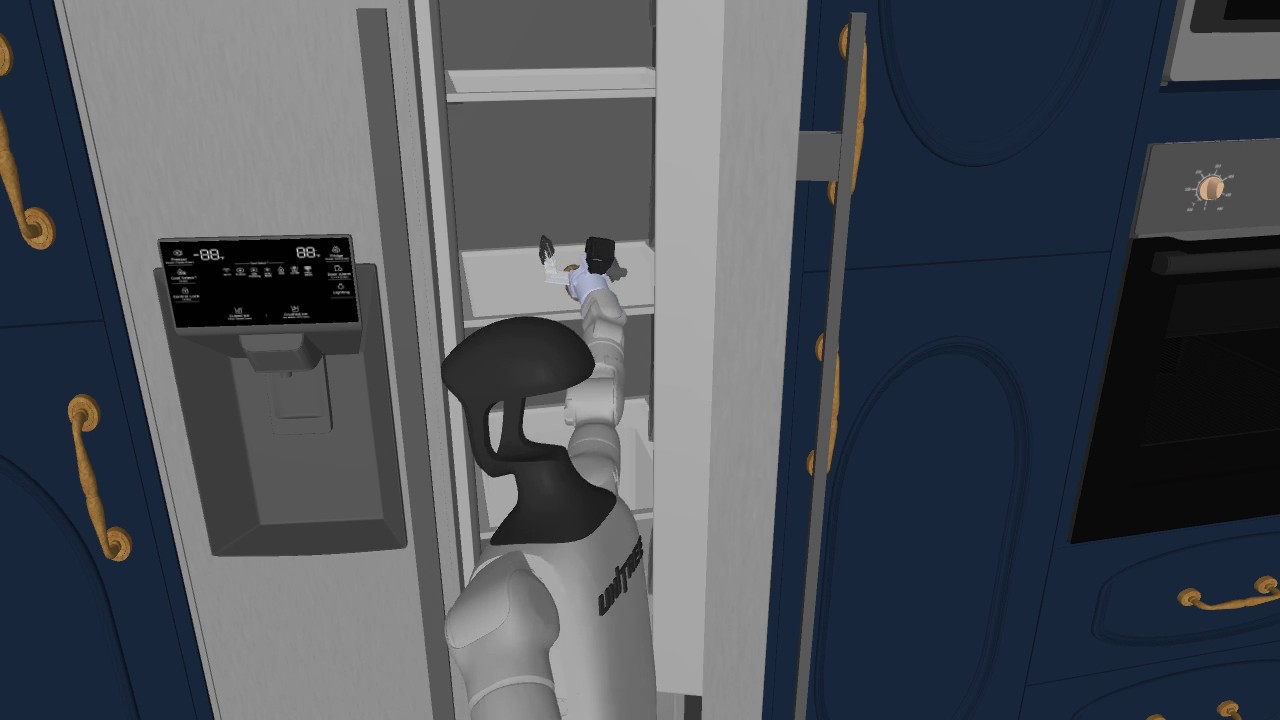}}{Release}{\(69.5^\circ\)}{04:01.52}
\hfill%
\kDetail{.324}{\includegraphics[width=\linewidth,trim={233.0bp 197.5bp 327.0bp 117.5bp},clip]{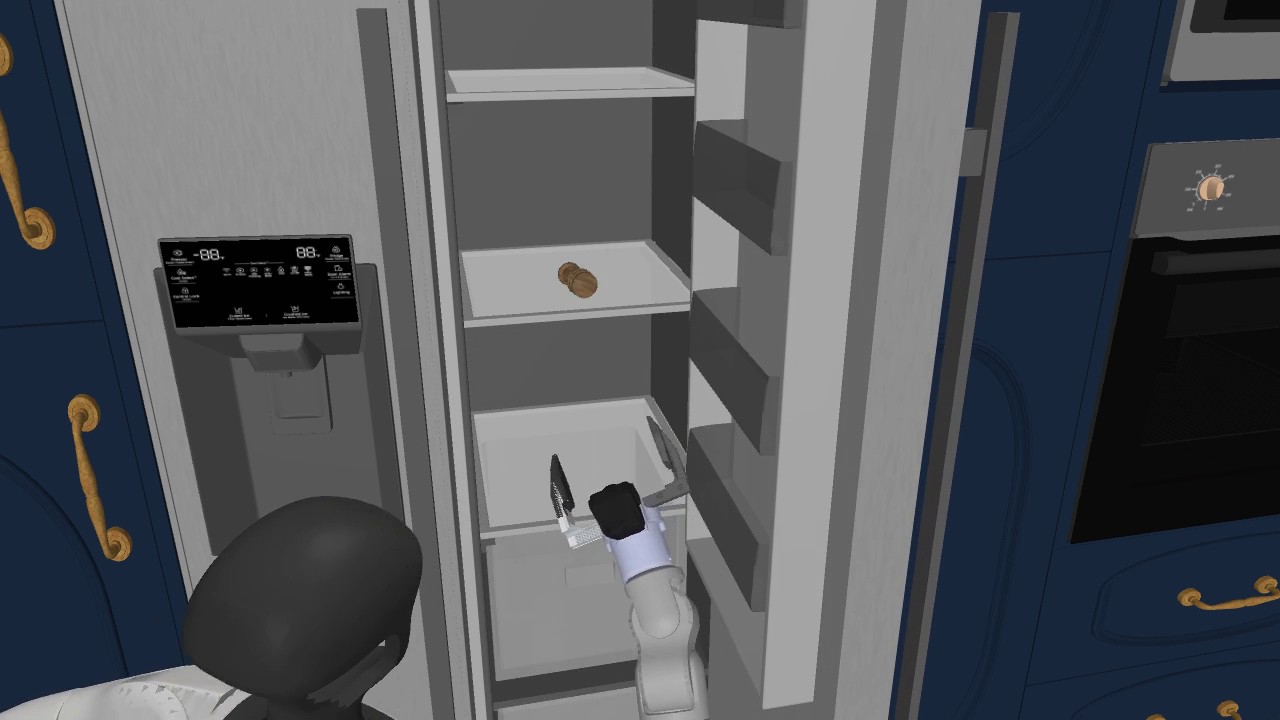}}{Reopen}{\(89.2^\circ\)}{04:05.52}
\par\smallskip
\kDetail{.324}{\includegraphics[width=\linewidth,trim={255.0bp 127.125bp 165.0bp 109.125bp},clip]{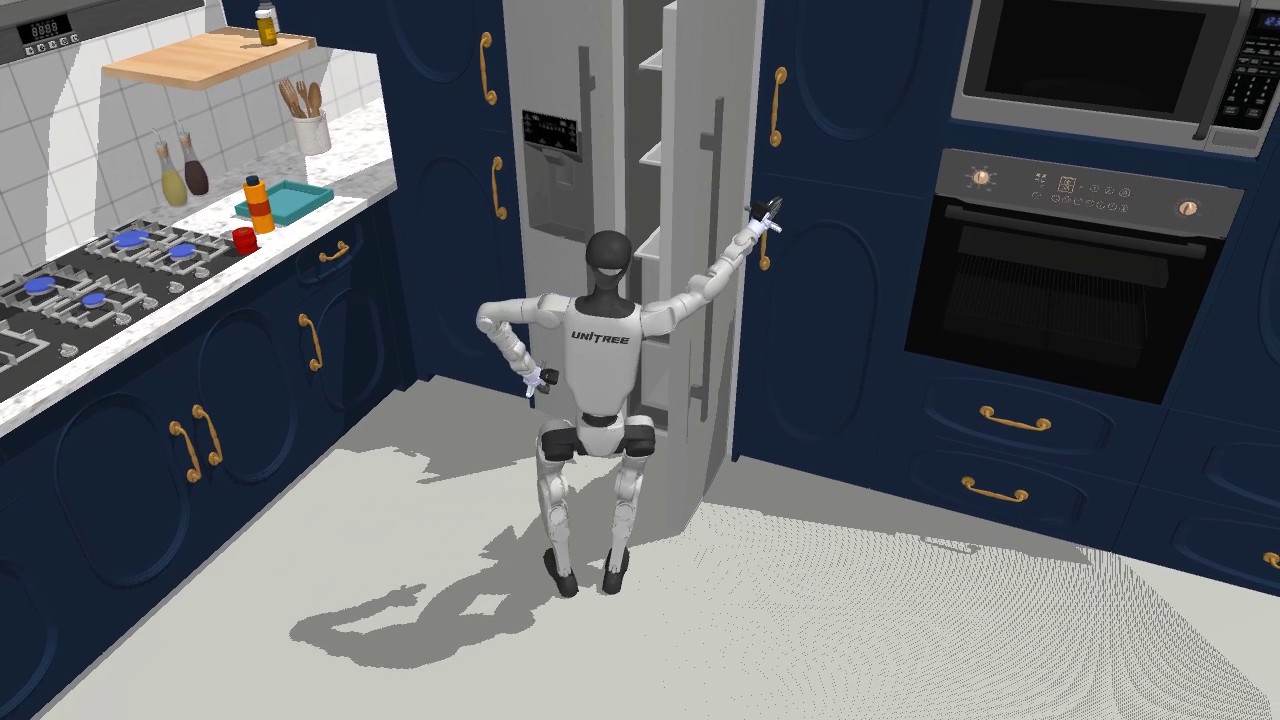}}{Push outside}{\(87.4^\circ\)}{04:23.76}
\hfill%
\kDetail{.324}{\includegraphics[width=\linewidth,trim={250.0bp 155.0bp 230.0bp 115.0bp},clip]{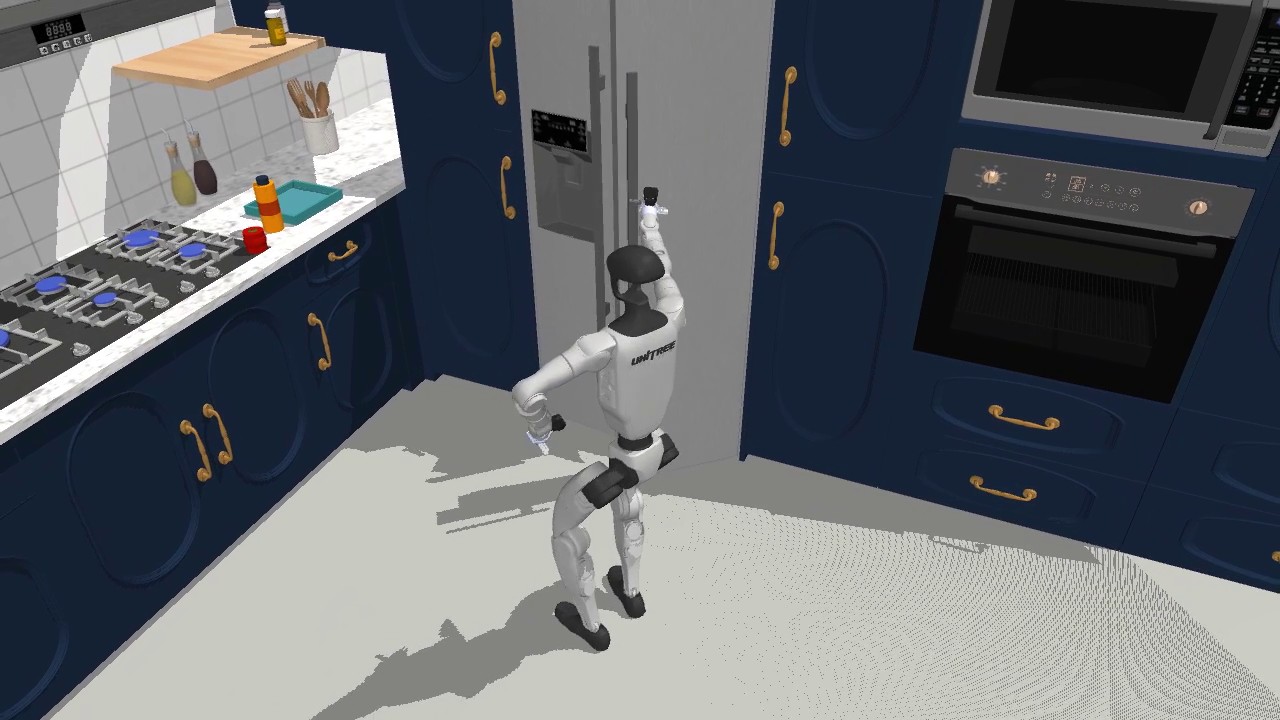}}{Closing}{\(37.9^\circ\)}{04:34.40}
\hfill%
\kDetail{.324}{\includegraphics[width=\linewidth,trim={228.0bp 135.0bp 188.0bp 99.0bp},clip]{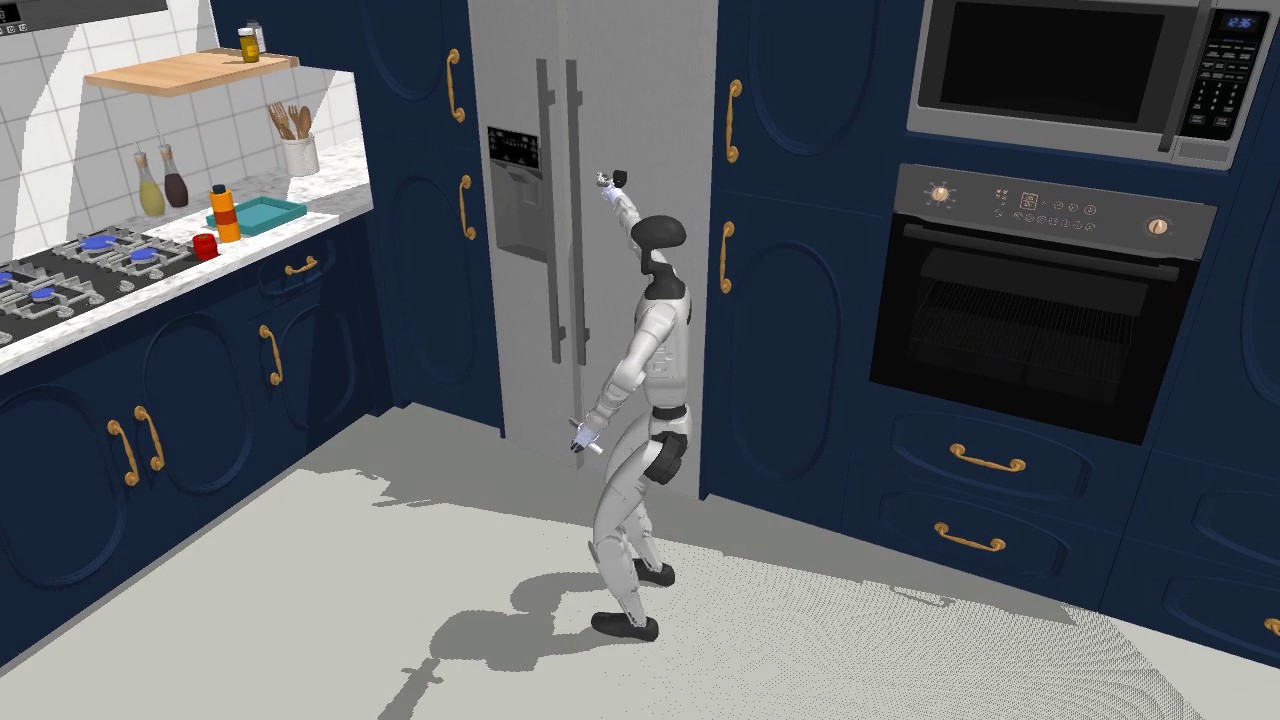}}{Closed}{\(0.0^\circ\)}{04:40.80}
\par\smallskip
\vspace{4pt}
\includegraphics[width=\linewidth]{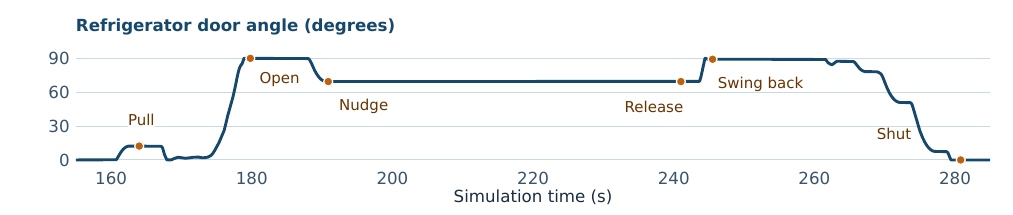}
\caption{\textbf{Door motion before and after the transfer.} Each crop gives the hinge angle and video timestamp. Zero denotes a closed door. The plot shows the full 50\,Hz angle trace over this interval. We read the hinge state offline. Neither the script nor the whole-body policy received it.}
\label{fig:door-detail}
\end{figure}
\clearpage
\subsection{Switching between wrist and root commands}\label{sec:control-details}
The script issued joystick commands through the Free interface. In wrist mode, stick deflection adjusts the target in three dimensions. In root mode, the planar axes command walking and a separate input changes the normalized height target. The gripper can stay closed across a mode switch.
\begin{figure}[!htbp]
\centering
\kDetail{.493}{\includegraphics[width=\linewidth]{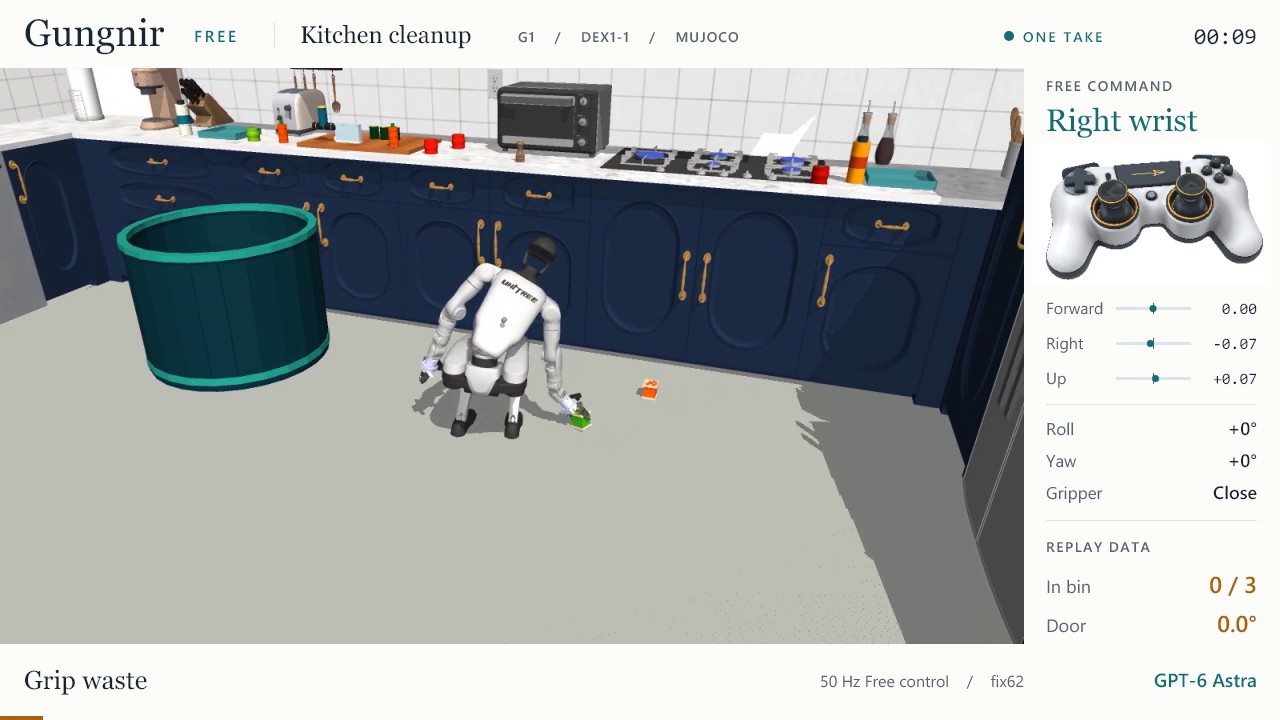}}{Grasp the green carton}{Wrist}{00:09.80}
\hfill%
\kDetail{.493}{\includegraphics[width=\linewidth]{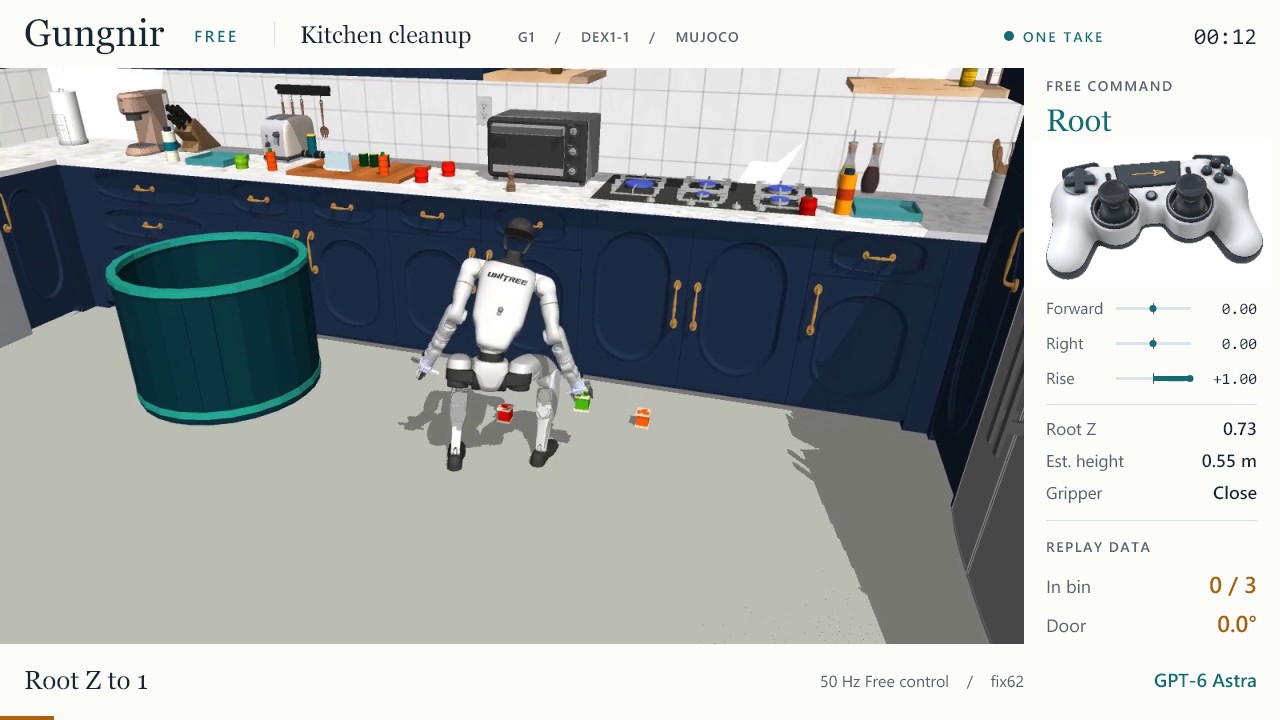}}{Raise the root}{Root}{00:12.32}
\par\smallskip
\kDetail{.493}{\includegraphics[width=\linewidth]{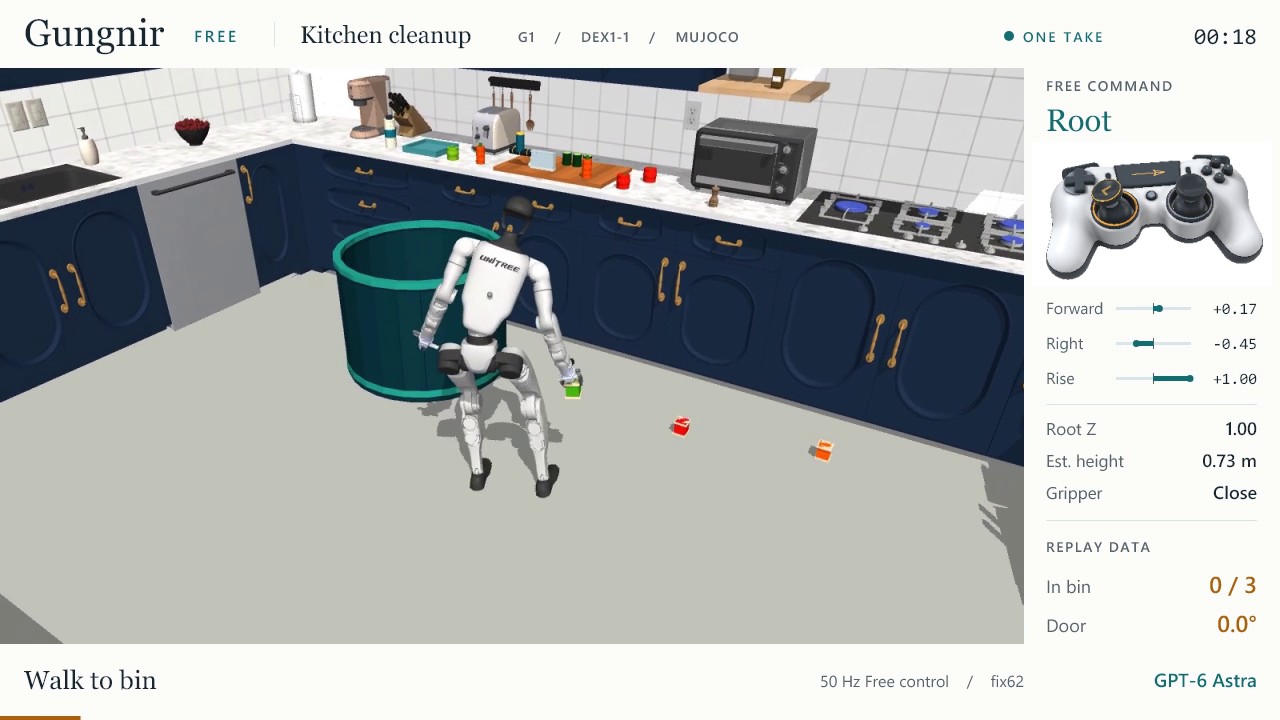}}{Walk to the bin}{Root}{00:18.40}
\hfill%
\kDetail{.493}{\includegraphics[width=\linewidth]{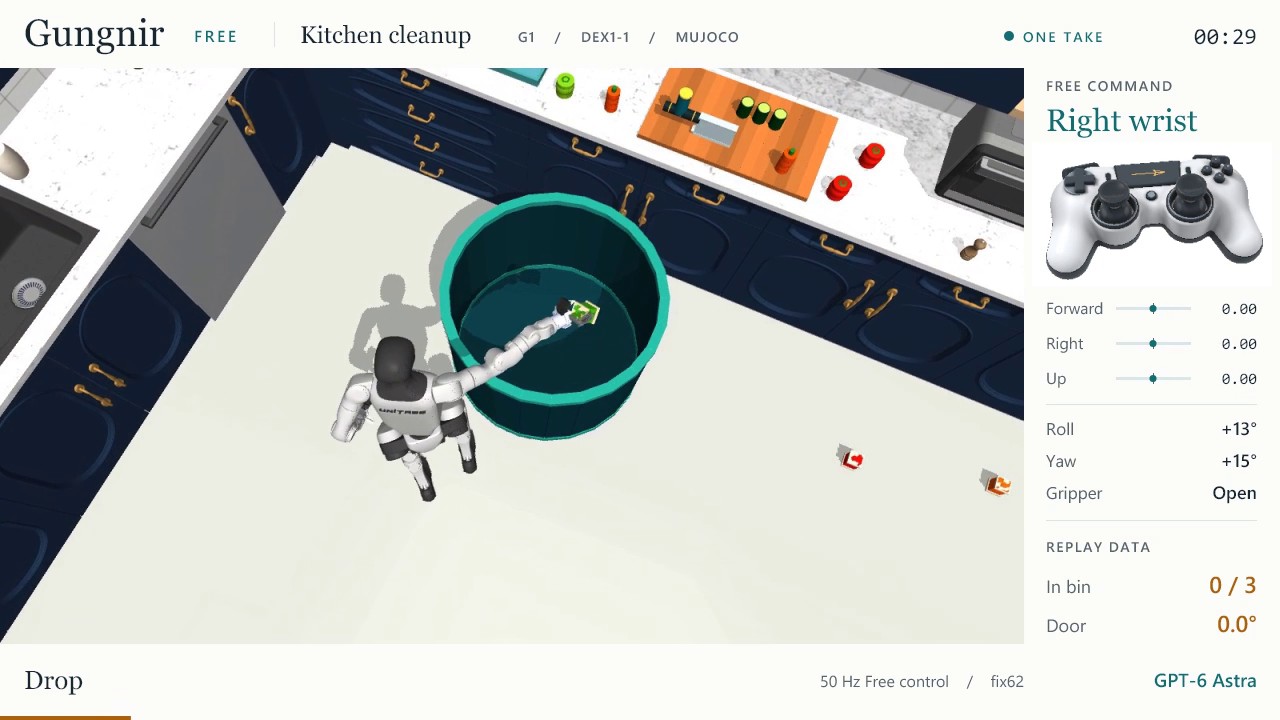}}{Open the gripper}{Wrist}{00:29.92}
\par\smallskip
\kDetail{.493}{\includegraphics[width=\linewidth]{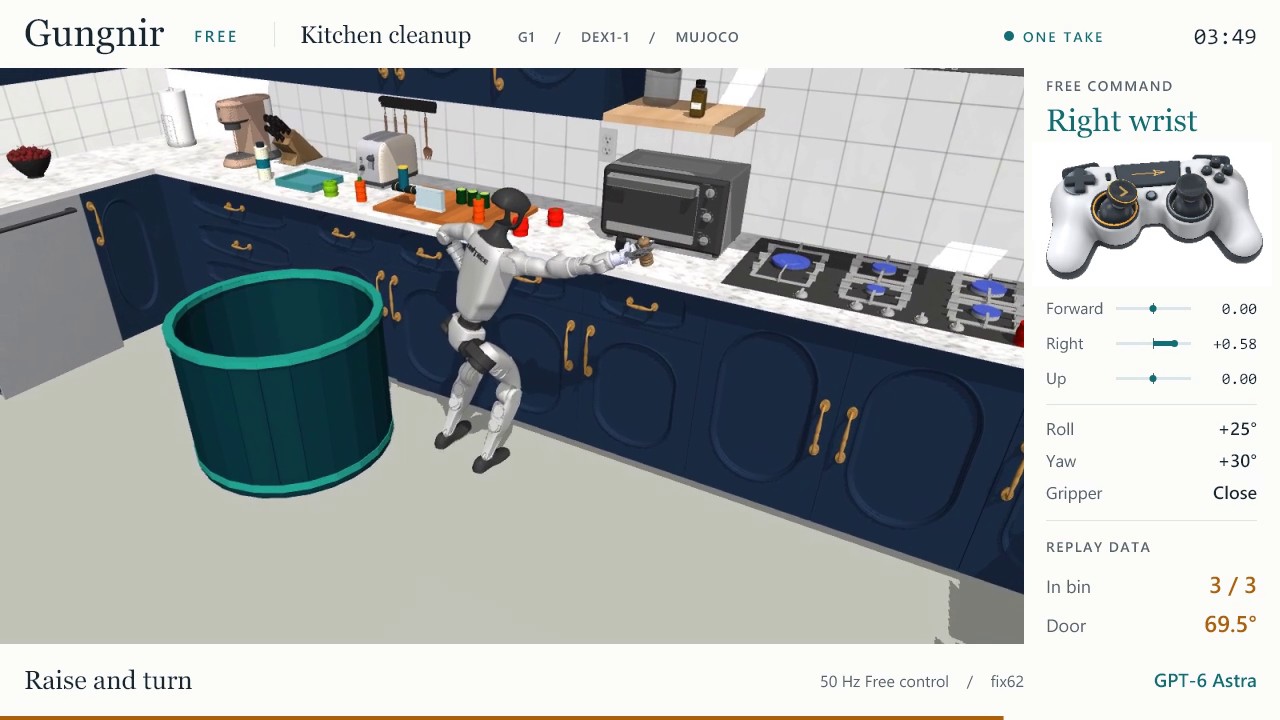}}{Carry the shaker}{Wrist}{03:49.68}
\hfill%
\kDetail{.493}{\includegraphics[width=\linewidth]{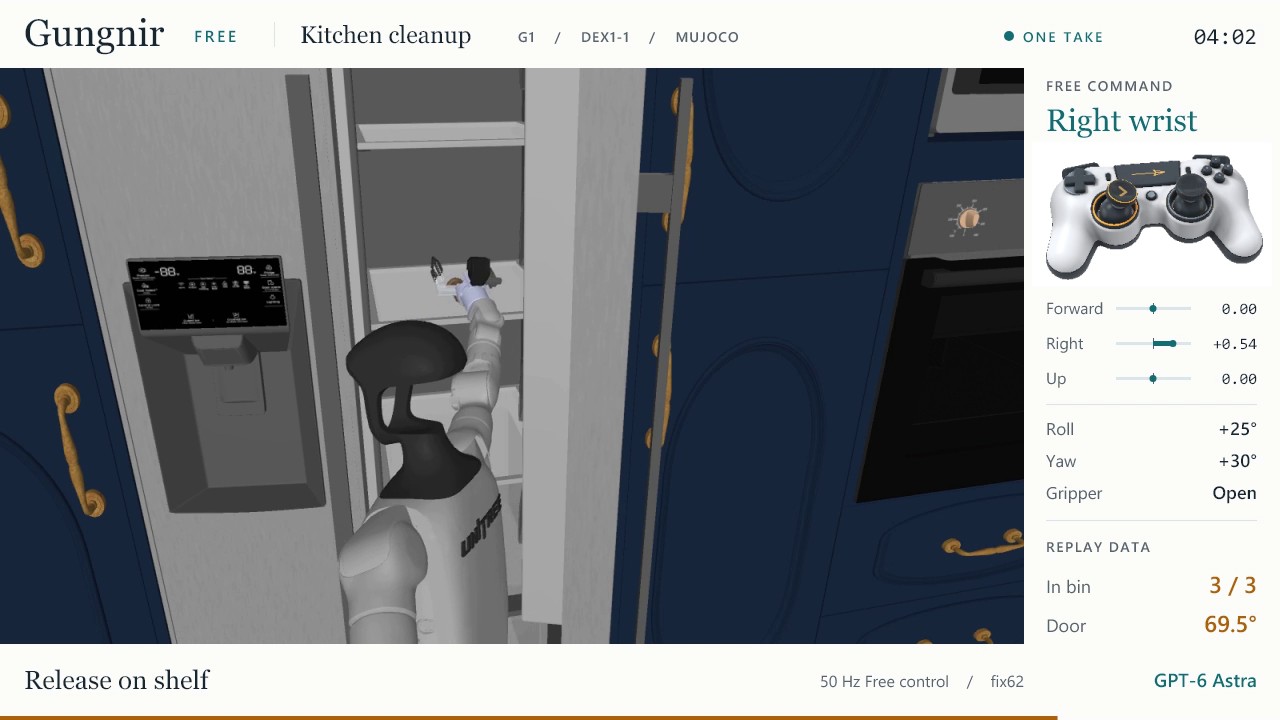}}{Release on the shelf}{Wrist}{04:02.04}
\par\smallskip
\caption{\textbf{Command replay synchronized to the simulation.} Read each pair from left to right. The first two rows follow the green carton from grasp to release. The last row shows the shaker transfer in wrist mode. The joystick graphic displays logged inputs. The bin count and door angle under \emph{Replay data} are offline measurements.}
\label{fig:free-detail}
\end{figure}
\topic{Reading the height command.} At 12.32\,s the normalized target was 0.73 and the measured pelvis height was 0.55\,m. By 18.40\,s the target had reached 1.00 and the pelvis was 0.73\,m above the floor. The target is dimensionless.
\clearpage

\end{document}